\documentclass[]{fairmeta}

\usepackage{amsmath}
\usepackage{amssymb}
\usepackage{amsthm}
\usepackage{xspace}
\usepackage{tabularx}
\usepackage{pifont}  %
\usepackage{needspace}  %
\usepackage{algorithm}
\usepackage{algorithmic}
\usepackage{enumitem}
\usepackage{wrapfig}
\usepackage{dsfont}
\usepackage{adjustbox}   %

\usepackage{amsmath,amsfonts,bm}

\def\eqref#1{equation~\ref{#1}}

\def\1{\bm{1}}

\DeclareMathAlphabet{\mathsfit}{\encodingdefault}{\sfdefault}{m}{sl}
\SetMathAlphabet{\mathsfit}{bold}{\encodingdefault}{\sfdefault}{bx}{n}

\title{LongViM: Exploiting Long-Horizon Temporal Redundancy in Video Streams to Build Compact Visual Memory for Intelligent Assistants}

\author[1,*]{Tianhua Xia}
\author[2]{Kai Zhang}
\author[2]{Xinyuan Zhang}
\author[2]{Stefano Ambrogio}
\author[2]{Jieyu Lin}
\author[1]{Sai Qian Zhang}
\author[2]{Xin Luna Dong}
\author[2]{Barbara De Salvo}
\author[2]{Chiao Liu}
\author[2]{Ziyun Li}

\affiliation[1]{New York University}
\affiliation[2]{Meta}
\contribution[*]{Work done during an internship at Meta}

\abstract{
Personal assistants need compact visual memories that preserve fine detail for questions unknown at capture time.
We introduce \textbf{LongViM}, a Visual Token Memory framework that exploits long-horizon temporal redundancy across hours and days to \emph{compress repetition without erasing changes}.
During online memory construction, a learned Rate Selector guides a learned variable-rate Tokenizer to preserve new evidence while compressing recurring content.
At query time, a keyframe-conditioned Decoder combines compact tokens with historical references to recover detailed observations.
We also introduce \textbf{LongViMQA}, comprising fine-grained visual questions spanning seven days of personal recordings.
Across three benchmarks and two vision-language models, LongViM achieves \textbf{$5000\times$ compression} relative to raw RGB video while retaining 85--99\% of uncompressed-frame VQA accuracy.
On LongViMQA, it delivers \textbf{43\% higher VQA accuracy} than the strongest evaluated SOTA at $2000\times$ compression.
At $8000\times$, it still outperforms the best $1000\times$ baseline using \textbf{only one-eighth the storage}.
These gains extend to retrieval-based QA, with a \textbf{37.9\% accuracy improvement} over SOTA methods at $8000\times$ compression.
}

\date{\today}
\correspondence{Tianhua Xia at \email{tx856@nyu.edu}, Ziyun Li at \email{liziyun@meta.com}}

\newcommand{\mainref}[1]{\ref{#1}}

\newlength{\hcw}
\AtBeginDocument{\setlength{\hcw}{\dimexpr(\textwidth-\columnsep)/2\relax}}
\newlength{\kfa}\newlength{\kfb}\newlength{\kfs}
\makeatletter\newcommand{\stripdim}[1]{\strip@pt#1}\makeatother
\newsavebox{\pairR}\newsavebox{\pairTmp}\newlength{\pairH}
\newenvironment{halfcol}[1][t]{\begin{minipage}[#1]{\hcw}\setlength{\columnwidth}{\hcw}\vspace{0pt}\centering}{\end{minipage}}

\begin{document}

\maketitle

\begin{figure}[h!]
\input{sections/fig_teaser}
\end{figure}

\section{Introduction}
\label{sec:intro}

Personal intelligent devices such as smart glasses~\citep{raybanmeta_specs} enable visual assistants to reason over a user's experiences across extended periods of time~\citep{engel2023aria,grauman2022ego4d}.
Accurate answers require a persistent visual memory that preserves relevant evidence and makes it accessible when a question arises.
For example, in Figure~\ref{fig:capture-memory} (left), a user records their daily activities and later asks, ``Where is my white T-shirt?''
Answering correctly requires recalling a brief observation of the T-shirt left inside the laundry bag after a wash.
Without this evidence, even an agent equipped with a powerful vision-language model (VLM) may be unable to answer reliably.

\begin{figure}[!htbp]
\centering
\setlength{\abovecaptionskip}{2pt}%
\sbox{\pairTmp}{\begin{minipage}[b]{\hcw}\centering
    \begingroup
    \newlength{\fcwlen}\setlength{\fcwlen}{0.23\linewidth}%
    \newlength{\fcglen}\setlength{\fcglen}{0.02\linewidth}%
    \newcommand{\fcw}{\fcwlen}%
    \newcommand{\fcg}{\hspace{\fcglen}}%
    \newcommand{\fth}{23pt}%
    \newcommand{\ftxt}{\fontsize{6.2}{7.2}\selectfont}%
    \newcommand{\flab}{\fontsize{6.6}{7.6}\selectfont}%
    \newcommand{\fimgw}{0.9\fcwlen}%
    \newcommand{\finset}{0.05\fcwlen}%
    \newcommand{\fimg}[1]{\makebox[\fcw]{\includegraphics[width=\fimgw]{figures/#1}}}%
    \newcommand{\ftextbox}[2]{\makebox[\fcw][l]{\hspace{\finset}%
        \parbox[b][#1][t]{\dimexpr\fcwlen-\finset+\fcglen\relax}{\raggedright #2}}}%
    \newcommand{\flabel}[1]{\parbox[b]{\fcw}{\centering\flab #1}}%
    \newcommand{\wrongopt}[1]{\textcolor{red!80!black}{#1\,\ding{55}}}%
    \newcommand{\rightopt}[1]{\textcolor{green!50!black}{#1\,\ding{51}}}%
    \begin{minipage}{\dimexpr4\fcwlen+3\fcglen\relax}
    \fimg{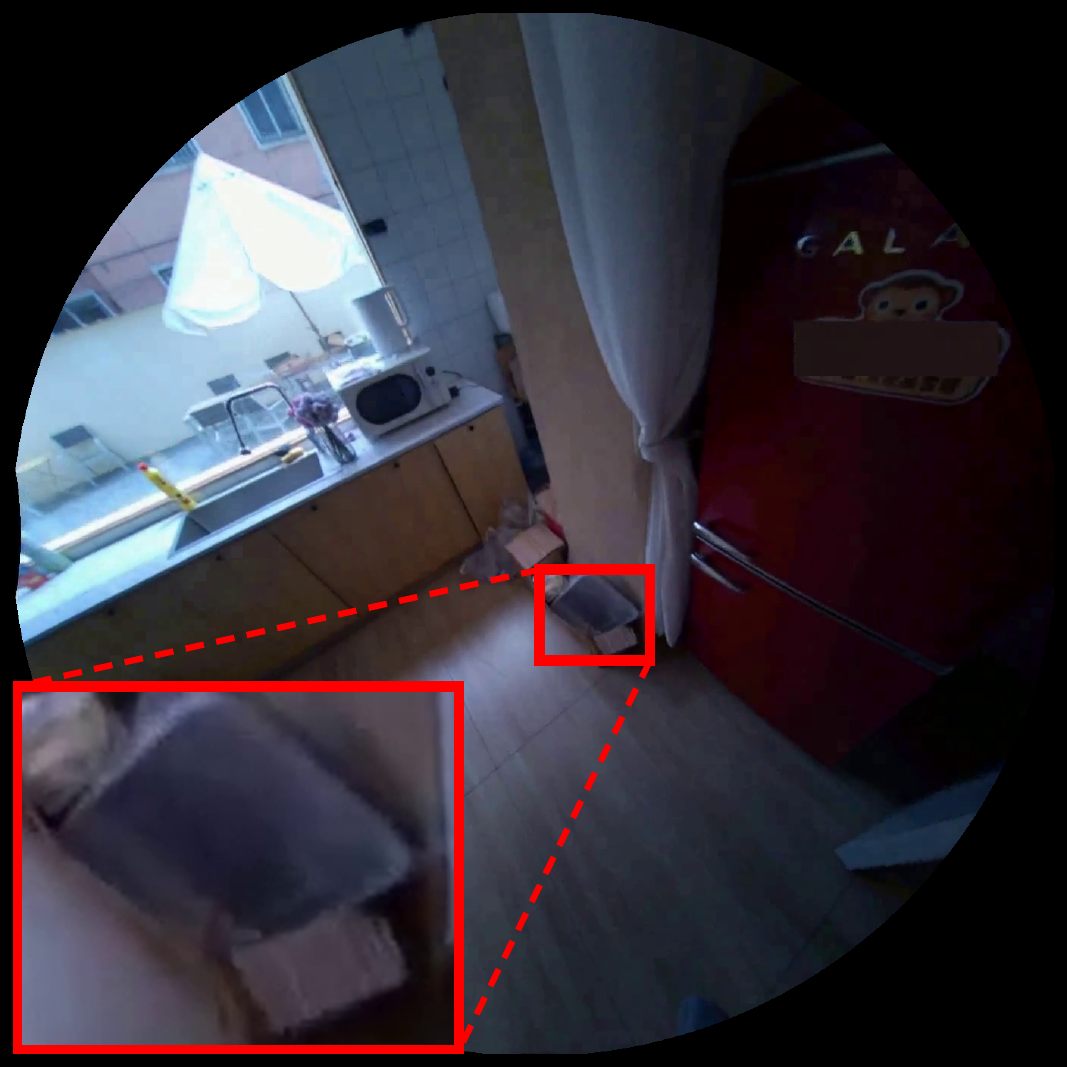}\fcg%
    \fimg{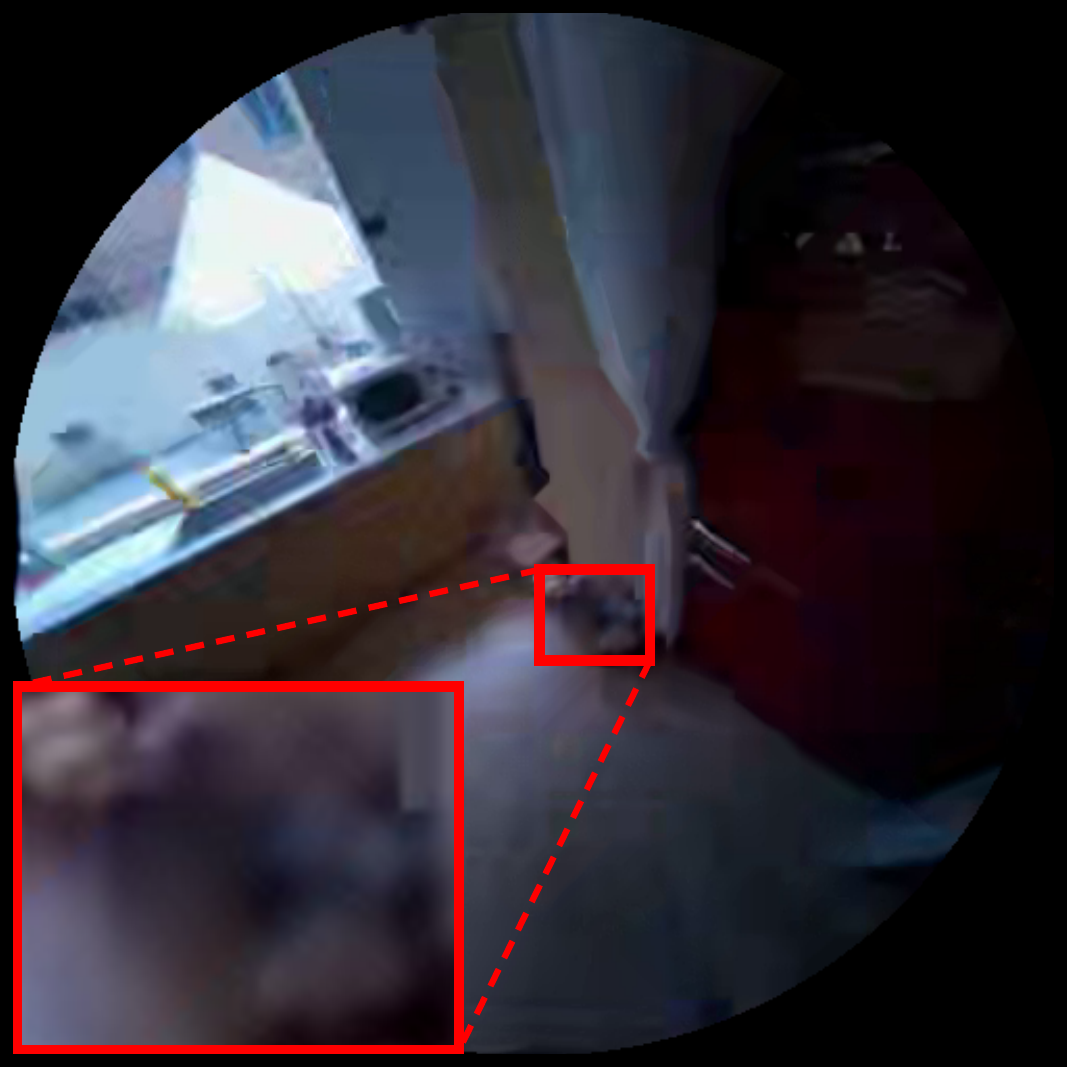}\fcg%
    \fimg{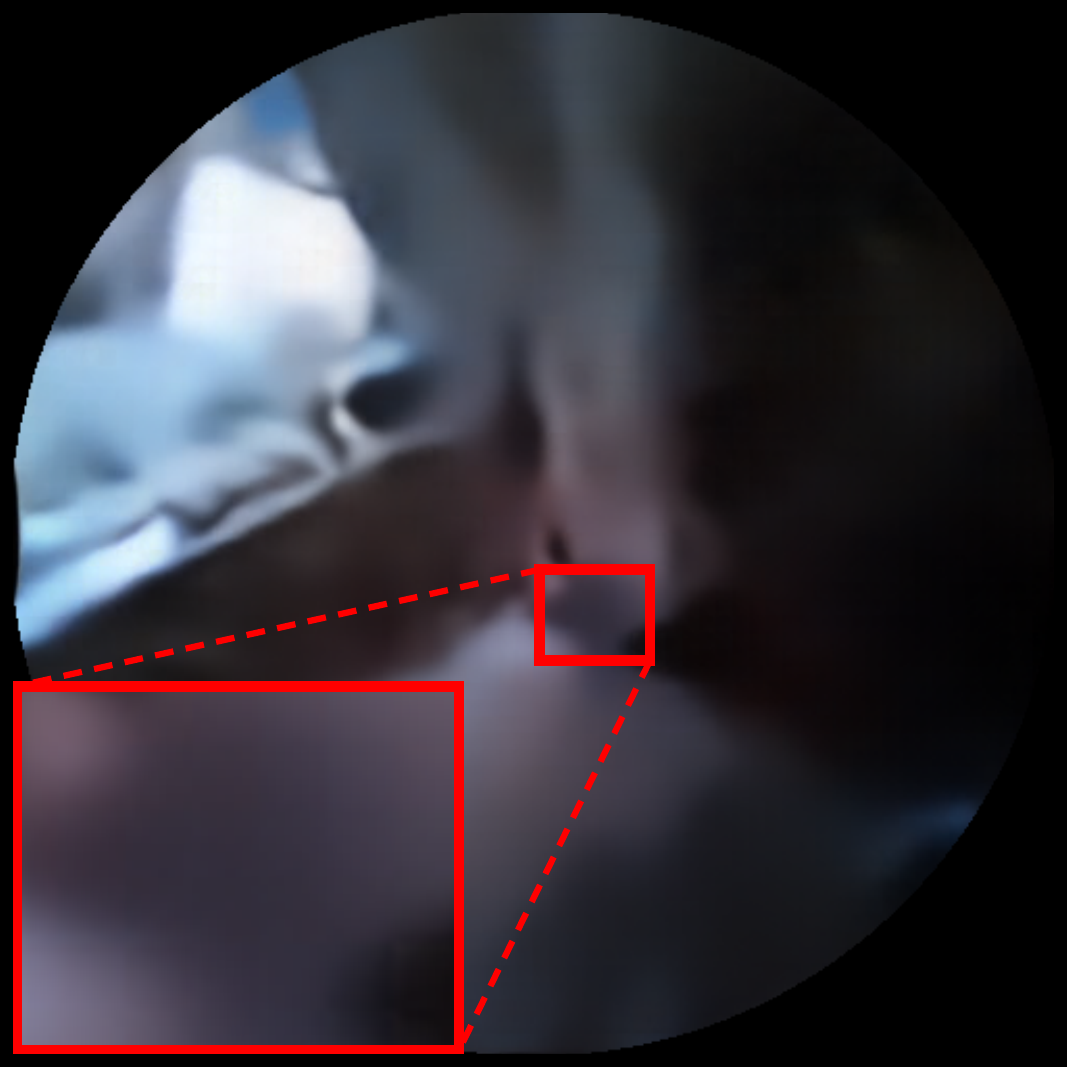}\fcg%
    \fimg{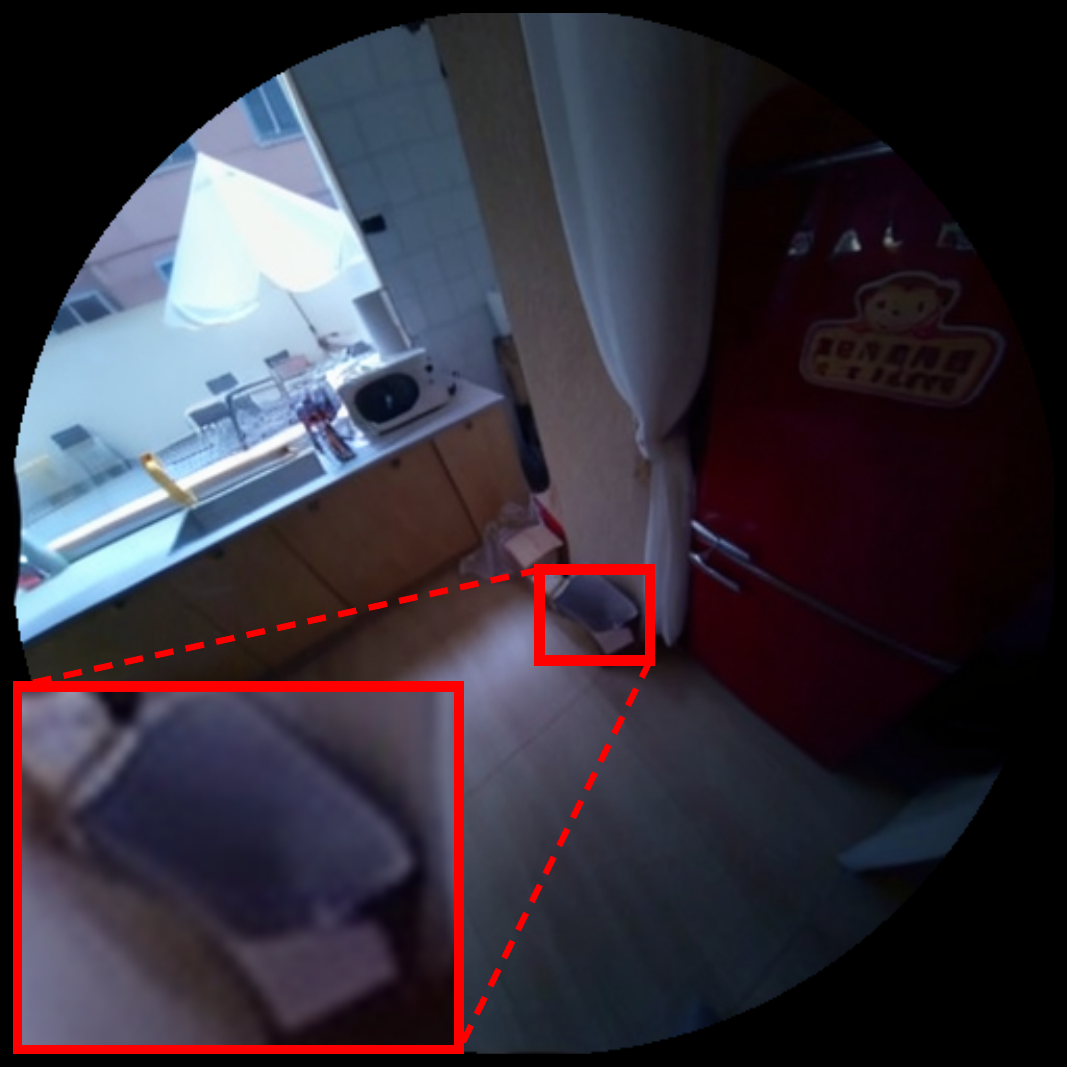}%

    \vspace{3pt}
    \ftextbox{\fth}{\ftxt\textbf{Q:} What's the container made of?}\fcg%
    \ftextbox{\fth}{\ftxt\wrongopt{\textbf{A:} Metal}}\fcg%
    \ftextbox{\fth}{\ftxt\wrongopt{\textbf{A:} Wood}}\fcg%
    \ftextbox{\fth}{\ftxt\rightopt{\textbf{A:} Plastic}}%

    \vspace{-1pt}
    \flabel{(a) Input image\\and query}\fcg%
    \flabel{(b) H.265\\MemComp $500\times$}\fcg%
    \flabel{(c) DCVC-UF\\MemComp $884\times$}\fcg%
    \flabel{(d) LongViM\\MemComp $5001\times$}%
    \end{minipage}
    \endgroup
\end{minipage}}%
\setlength{\pairH}{\dimexpr\ht\pairTmp+\dp\pairTmp\relax}%
\begin{halfcol}
\input{sections/fig_accuracy}
\end{halfcol}\hfill
\begin{halfcol}
\usebox{\pairTmp}
    \caption{
        (a) Offline query about the visual evidence in memory.
        Red dashed boxes mark corresponding evidence regions. (b) H.265,
        (c) DCVC-UF, and (d) LongViM.
    }
    \label{fig:motivation}
\end{halfcol}
\end{figure}

Retaining the entire stream preserves observations but incurs substantial storage costs.
For uncompressed 8-bit RGB video, recording eight hours daily over 25 years requires approximately 0.73\,PB at 720p and 1\,FPS, or 17.4\,PB at 2K and 10\,FPS.
Accessing relevant evidence and reasoning over such a large, redundant archive also becomes increasingly challenging.
Therefore, prior approaches either sample or compress the stream~\citep{focus2025,adardkey2025}.
Yet at capture time, neither the relevant observations nor the level of detail needed for future reasoning is known.
The challenge is therefore to build a compact personal visual memory that preserves fine detail without the burden of an excessive video archive.

Video codecs reduce storage costs, but aggressive compression can erase details needed for accurate answers. For example, these codecs, when operated in video mode, primarily exploit redundancy between nearby frames, leaving recurring visual information from hours or days earlier largely unused. This limits the codecs to reach an extremely compact memory.
As shown in Figure~\ref{fig:motivation-acc}, H.265~\citep{wien2015high} at approximately $500\times$ compression reduces VQA accuracy on LongViMQA from 82.8\% (uncompressed) to 58.6\%, while DCVC-UF~\citep{li2026ultra} achieves 53.6\% at $884\times$ compression.
Figure~\ref{fig:motivation} illustrates this loss of detail: H.265 and DCVC-UF lead to incorrect object material, while LongViM supports the correct answer at high compression of $5001\times$.

Other memory systems retain selected observations, such as hand--object interactions or gaze-selected frames, or convert observations into text summaries~\citep{wang2023lifelongmemory,yang2025egolife,ma2025drvideo,liang2026capmem}.
These representations reflect assumptions about what matters at capture time and can omit evidence needed by future queries.
Questions such as the one in Figure~\ref{fig:motivation} require precise object-level details that a coarse summary may not preserve.
For example, DrVideo~\citep{ma2025drvideo} stores frame captions, which only describe the main scene and activities without details, and achieves only 53.8\% accuracy at approximately $1000\times$ compression (Figure~\ref{fig:motivation-acc}), substantially below the original-frame baseline.

To address these challenges, we introduce \emph{LongViM}, a framework that builds a \textbf{compact Visual Token Memory} while \textbf{preserving fine visual detail} for answering future questions, guided by a classical principle in information theory~\citep{shannon1948mathematical}:

\begin{center}
\emph{Information = Surprise.}
\end{center}

An observation that repeats past experience requires little new information; what matters is preserving what past experience cannot explain.
Personal videos provide substantial opportunities to exploit this principle: users repeatedly encounter familiar rooms, objects, and locations across hours or days.
Figure~\ref{fig:capture-memory} (middle) shows two similar views recorded four days apart.
In day 7 of EgoLife~\citep{yang2025egolife} recordings, 46\% of frames have similar references more than one hour ago, and the share keeps growing, with matches spanning over 40 hours (Table~\ref{tab:keyframe-time-range}).
LongViM turns this \emph{long-horizon temporal redundancy} into a resource for compact memory: historical observations help both reduce what must be stored and recover visual details when questions arise.

The central goal in \emph{LongViM} is to \textbf{compress repetition while preserving changes that may matter to unforeseen queries}. This involves these three detailed aspects:

\textbf{(a) Finding long-horizon references.}
A scene may recur hours or days after it was last observed. LongViM matches each incoming frame against multiple stored keyframes and links it to its matches.

\textbf{(b) Preserving meaningful changes.}
Long-horizon matches can still differ in details that matter for a future question, such as the movement of an object or a change in lighting. LongViM's learned Rate Selector dynamically adjusts compression based on changes relative to the frame's matched references to compensate for these changes.

\textbf{(c) Recovering evidence at query time.}
An answer may depend on the full visual context. LongViM's \emph{keyframe-conditioned Decoder} combines each query-relevant frame's token with its linked references to reconstruct the past observation. The VLM uses the reconstructed observations to answer the question.

Combining these principles, we introduce \emph{LongViM}. Our contributions are: 

\begin{itemize}
    \item \textbf{Compact visual memory.}
    We introduce \emph{LongViM}, which exploits long-horizon temporal redundancy across hours or days of personal video to build a compact \emph{Visual Token Memory} while preserving fine visual detail.

    \item \textbf{Dynamic storage allocation.}
    We propose \emph{RS-Adaptive (RS-A)}, a learned Rate Selector that adapts each recurring frame's storage allocation to preserve new evidence and subtle changes while compressing redundant content.

    \item \textbf{Query-time detail reconstruction.}
    We develop a keyframe-conditioned Decoder that combines compact tokens with historical visual references to recover detailed observations, improving visual fidelity and VQA accuracy under aggressive compression.

    \item \textbf{Fine-grained memory evaluation.}
    We introduce \emph{LongViMQA}, a 500-question VQA benchmark that evaluates whether compact memories preserve the visual evidence needed for accurate answers.
\end{itemize}

Overall, \emph{LongViM} achieves \textbf{81.2\% VQA accuracy at approximately \boldmath{$1000\times$} compression} with Qwen3-VL-32B (Figure~2) on LongViMQA, only 1.6 percentage point below original-frame accuracy and 17.6 percentage point above the strongest SOTA at this target.
LongViM retains \textbf{70.6\% accuracy at over \boldmath{$5000\times$} compression}.
Across three benchmarks, it achieves up to $1.5\times$ the VQA accuracy of baseline methods and uses as little as one-eighth of their storage. The advantage persists when the assistant must retrieve the evidence from memory. With BGE~\citep{chen2024bge} top-1 retrieval at $8000\times$ compression, LongViM achieves 58.2\% accuracy versus 42.2\% for DCVC-UF in video mode, a \textbf{37.9\% relative gain} (Section~5.6, Table~\ref{tab:retrieval-results}).

\section{Background and Related Work}
\label{sec:background}

\subsection{Personal Memory for Intelligent Assistants}
\label{sec:background-memory}

Personal memory enables smart-glass assistants to answer questions about past experiences.
Existing systems retain salient frames, clips, or events~\citep{barmann2022emqa,wang2023lifelongmemory,egor1,focus2025,adardkey2025}, build compact memories or retrieve relevant clips~\citep{moviechatplus,he2024malmm,ataallah2024goldfish}, or organize observations into textual, object-centric, or event-centric records~\citep{di2024grounded,amego2024}.
Selecting information at capture time can omit visual details needed by future queries.

Text-based memory stores observations as compact summaries~\citep{wang2023lifelongmemory,yang2025egolife,ma2025drvideo,liang2026capmem}.
For example, DrVideo~\citep{ma2025drvideo} represents video as frame captions.
Although compact, these summaries can lose fine visual evidence, degrading assistant accuracy (Figure~\ref{fig:motivation-acc}).
These limitations motivate compact personal memories that preserve fine visual detail without assuming which observations future questions will require.

\subsection{Video Compression}
\label{sec:background-memory-storage}

A personal visual memory retains observations in visual form so that
an assistant can access details beyond those selected at storage time.
Building such a memory from raw RGB video requires an enormous storage
footprint. A common approach to constructing compact visual memory is
to store observations with video codecs, such as the conventional codec
H.265 \citep{sullivan2012hevc} and the learned codec DCVC-UF
\citep{li2026ultra}. H.265 uses hand-designed prediction and entropy
models, while the DCVC family uses neural networks
\citep{li2021dcvc,li2023neural,jia2025dcvcrt}. Both reduce storage by
encoding the spatial structure of a frame and, in video mode, using
nearby frames as visual references.

\subsection{Memory Benchmark and Evaluation}
\label{sec:background-memory-benchmark}
Existing benchmarks such as EgoSchema~\citep{mangalam2023egoschema} and HD-EPIC~\citep{perrett2025hdepic} evaluate egocentric video understanding, but are not designed specifically to assess detail preservation in compressed memories over multiple days.
Questions answerable from coarse scene semantics can mask visual detail loss, while clip-based evaluation limits coverage of long-horizon visual recurrence.
These limitations motivate \emph{LongViMQA} (Section~4), a benchmark of 500 fine-grained questions spanning seven days of EgoLife~\citep{yang2025egolife} recordings, designed to assess whether compact memories preserve the evidence needed for accurate assistance.

\section{Method}
\label{sec:method}
\begin{figure*}[!t]
    \centering
    \includegraphics[width=\textwidth,trim={226.5bp 149.5bp 568.5bp 138bp},clip]{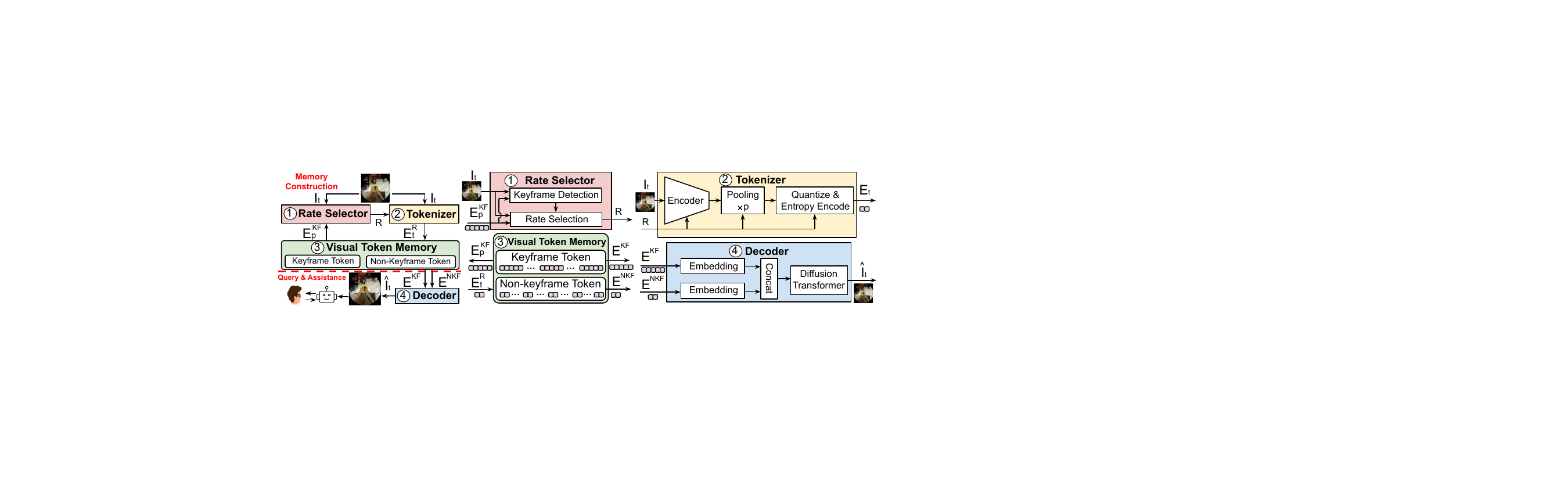}
    \caption{
        Overview of LongViM. Top left, online memory construction. Bottom left, offline query \& Assistance. Right: details of the LongViM
        components. 
    }
    \label{fig:system-overview}
\end{figure*}

\subsection{System Overview}
\label{sec:system-overview}

LongViM operates in two stages, online memory construction and offline query and assistance (Figure~\ref{fig:system-overview}). During online construction, LongViM encodes each frame $I_t$ in the video stream $\{I_t\}_{t=1}^{T}$ as it arrives, updating its compact Visual Token Memory from $\mathcal{M}_{t-1}$ to $\mathcal{M}_t$. During query and assistance stage, given a subsequent user query $q$, LongViM reconstructs each relevant frame $I_t$ from $\mathcal{M}_T$ as $\hat{I}_t$. A vision-language model then uses these reconstructions to generate an answer $a$. The goal is to maximize answer accuracy on queries unknown at capture time at a given memory compression rate ($MemComp$).

\textbf{Online Memory Construction.} Let $\mathcal{M}_{t-1}$ denote the
Visual Token Memory built from the frames before $t$. As each frame $I_t$
arrives, the \ding{172} Rate Selector $\mathrm{RS}$ compares it with the
keyframes stored in $\mathcal{M}_{t-1}$ and selects a rate $R_t$ that
controls its memory size:
\begin{equation}
    R_t = \mathrm{RS}(I_t, \mathcal{M}_{t-1}).
    \label{eq:rs}
\end{equation}
The \ding{173} Tokenizer ($\mathrm{Tok}$) encodes the frame into a visual token $E_t$ at this rate:
\begin{equation}
    E_t = \mathrm{Tok}(I_t; R_t).
    \label{eq:tok}
\end{equation}
The \ding{174} Visual Token Memory is updated to $\mathcal{M}_t$ by
storing $E_t$ with the indices $\mathcal{P}_t$ of the matched keyframes
(empty for a keyframe), given $MemComp$:
\begin{equation}
\small
    \mathcal{M}_t = \mathcal{M}_{t-1} \cup \{(E_t, \mathcal{P}_t)\},
    \quad \text{s.t.}\ \frac{\sum_{t} |I_t|}{|\mathcal{M}_T|} \ge MemComp,
    \label{eq:mem}
\end{equation}
where $|\cdot|$ is the stored size. 

\textbf{Offline Query \& Assistance.} When a query arrives, for each
frame $t\in\mathcal{T}_q$ relevant to $q$, the \ding{175} Decoder
$\mathrm{Dec}$ reconstructs a frame $\hat{I}_t$ from its token $E_t$ and
the tokens $E_p^{\mathrm{KF}}$ of its matched keyframes $p\in\mathcal{P}_t$,
which supply fine-grained details lost in a compact token:
\begin{equation}
    \hat{I}_t = \mathrm{Dec}\big(E_t, \{E_p^{\mathrm{KF}}\}_{p \in \mathcal{P}_t}\big),
    \quad t \in \mathcal{T}_q.
    \label{eq:dec}
\end{equation}
The assistant, a vision-language model $\mathrm{VLM}$, then answers
from the reconstructed frames.
The goal is to maximize answer accuracy for a given budget $B$, i.e., a
given memory compression rate. 

\subsection{Rate Selector}
\label{sec:rate-selection}

At runtime, the Rate Selector computes $R_t$ in Eq.~(\ref{eq:rs}) and reference indices $\mathcal{P}_t$, addressing two challenges: (a) efficient historical reference matching and (b) adaptive storage allocation.

\noindent\textbf{(a) Historical reference matching.}
To limit search cost, we match incoming observations against a bank of high-quality keyframes indexed by $\mathcal{K}_{t-1}$.
The Rate Selector computes the CLIP~\citep{radford2021learningtransferablevisualmodels} embedding similarity
$s_{t,p}$ between the incoming frames and stored keyframes.
After initializing the bank with the first frame, reference selection follows:
\begin{equation}
\mathcal{P}_t =
\begin{cases}
\emptyset, & \max_{p\in\mathcal{K}_{t-1}} s_{t,p}<\alpha,\\
\operatorname{TopK}_{p\in\mathcal{K}_{t-1}} s_{t,p}, & \text{otherwise}.
\end{cases}
\end{equation}
An unmatched frame becomes a new keyframe, stored as $E_t=E_t^{\mathrm{KF}}$.
Otherwise, it becomes a non-keyframe whose matched indices $\mathcal{P}_t=\{p_1,\ldots,p_K\}$ are saved for direct reference access at query time.

\noindent\textbf{(b) Adaptive storage allocation.}
Given historical references, we determine how much information each non-keyframe must retain:
\begin{equation}
R_t =
\begin{cases}
R_{\mathrm{F}}, & \text{RS-Fixed},\\
f_{\theta}\!\left(E_t^{255},
\{E_p^{\mathrm{KF}}\}_{p\in\mathcal{P}_t}\right),
& \text{RS-Adaptive}.
\end{cases}
\end{equation}
where $E_t^{255}$ is the temporal embedding of a frame.
RS-Fixed (RS-F) uses a constant rate $R_{\mathrm{F}}$ chosen for a given $MemComp$.
RS-Adaptive (RS-A) uses a small CNN $f_{\theta}$ to select among five candidate rates $\mathcal{R}_{\mathrm{cand}}$ around $R_{\mathrm{F}}$, conditioned on the current observation and its matched keyframes.
This adapts storage to each observation rather than assigning every recurring frame the same rate to preserve fine visual detail when needed.

\subsection{Tokenizer}
\label{sec:multi-rate-tokenizer}

At runtime, the \emph{Tokenizer} encodes each frame into a visual token at the selected storage rate, as shown in Eq.~(\ref{eq:tok}).
LongViM's tokenizer supports a wide range of compression ratios, reaching up to $11{,}000\times$. 
Building on DCVC-UF~\citep{li2026ultra}, we add average pooling within the encoder before quantization to control the latent resolution and memory footprint.
Combined with variable quantization and entropy coding~\citep{balle2018variational}, this enables a single model to support 256 storage rates, covering around $300\times$ compression for high-quality keyframes in most settings, with two settings reaching $550\times$, and up to $11{,}000\times$ compression for compact non-keyframes.

\subsection{Visual Token Memory}
\label{sec:visual-token-memory}

The Visual Token Memory $\mathcal{M}_t$ in Eq.~(\ref{eq:mem})
stores one record $(E_t,\mathcal{P}_t)$ per frame: keyframe tokens
$E^{\mathrm{KF}}$ (with $\mathcal{P}_t=\emptyset$) retain high-quality
visual information with a larger memory size, while non-keyframe tokens
$E^{\mathrm{NKF}}$ represent recurring observations with a smaller memory
size.
For a non-keyframe, $\mathcal{P}_t=\{p_1,\dots,p_K\}$ holds the
indices of the keyframes matched at runtime, where $p_j<t$. 

\subsection{Decoder}
\label{sec:image-decoder}

Upon a user query, the \emph{Decoder} reconstructs $\hat{I}_t$ from the compact non-keyframe token $E_t^{\mathrm{NKF}}$ and the matched keyframe tokens indexed by $\mathcal{P}_t$.
We adapt the FLUX.2 diffusion transformer (DiT)~\citep{bfl2025flux2} to condition on both the current observation and historical references.
After entropy decoding and dequantization, a learned embedding adapter $f_\psi$ maps the recovered representations into conditioning tokens $C_t^{\mathrm{NKF}}$ and $C_p^{\mathrm{KF}}$.
For $\mathcal{P}_t=\{p_1,\ldots,p_K\}$, reconstruction follows
\begin{equation}
\begin{aligned}
\small
\hat{I}_t &= D_{\mathrm{VAE}}(\operatorname{Denoise}_{\theta}(z_t^{\mathrm{noise}};[C_t^{\mathrm{NKF}}; C_{p_1}^{\mathrm{KF}}; \cdots; C_{p_K}^{\mathrm{KF}}])),
\end{aligned}
\end{equation}
where brackets denote concatenation along the token sequence dimension, $z_t^{\mathrm{noise}}$ is the initial noisy target latent, and $\operatorname{Denoise}_{\theta}$ denotes iterative DiT sampling.
At each step, the noisy target tokens are concatenated with $\mathcal{C}_t$, allowing the DiT to reconstruct the target while attending to both the current observation and historical references.
Finally, the VAE decoder $D_{\mathrm{VAE}}$ converts the denoised latent $\hat{z}_t$ into the reconstructed frame.

\subsection{Training}
\label{sec:training}

We train three components in LongViM: the multi-rate Tokenizer, the keyframe-conditioned Decoder, and RS-Adaptive (RS-A).
We first train the Tokenizer and Decoder for visual reconstruction, then freeze both and train RS-A with VQA supervision to balance answer accuracy and storage.

\paragraph{Tokenizer training.}
For each training frame, we sample the rate uniformly and minimize
\begin{equation}
    \mathcal{L}_{\mathrm{tok}}
    =
    \big\lVert I_t - \tilde{I}_t^{R} \big\rVert_1
    + \beta\, \mathcal{L}_{\mathrm{perc}}\big(I_t, \tilde{I}_t^{R}\big)
    + \lambda_{R}\, B\big(E_t^{R}\big),
\end{equation}
where $\tilde{I}_t^{R}$ is the reconstructed frame, $\mathcal{L}_{\mathrm{perc}}$
is an $L_1$ perceptual loss computed over five feature levels of a frozen
pretrained VGG-19 network, with weight $\beta=0.005$, and $B$ is the
number of bits estimated by the entropy model. The rate weight $\lambda_{R}$ controls the trade-off between
reconstruction quality and token memory size.

\paragraph{Decoder training.}
We keep the VAE frozen, train the embedding layer, and fine-tune the DiT
with LoRA \citep{hu2022lora}. Let $z_0$ be the VAE latent of the original frame
$I_t$ and $\epsilon$ Gaussian noise. We sample a noise level
$\tau\in[0,1]$, form $z_\tau=(1-\tau)z_0+\tau\epsilon$, and train the
DiT $v_\phi$ with the standard flow-matching loss:
\begin{equation}
\small
    \mathcal{L}_{\mathrm{dec}}
    =
    \big\lVert
        v_\phi\big(z_\tau, \tau;\, C_t^{\mathrm{NKF}}, C_{p_1}^{\mathrm{KF}},\dots,C_{p_K}^{\mathrm{KF}}\big)
        - (\epsilon - z_0)
    \big\rVert_2^2 .
\end{equation}
Training examples cover several non-keyframe rates and zero to
three keyframes, so a single Decoder handles every operating point that
the Rate Selector produces.

\paragraph{RS-A training.}

With the Tokenizer and Decoder fixed, we generate supervision offline: each training frame is reconstructed at every candidate rate $R\in\mathcal{R}_{\mathrm{cand}}$ with the same matched keyframes, and we record whether the VLM answers its training question correctly, $a_t(R)\in\{0,1\}$, together with the actual storage $m_t(R)$. We keep frames for which at least one candidate is correct and take the smallest correct candidate as the target $R_t^\star$.
Let $\pi_t(R)$ be the softmax output of $f_\theta$ over $\mathcal{R}_{\mathrm{cand}}$. We minimize the expected cost plus a small cross-entropy term:
\begin{equation}
\mathcal{L}_{\mathrm{RS}}
=\sum_{R\in\mathcal{R}_{\mathrm{cand}}}\pi_t(R)\,c_t(R)-\gamma\log\pi_t(R_t^\star),
\end{equation}
Here, $c_t(R)$ is a preset penalty $\kappa$ if the VLM answers incorrectly from the reconstruction at $R$; otherwise, it is the extra storage over $R_t^\star$, normalized by the largest candidate storage.
We use $\gamma=0.05$, $\kappa=1$ and train a separate model to each target compression rate.

\section{LongViMQA: Evaluating Assistant Performance with Compact Visual Memory}
  \label{sec:dataset}

Building compact visual memories can discard visual details and impair downstream assistance.
Many questions in existing video VQA benchmarks require only coarse understanding rather than fine-grained visual evidence, limiting their suitability for this evaluation.
Such questions can remain answerable despite substantial detail loss, making them insufficiently sensitive to visual memory quality.
Moreover, the short duration of individual videos limits the evaluation of visual recurrence across days.

We therefore introduce \emph{LongViMQA}, a benchmark that evaluates long-horizon visual memory by combining questions requiring fine-grained visual evidence with a multi-day recording timeline.
For each user, we chronologically concatenate their seven days of EgoLife~\citep{yang2025egolife} recordings and sample target frames throughout the timeline.
This allows later frames to be associated with relevant visual evidence recorded hours or days earlier.

Our benchmark contains 500 object-centric questions.
An agent first localizes candidate objects with bounding boxes in each target frame.
We randomly select one localized object, and a question-generation agent proposes a question--answer pair about a fine-grained attribute, such as its color, pattern, shape, material, visible text, or state.
A separate review agent checks each pair for visual grounding, clarity, and answerability.
We use Qwen3-VL-32B-Instruct~\citep{bai2025qwen3} for all agent roles.
Finally, we manually review all examples and remove ambiguous, invalid, or duplicate questions.
Examples from LongViMQA are provided in the appendix.

\section{Experiments}
\label{sec:experiments}

\subsection{Experimental Setup}
\label{sec:exp-setup}

\begin{table*}[!htbp]
    \centering
    \begingroup
    \scriptsize
    \setlength{\tabcolsep}{0.4pt}
    \newcommand{\mainmethod}[1]{{\fontsize{5.5}{6}\selectfont #1}}
    \begin{tabular*}{\textwidth}{@{\extracolsep{\fill}} l r ccccccc ccccccc @{}}
        \toprule
        & & \multicolumn{7}{c}{Qwen3-VL-32B} & \multicolumn{7}{c}{Gemini~3.1~Pro} \\
        \cmidrule(lr){3-9}\cmidrule(l){10-16}
        Benchmark & MemComp & \mainmethod{\shortstack{H.265\\(I)}} & \mainmethod{\shortstack{H.265\\(V)}} & \mainmethod{\shortstack{DCVC-UF\\(I)}} & \mainmethod{\shortstack{DCVC-UF\\(V)}} & \mainmethod{\shortstack{Stable\\Codec}} & \mainmethod{\shortstack{Dr\\Video}} & \mainmethod{LongViM} & \mainmethod{\shortstack{H.265\\(I)}} & \mainmethod{\shortstack{H.265\\(V)}} & \mainmethod{\shortstack{DCVC-UF\\(I)}} & \mainmethod{\shortstack{DCVC-UF\\(V)}} & \mainmethod{\shortstack{Stable\\Codec}} & \mainmethod{\shortstack{Dr\\Video}} & \mainmethod{LongViM}  \\
        \midrule
        \multirow{9}{*}{LongViMQA} & $1\times$ & 82.8 & 82.8 & 82.8 & 82.8 & 82.8 & 82.8 & 82.8 & 84.0 & 84.0 & 84.0 & 84.0 & 84.0 & 84.0 & 84.0 \\
         & $200\times$ & 72.2 & 75.0 & 75.6 & - & - & 53.4 & \textbf{82.6} & 74.2 & 82.0 & 77.8 & - & - & 54.6 & \textbf{83.6} \\
         & $300\times$ & 68.8 & 71.8 & 74.2 & 70.4 & - & 53.2 & \textbf{81.8} & 69.6 & 78.8 & 74.2 & 77.6 & - & 57.2 & \textbf{83.2} \\
         & $500\times$ & 58.6 & 66.6 & 63.6 & 68.0 & 69.0 & 54.0 & \textbf{81.2} & 57.8 & 70.8 & 70.6 & 71.8 & 69.0 & 56.8 & \textbf{82.8} \\
         & $1000\times$ & - & 59.8 & 53.6 & 57.8 & 63.6 & 53.8 & \textbf{81.2} & - & 62.8 & 55.8 & 60.6 & 62.2 & 54.4 & \textbf{80.4} \\
         & $2000\times$ & - & - & - & 56.2 & 51.8 & 53.6 & \textbf{80.2} & - & - & - & 55.2 & 51.8 & 51.8 & \textbf{79.0} \\
         & $3000\times$ & - & - & - & 53.2 & 50.2 & 50.6 & \textbf{75.2} & - & - & - & 53.2 & 49.4 & 49.4 & \textbf{76.4} \\
         & $5000\times$ & - & - & - & 48.6 & - & 52.0 & \textbf{70.6} & - & - & - & 48.4 & - & 50.0 & \textbf{72.0} \\
         & $8000\times$ & - & - & - & 47.6 & - & 51.8 & \textbf{65.2} & - & - & - & 47.2 & - & 52.6 & \textbf{66.0} \\
        \midrule
        \multirow{8}{*}{EgoSchema} & $1\times$ & 77.6 & 77.6 & 77.6 & 77.6 & 77.6 & 77.6 & 77.6 & 74.8 & 74.8 & 74.8 & 74.8 & 74.8 & 74.8 & 74.8 \\
         & $200\times$ & 76.4 & 76.6 & 77.2 & \textbf{78.4} & - & - & 77.4 & 71.0 & \textbf{71.4} & 71.4 & 71.4 & - & - & 71.4 \\
         & $300\times$ & 76.6 & 76.4 & 76.6 & 77.4 & - & 59.6 & \textbf{78.4} & 71.2 & 66.0 & \textbf{72.4} & 71.2 & - & 67.0 & 70.2 \\
         & $500\times$ & 73.0 & 73.4 & 76.0 & 76.2 & 75.6 & 60.2 & \textbf{76.8} & 65.0 & 68.0 & 68.6 & \textbf{71.6} & 71.4 & 65.2 & 70.4 \\
         & $1000\times$ & - & - & 71.8 & 73.4 & 73.6 & 60.4 & \textbf{77.6} & - & - & 67.6 & 66.6 & 69.6 & 65.6 & \textbf{70.2} \\
         & $2000\times$ & - & - & - & 70.6 & 71.4 & 61.0 & \textbf{76.4} & - & - & - & 65.6 & 63.6 & 65.8 & \textbf{69.8} \\
         & $3000\times$ & - & - & - & 67.2 & 68.4 & 62.4 & \textbf{77.4} & - & - & - & 62.0 & 59.4 & 65.0 & \textbf{69.8} \\
         & $5000\times$ & - & - & - & 66.4 & - & 60.0 & \textbf{74.0} & - & - & - & 58.6 & - & 66.8 & \textbf{67.2} \\
        \midrule
        \multirow{9}{*}{HD-EPIC} & $1\times$ & 52.0 & 52.0 & 52.0 & 52.0 & 52.0 & 52.0 & 52.0 & 67.6 & 67.6 & 67.6 & 67.6 & 67.6 & 67.6 & 67.6 \\
         & $200\times$ & 47.0 & 50.4 & 50.0 & - & - & - & \textbf{53.2} & 63.2 & 64.8 & \textbf{69.8} & - & - & - & 68.2 \\
         & $300\times$ & 46.4 & 50.0 & 50.0 & 47.6 & - & 37.6 & \textbf{53.2} & 62.0 & 63.0 & 63.4 & 63.8 & - & 49.0 & \textbf{68.2} \\
         & $500\times$ & 41.0 & 46.6 & 45.4 & 47.2 & 50.2 & 40.2 & \textbf{53.4} & 49.4 & 56.8 & 56.6 & 61.4 & 55.4 & 50.2 & \textbf{68.2} \\
         & $1000\times$ & - & 41.2 & 38.8 & 45.4 & 47.0 & 39.0 & \textbf{53.8} & - & 54.0 & 47.4 & 54.0 & 52.4 & 50.4 & \textbf{68.2} \\
         & $2000\times$ & - & - & - & 37.0 & 37.6 & 40.0 & \textbf{53.4} & - & - & - & 45.2 & 40.4 & 49.4 & \textbf{65.6} \\
         & $3000\times$ & - & - & - & 37.0 & 33.8 & 34.2 & \textbf{52.0} & - & - & - & 41.8 & 33.2 & 45.0 & \textbf{65.4} \\
         & $5000\times$ & - & - & - & 34.8 & - & 33.8 & \textbf{51.6} & - & - & - & 37.2 & - & 38.4 & \textbf{58.2} \\
         & $8000\times$ & - & - & - & 30.4 & - & 29.0 & \textbf{45.8} & - & - & - & 32.4 & - & 32.6 & \textbf{51.4} \\
        \bottomrule
    \end{tabular*}
    \endgroup
    \caption{VQA accuracy (\%) of Qwen3-VL-32B and Gemini~3.1~Pro on frames
        reconstructed from compact memory, at different
        memory compression rates (MemComp).
        The $1\times$ row is the accuracy on uncompressed frames. bold: The best
        accuracy in each row, highlighting the impact of LongViM.
        Dashes indicate other SOTA methods cannot reach extremely high compression rates or certain low compression rates.
}
    \label{tab:main-results}
\end{table*}

\begin{figure*}[!htbp]
    \centering
    \setlength{\abovecaptionskip}{2pt}
    \includegraphics[width=\linewidth]{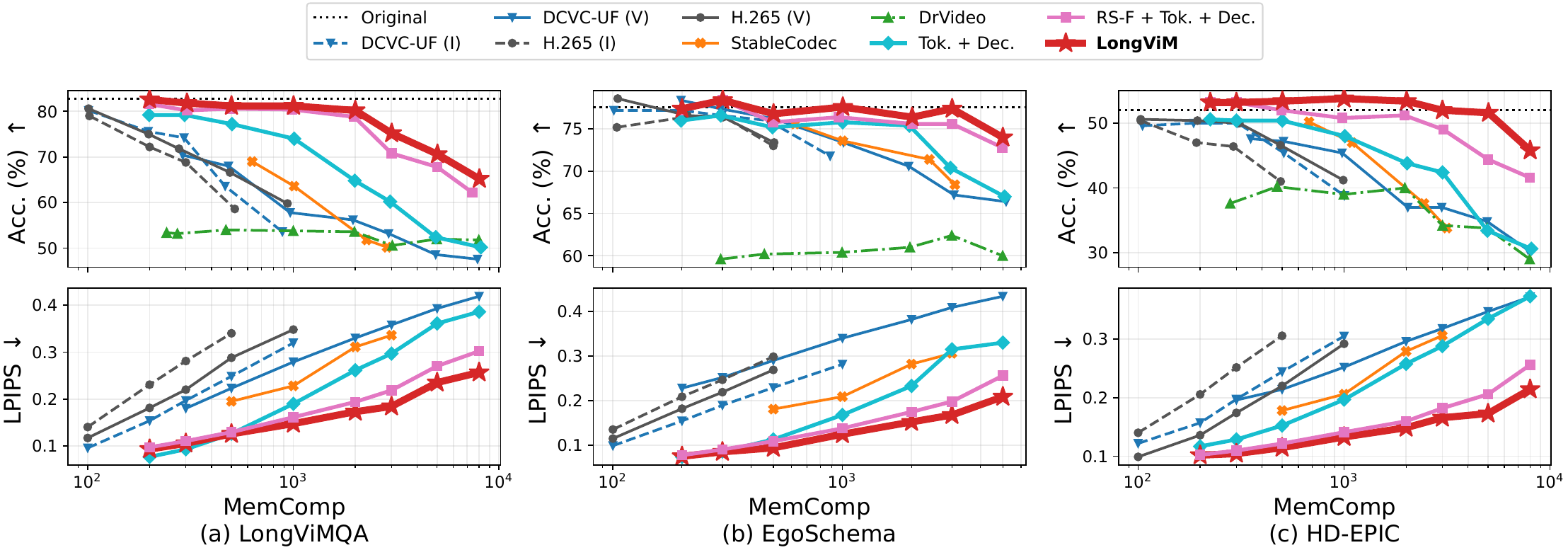}
    \caption{
        VQA accuracy of Qwen3-VL-32B (top; the dotted line is the accuracy
        on original frames) and LPIPS (bottom, lower is better) versus
        memory compression rate on (a) LongViMQA, (b) EgoSchema, and (c) HD-EPIC.
        I/V denote image/video mode.
    }
    \label{fig:psnr-rd}
\end{figure*}

\textbf{Target-frame QA.}
We evaluate on three egocentric VQA benchmarks: LongViMQA (Section~\ref{sec:dataset}), the 500-question EgoSchema test set~\citep{mangalam2023egoschema}, and 500 randomly sampled HD-EPIC questions~\citep{perrett2025hdepic}.
We sample video at 1\,FPS and resize frames to $512\times512$.
Each visual-memory method stores the sampled frames in compact form and reconstructs the relevant frames at query time.
We provide the reconstructed frames and the question to Qwen3-VL-32B~\citep{bai2025qwen3} and Gemini~3.1 Pro~\citep{gemini31pro}, using identical prompts.

\textbf{Retrieval-based QA.}
For \emph{LongViMQA + BGE retrieval}~\citep{chen2024bge}, we construct a candidate memory for each method and target compression rate by encoding all sampled frames from the start of the recording through the latest question timestamp. BGE~\citep{chen2024bge} is widely used for benchmarking but is not heavily optimized toward ultra compact memory system due to its overhead.
BGE ranks candidate reconstructed frames from memory by similarity to the question, and the VQA model answers using the reconstruction of the top-ranked frame.
The uncompressed baseline retrieves directly from the original frames.

\textbf{SOTA baselines.}
We compare LongViM with H.265~\citep{sullivan2012hevc}, a conventional codec, and DCVC-UF~\citep{li2026ultra}, a state-of-the-art learned codec.
We evaluate both in intra-frame image mode (I) and inter-frame video mode (V), varying CRF for H.265 and QP for DCVC-UF to control memory size.
For StableCodec~\citep{zhang2025stablecodec}, a state-of-the-art diffusion based codec, we vary the checkpoint and measure storage.
For the text-memory baseline DrVideo~\citep{ma2025drvideo}, we vary the caption budget and pass per-frame captions to the VQA model.

\textbf{Evaluation metrics.}
We measure assistant performance with VQA accuracy and reconstruction quality with PSNR, MS-SSIM~\citep{wang2003multiscale}, and LPIPS~\citep{zhang2018unreasonable}.
The memory compression rate (\emph{MemComp}) is the ratio of raw RGB video size to total persistent memory size, including keyframe and non-keyframe bitstreams, coding headers, hyperprior side information, and all stored keyframe indices and embeddings.
We evaluate target rates from $200\times$ to $8000\times$ and report measured rates in Table~\ref{tab:main-results}.
LongViM uses $\alpha=0.92$ for keyframe selection, $K=3$ matched keyframes for reconstruction, and 10 Decoder sampling steps.
Appendix details training for the Rate Selector, Tokenizer, and Decoder.

\subsection{Compare LongViM with SOTA Methods}
\label{sec:exp-results}

LongViM achieves the highest VQA accuracy on all three benchmarks with both VLMs at every reported MemComp target of $1000\times$ or higher (Table~\ref{tab:main-results}).
At $5000\times$, it retains \textbf{85--99\% of uncompressed-frame accuracy} across all six settings.
H.265 and DCVC-UF (Image mode) cannot reach compression rates above $1000\times$ (dashes in Table~\ref{tab:main-results}), while LongViM reaches $8024\times$.

On LongViMQA at $2000\times$, LongViM achieves \textbf{approximately 43\% higher VQA accuracy} than the strongest baseline, DCVC-UF (video mode), with both VLMs (80.2\% vs.\ 56.2\% and 79.0\% vs.\ 55.2\%).
At $8000\times$, LongViM still exceeds the best $1000\times$ baseline for each VLM using \textbf{about one-eighth as much storage}.

Figure~\ref{fig:psnr-rd} shows that these accuracy gains accompany lower perceptual distortion. At $5000\times$, LongViM achieves lower LPIPS than SOTA methods on all three benchmarks.

\subsection{Recovering detail from compact tokens}
\label{sec:decoder_improve}
At the $1000\times$ MemComp, reconstructing each frame from its own token (\emph{Tok. + Dec.}) achieves 74.0\% Qwen3-VL-32B accuracy on LongViMQA, compared with 57.8\% for DCVC-UF in video mode (Table~\ref{tab:component-qwen}).
This amounts to \textbf{28\% higher relative accuracy} even before LongViM draws on historical observations, highlighting the effectiveness of decoder.

\subsection{Historical references unlock high compression}
\label{sec:ref_improve}

\newcommand{\tabcomponentqwenbody}{%
    \begingroup
    \scriptsize
    \setlength{\tabcolsep}{1.5pt}
    \begin{tabular}{@{}r cccccc@{}}
        \toprule
        MemComp & \shortstack{H.265\\(V)} & \shortstack{DCVC-UF\\(V)} & \shortstack{Tok. +\\Dec.}  & \shortstack{RS-F +\\Tok. + Dec.} & LongViM \\
        \midrule
        $1\times$    & 82.8 & 82.8 & 82.8 & 82.8 & 82.8 \\
        $300\times$  & 71.8 & 70.4 & 79.2 & 80.2 & \textbf{81.8} \\
        $1000\times$ & 59.8 & 57.8 & 74.0 & 80.4 & \textbf{81.2} \\
        $3000\times$ & - & 53.2 & 60.2 & 70.8 & \textbf{75.2} \\
        $8000\times$ & - & 47.6 & 50.2 & 62.2 & \textbf{65.2} \\
        \bottomrule
    \end{tabular}
    \endgroup}
\newcommand{\tabcomponentqwencaption}{%
    \caption{\textcolor{black}{LongViM improvement analysis: Qwen3-VL-32B accuracy (\%) on
        LongViMQA.}}
    \label{tab:component-qwen}}
\begin{figure}[!htbp]
\centering
\sbox{\pairTmp}{\tabcomponentqwenbody}%
\setlength{\pairH}{\dimexpr\ht\pairTmp+\dp\pairTmp\relax}%
\begin{minipage}[t]{\dimexpr\textwidth-\wd\pairTmp-1.2em\relax}\vspace{0pt}\centering
    \captionsetup{font=footnotesize}%
    \newsavebox{\kfdistbox}%
    \newcommand{\kftab}[1]{\sbox{\kfdistbox}{\scriptsize\setlength{\tabcolsep}{1.5pt}\renewcommand{\arraystretch}{#1}%
    \begin{tabular}[b]{@{}lrrr@{}}
        \toprule
        Distance & KF1 & KF2 & KF3 \\
        \midrule
        P25 & 0.3\,min  & 2.8\,min  & 5.8\,min \\
        P50 & 18.1\,min & 34.3\,min & 48.9\,min \\
        P75 & 1.61\,hr  & 3.24\,hr  & 6.07\,hr \\
        Max & 51.8\,hr  & 51.8\,hr  & 51.8\,hr \\
        \bottomrule
    \end{tabular}}}%
    \kftab{1}\setlength{\kfa}{\dimexpr\ht\kfdistbox+\dp\kfdistbox\relax}%
    \kftab{2}\setlength{\kfb}{\dimexpr\ht\kfdistbox+\dp\kfdistbox-\kfa\relax}%
    \setlength{\kfs}{\dimexpr1pt+\dimexpr\pairH-\kfa\relax*65536/\kfb\relax}%
    \kftab{\stripdim{\kfs}}%
    \begin{minipage}[t]{\wd\kfdistbox}
        \captionsetup{type=table}%
        \vspace{0pt}\centering
        \parbox[b][\pairH][b]{\linewidth}{\centering\adjustbox{max width=\linewidth}{\usebox{\kfdistbox}}}
        \caption{\textcolor{black}{Temporal distance to the three matched keyframes.}}
        \label{tab:keyframe-time-range}
    \end{minipage}\hfill
    \begin{minipage}[t]{\dimexpr\linewidth-\wd\kfdistbox-0.8em\relax}
        \vspace{0pt}\centering
        \parbox[b][\pairH][b]{\linewidth}{\centering\includegraphics[width=\linewidth,height=\pairH,keepaspectratio]{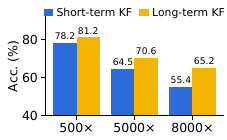}}
        \caption{\textcolor{black}{Impact of short-term and long-term keyframes.}}
        \label{fig:kf-bar}
    \end{minipage}
\end{minipage}\hfill
\begin{minipage}[t]{\wd\pairTmp}\vspace{0pt}
\usebox{\pairTmp}
\captionsetup{type=table}\tabcomponentqwencaption
\end{minipage}
\end{figure}

\subsubsection{Long-horizon references improve VQA}
We compare independent frame reconstruction (\emph{Tok. + Dec.}) with reconstruction from fixed-rate tokens and matched historical keyframes (\emph{RS-F + Tok. + Dec.}).
At the $2000\times$ target, reusing visual detail from historical keyframes delivers a significant accuracy gain, raising Qwen3-VL-32B accuracy on LongViMQA from \textbf{64.8\%} to \textbf{78.8\%} (Figure~\ref{fig:psnr-rd}).

This approach exceeds the 77.2\% accuracy achieved by independent reconstruction at $500\times$ while using approximately one-quarter of the storage.
The advantage persists at $8000\times$ compression, where long-horizon historical references raise accuracy from 50.2\% to 62.2\%.
On HD-EPIC, reusing long-horizon references improves perceptual fidelity, reducing LPIPS from 0.2577 to 0.1597 at the $2000\times$ target.

\subsubsection{References from hours to days earlier}
On the seven-day EgoLife recording used for LongViMQA, the Decoder reconstructs non-keyframes using visual evidence recorded \textbf{up to 51.8 hours earlier} (Table~\ref{tab:keyframe-time-range}).
The 75th-percentile gaps for the three most similar keyframes (KF1, KF2, and KF3) are 1.61, 3.24, and 6.07 hours, respectively. Thus, for roughly one in four non-keyframes, the third matched reference comes from \textbf{at least six hours earlier}.
Keyframes account for only 0.8\% of frames on LongViMQA, 1.6\% on EgoSchema, and 0.7\% on HD-EPIC. In all three cases, conventional video compression methods such as H.265 and DCVC-UF reference only nearby frames and cannot directly reuse visual evidence from more than a few minutes earlier.

Figure~\ref{fig:kf-bar} compares VQA accuracy when using only the most similar keyframe (KF1) with accuracy when using all three matched keyframes. The 75th-percentile temporal gap for KF3 is $3.8\times$ that for KF1.
Adding these longer-range references raises accuracy from 55.4\% to 65.2\% at $8000\times$, showing that long-horizon references improve VQA accuracy.

\begin{figure}[!htbp]
\centering
\sbox{\pairR}{\begin{halfcol}
\captionsetup{type=table}%
    \centering
    \begingroup
    \scriptsize
    \setlength{\tabcolsep}{2pt}
    \begin{adjustbox}{max width=\linewidth}\begin{tabular}{@{}lccccc@{}}
        \toprule
        MemComp & \shortstack{H.265\\(V)} & \shortstack{DCVC-UF\\(V)} & \shortstack{Stable\\Codec} & \shortstack{RS-F +\\Tok. + Dec.} & LongViM \\
        \midrule
        $1\times$ & 86.9 / 68.2 & 86.9 / 68.2 & 86.9 / 68.2 & 86.9 / 68.2 & 86.9 / 68.2 \\
        $300\times$ & 77.4 / 51.8 & 75.4 / 52.7 & - / - & 84.4 / 65.5 & \textbf{86.2} / \textbf{66.4} \\
        $500\times$ & 71.0 / 50.9 & 72.8 / 50.9 & 73.1 / 54.5 & \textbf{85.4} / 63.6 & \textbf{85.4} / \textbf{66.4} \\
        $1000\times$ & 64.1 / 44.5 & 62.1 / 42.7 & 69.0 / 44.5 & 84.9 / 64.5 & \textbf{85.9} / \textbf{64.5} \\
        $3000\times$ & - / - & 57.2 / 39.1 & 54.4 / 35.5 & 76.7 / 50.0 & \textbf{78.2} / \textbf{64.5} \\
        $8000\times$ & - / - & 49.5 / 40.9 & - / - & 66.4 / 47.3 & \textbf{68.2} / \textbf{54.5} \\
        \bottomrule
    \end{tabular}\end{adjustbox}
    \endgroup
    \caption{Qwen3-VL-32B accuracy (\%) on LongViMQA questions
    grouped by changes in the target object's attributes. Each cell
    reports unchanged attributes (390 questions) / changed attributes
    (110 questions). }
    \label{tab:attribute-change}

\vspace{8pt}
\captionsetup{type=table}%
    \centering
    \begingroup
    \scriptsize
    \setlength{\tabcolsep}{0.6pt}
    \begin{adjustbox}{max width=\linewidth}\begin{tabular*}{\columnwidth}{@{\extracolsep{\fill}}lcccccccc@{}}
        \toprule
        MC & \multicolumn{2}{c}{H.265 (V)} & \multicolumn{2}{c}{DCVC-UF (V)} & \multicolumn{2}{c}{StableCodec} & \multicolumn{2}{c}{LongViM} \\
        \cmidrule(lr){2-3}\cmidrule(lr){4-5}\cmidrule(lr){6-7}\cmidrule(lr){8-9}
        & w/o & w/ & w/o & w/ & w/o & w/ & w/o & w/ \\
        \midrule
        $1\times$ & 82.8 & 65.0 & 82.8 & 65.0 & 82.8 & 65.0 & 82.8 & 65.0 \\
        $300\times$ & 71.8 & 58.2 & 70.4 & 60.2 & - & - & \textbf{81.8} & \textbf{66.8} \\
        $500\times$ & 66.6 & 56.2 & 68.0 & 58.8 & 69.0 & 56.6 & \textbf{81.2} & \textbf{66.4} \\
        $1000\times$ & 59.8 & 48.4 & 57.8 & 52.0 & 63.6 & 53.0 & \textbf{81.2} & \textbf{64.6} \\
        $3000\times$ & - & - & 53.2 & 46.6 & 50.2 & 43.8 & \textbf{75.2} & \textbf{60.2} \\
        $8000\times$ & - & - & 47.6 & 42.2 & - & - & \textbf{65.2} & \textbf{58.2} \\
        \bottomrule
    \end{tabular*}\end{adjustbox}
    \endgroup
    \caption{Qwen3-VL-32B VQA accuracy (\%) on LongViMQA
    without (w/o) and with (w/) BGE top-1 frame retrieval.
    MC denotes memory compression rate.}
    \label{tab:retrieval-results}

\end{halfcol}}%
\sbox{\pairTmp}{\begin{minipage}[t]{\hcw}\vspace{0pt}
    \caption{
        (a, e) The input and (b, f) its matched keyframe.
        (c, d) the Tokenizer output and its
        reconstruction by RS-F + Tok. + Dec. (g, h) LongViM assigns a
        larger token to preserve hand movement from the keyframe.
        (i) Qwen3-VL-32B accuracy for RS-F + Tok. + Dec., LongViM,
        and a per-question oracle.
    }
    \label{fig:nrsa-example}
\end{minipage}}%
\setlength{\pairH}{\dimexpr\ht\pairR+\dp\pairR-\ht\pairTmp-\dp\pairTmp\relax}%
\begin{halfcol}
\includegraphics[width=\linewidth,height=\pairH,keepaspectratio]{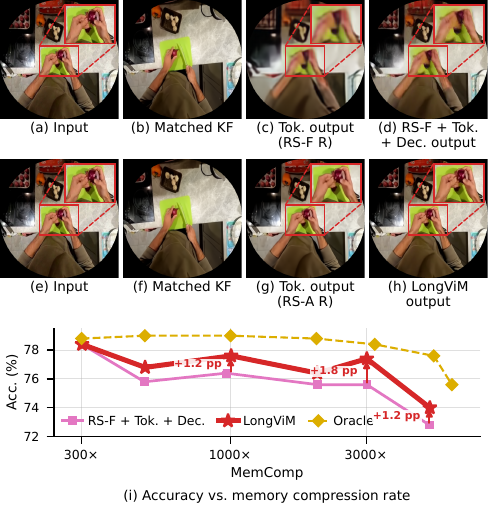}\par\nointerlineskip
\usebox{\pairTmp}
\end{halfcol}\hfill\usebox{\pairR}
\end{figure}

\subsection{Dynamic token allocation preserves changes}
\label{sec:rsa_improve}
To isolate the benefit of dynamic token allocation, we compare \emph{RS-F + Tok. + Dec.} with \emph{RS-A + Tok. + Dec.} (LongViM), holding the Tokenizer, Decoder, and matched keyframes fixed.
Adapting each recurring frame's token size raises Qwen3-VL-32B accuracy on LongViMQA from 70.8\% to 75.2\% at the $3000\times$ target and from 62.2\% to 65.2\% at $8000\times$ (Figure~\ref{fig:psnr-rd} and Table~\ref{tab:component-qwen}).

\textbf{The largest gains occur when object attributes change.}
At $3000\times$, RS-A raises accuracy from 50.0\% to 64.5\% on the 110 questions where the target object differs from its matched keyframes, a \textbf{29\% relative gain} (Table~\ref{tab:attribute-change}).
On the 390 questions with unchanged attributes, accuracy rises from 76.7\% to 78.2\%.
Figure~\ref{fig:nrsa-example} illustrates the distinction: the kitchen remains familiar, but the wearer's hands have moved. The fixed-rate token loses their new position in panels~(c,d), while RS-A assigns a larger token that allows the Decoder to recover it in panels~(g,h).

On EgoSchema, a per-question oracle illustrates the potential storage savings of dynamic allocation (Figure~\ref{fig:nrsa-example}(i)).
Selecting the smallest representation that preserves each question's outcome maintains 78.4\% accuracy while increasing MemComp from $301\times$ to $3205\times$.
Using only the incoming frame and its historical references, RS-A reaches 74.0\% at $5001\times$, compared with 72.8\% at $4980\times$ for RS-F.
In the appendix, we report results across both VQA models.

\subsection{LongViM’s advantage persists with retrieval-based QA.}
Our evaluation is not limited to known target frames. Table~\ref{tab:retrieval-results} compares Qwen3-VL-32B VQA accuracy
without retrieval (w/o, using the target frame as in
Table~\ref{tab:main-results}) and with BGE retrieval~\citep{chen2024bge} (w/, using the
most similar frame from the candidate memory). We use BGE-VL-large~\citep{chen2024bge} to embed the encoded frames and the question, and retrieve frames based on their embedding similarity. LongViM achieves the highest Qwen3-VL-32B accuracy at every reported compression target in both cases.
Finding the relevant visual evidence remains challenging even with uncompressed video, where accuracy drops from 82.8\% with the target frame to 65.0\% with retrieval.
Under the same retrieval protocol, LongViM achieves \textbf{66.4\% accuracy at \boldmath{$500\times$} compression}, exceeding the uncompressed retrieval baseline.
Even at $8000\times$ compression, LongViM reaches 58.2\% accuracy versus 42.2\% for DCVC-UF in video mode, marking a \textbf{37.9\% relative gain}. LongViM's
advantage persists when the assistant must retrieve visual evidence.

\subsection{Impact of keyframe number.}
\label{sec:exp-ablation}
\begin{wraptable}{r}{\hcw}
\centering
\vspace{-10pt}
    \begingroup
    \scriptsize
    \setlength{\tabcolsep}{2pt}
    \begin{adjustbox}{max width=\linewidth}\begin{tabular}{@{}c cccc cccc@{}}
        \toprule
        & \multicolumn{4}{c}{$500\times$} & \multicolumn{4}{c}{$5000\times$} \\
        \cmidrule(lr){2-5}\cmidrule(l){6-9}
        \# KF & Acc. & PSNR & LPIPS & MS-SSIM & Acc. & PSNR & LPIPS & MS-SSIM \\
        \midrule
        1 & 78.2 & 34.18 & 0.1336 & 0.9873 & 64.5 & 28.34 & 0.2524 & 0.8894 \\
        2 & 80.8 & 34.82 & 0.1275 & 0.9968 & 69.4 & 28.95 & 0.2438 & 0.8979 \\
        3 & \textbf{81.2} & \textbf{35.16} & \textbf{0.1256} & \textbf{0.9991}
          & \textbf{70.6} & \textbf{29.25} & \textbf{0.2351} & \textbf{0.9030} \\
        \bottomrule
    \end{tabular}\end{adjustbox}
    \endgroup
    \caption{Impact of the number of keyframes input to the Decoder.}
    \label{tab:rate-kf-ablation}
\vspace{-8pt}
\end{wraptable}
Table~\ref{tab:rate-kf-ablation} varies the number of matched keyframes
given to the Decoder from one to three, at $500\times$ and $5000\times$ for LongViM. We report VQA
accuracy with Qwen3-VL-32B on LongViMQA, together with PSNR, LPIPS, and
MS-SSIM. More keyframes give better results on every metric at both
memory compression rates. Gain also starts to diminish when more keyframes are allocated. We therefore use three keyframes in the other experiments.

\section{Conclusion}
\label{sec:conclusion}
We present LongViM, a framework that exploits long-horizon temporal redundancy across hours and days to build compact Visual Token Memory for personal assistants.
Its Rate Selector and variable-rate Tokenizer preserve new evidence while compressing recurring content, and its keyframe-conditioned Decoder reuses historical observations to recover visual details at query time.
We also introduced LongViMQA, a benchmark of 500 fine-grained questions spanning seven days of personal recordings.
Across three benchmarks and two vision-language models, LongViM achieves approximately $5000\times$ compression relative to raw RGB video while retaining 85--99\% of uncompressed-frame VQA accuracy.
On LongViMQA, it delivers 43\% higher VQA accuracy than the strongest evaluated baseline at $2000\times$ compression, with advantages extending to retrieval-based QA.
Together, these results demonstrate that reusing the long-horizon temproal redundancy while preserving what changes substantially improves the accuracy--storage trade-off for personal visual assistance.

\subsection*{AI Use Statement}
The research ideas and core method are entirely the authors' own, and no AI was used to generate
research ideas. Generative AI was used for three purposes: (1) to implement approximately $40\%$ of
the code under the authors' direction, (2) to generate datasets described in the paper, and (3) to polish the paper's language. All AI-assisted content was
reviewed by all authors, AI-generated code was additionally validated using author-written test
cases, AI-generated data are reviewed and revised by authors. The authors take responsibility for the final content of this work, including any text, claims,
code, or artifacts produced with the aid of generative AI.

\clearpage
\newpage
\bibliographystyle{assets/plainnat}
\bibliography{references}

\clearpage
\newpage
\beginappendix

\section{Implementation Details}
\label{app:impl}

\paragraph{Tokenizer training.}
We train the Tokenizer on a dataset of egocentric images combining Aria Everyday Activities~\citep{lv2024aria}, Nymeria~\citep{ma2024nymeria}, and Reading Recognition in the Wild~\citep{yang2026readingrecognitionwild} at
$512\times512$ with $\mathcal{L}_{\mathrm{tok}}$, using AdamW
\citep{loshchilov2019adamw} with a learning rate of $10^{-4}$. Training
takes 120 epochs on 64 H200 GPUs.

\paragraph{Decoder training.}
We build the Decoder training set from Aria Everyday Activities~\citep{lv2024aria}, Nymeria~\citep{ma2024nymeria}, and Reading Recognition in the Wild~\citep{yang2026readingrecognitionwild}, 1.5M samples
in total; the training videos do not overlap with any evaluation video.
Each sample consists of an original frame, its Tokenizer representation
at a non-keyframe rate, and zero to three matched keyframes selected by
the Rate Selector. We train the Decoder with the flow-matching loss $\mathcal{L}_{\mathrm{dec}}$
\citep{lipman2023flow}, applying LoRA with rank 16 and scaling factor 32
to the attention and MLP layers of the DiT. We use AdamW with a learning
rate of $10^{-4}$, weight decay 0.01, and a cosine schedule, and train
for 20 epochs on 32 H200 GPUs.

\paragraph{Rate Selector training.}
We train RS-A using 3000 questions from EgoEverything~\citep{tang2026egoeverythingbenchmarkhumanbehavior}, which is a multi-choice question answering benchmark targeting the videos from Aria Everyday Activities~\citep{lv2024aria}, and Nymeria~\citep{ma2024nymeria}. We train RS-A with AdamW, using a learning rate of $3\times10^{-4}$, for 50 epochs on 4 H100 GPUs. 

\section{Long-Horizon References Improve VQA}
\label{app:long-horizon}

To isolate the benefit of matching keyframes across days, we compare LongViM, which searches for matches over the whole seven-day recording, with a variant that searches only within the preceding hour.
All other settings are identical, including the Tokenizer, Decoder, Rate Selector, and using three matched keyframes to the decoder.
A one-hour window offers far fewer candidates, so to keep the same keyframe ratio (0.8\% of frames) and the same memory compression rate, we lower the similarity threshold for this variant.
Its matched keyframes are therefore less similar to the current frame and provide less accurate historical references.

Table~\ref{tab:long-horizon} shows that the short-term variant loses accuracy at every MemComp level on LongViMQA.
The gap grows from 2.6 points at $300\times$ (79.2\% vs.\ 81.8\%) to \textbf{8.4 points} at $3000\times$ (66.8\% vs.\ 75.2\%), and remains 4.8 points at $8000\times$.
At low compression, the Tokenizer stores most of the frame itself and the references matter less; as the token shrinks, less similar short-term keyframes lead to worse reconstructions and lower VQA accuracy.

\section{Keyframe-Only Memory}
\label{app:kf-only}

A simpler way to exploit long-horizon redundancy is to store only keyframes.
In this keyframe-only memory, each frame is matched to stored keyframes with the same similarity search as LongViM; frames without a match become keyframes, and every other frame keeps only the indices of its matched keyframes.
To answer a question, the VLM sees the matched keyframe of the queried frame in place of the frame itself.
We tune the similarity threshold to change the keyframe ratio so that the memory reaches each target MemComp.

\textbf{Matched keyframes carry evidence.}
Table~\ref{tab:kf-only} compares this memory with our three variants on LongViMQA.
Answering from the matched keyframe alone reaches 73.8\% at $1000\times$.
This shows the effectiveness of keyframes selection in RS-F's, and the matching mechanism between each frame and its keyframes, and the value of long-horizon historical references.

\textbf{The per-frame token corrects the keyframe.}
A matched keyframe shows a similar view but not the current one, so any change since it was recorded, such as a moved object, is missing.
Adding a compact token of the current frame and reconstructing it with the Decoder recovers these changes: RS-F + Tok. + Dec. is more accurate than the keyframe-only memory at every MemComp level, by up to 9.4 points at $2000\times$, and LongViM improves the accuracy at every level, by 6.8 to 10.8 points.

\begin{table}[!htbp]
\centering
\begin{halfcol}
    \begingroup
    \scriptsize
    \setlength{\tabcolsep}{4pt}
    \begin{tabular*}{\columnwidth}{@{\extracolsep{\fill}} r cc c @{}}
        \toprule
        MemComp & \shortstack{Within 1 hour\\(short-term)} & \shortstack{Within 7 days\\(LongViM)} & $\Delta$ \\
        \midrule
        $300\times$  & 79.2 & \textbf{81.8} & +2.6 \\
        $500\times$  & 77.8 & \textbf{81.2} & +3.4 \\
        $1000\times$ & 76.4 & \textbf{81.2} & +4.8 \\
        $3000\times$ & 66.8 & \textbf{75.2} & +8.4 \\
        $8000\times$ & 60.4 & \textbf{65.2} & +4.8 \\
        \bottomrule
    \end{tabular*}
    \endgroup
    \caption{Qwen3-VL-32B accuracy (\%) on LongViMQA when keyframe matches are searched within the preceding hour or over the whole seven days. Both variants share all other settings, the keyframe ratio, and the memory compression rate.}
    \label{tab:long-horizon}
\end{halfcol}\hfill
\begin{halfcol}
    \begingroup
    \scriptsize
    \setlength{\tabcolsep}{3pt}
    \begin{tabular*}{\columnwidth}{@{\extracolsep{\fill}} r r c ccc @{}}
        \toprule
        & \multicolumn{2}{c}{KF-only} & & & \\
        \cmidrule(lr){2-3}
        MemComp & KF ratio & Acc. & \shortstack{Tok. +\\Dec.} & \shortstack{RS-F +\\Tok. + Dec.} & LongViM \\
        \midrule
        $200\times$ & 87.6\% & 75.0 & 79.2 & 81.6 & \textbf{82.6} \\
        $300\times$ & 58.4\% & 75.0 & 79.2 & 80.2 & \textbf{81.8} \\
        $500\times$ & 35.0\% & 73.2 & 77.2 & 80.6 & \textbf{81.2} \\
        $1000\times$ & 17.5\% & 73.8 & 74.0 & 80.4 & \textbf{81.2} \\
        $2000\times$ & 8.8\% & 69.4 & 64.8 & 78.8 & \textbf{80.2} \\
        $3000\times$ & 5.7\% & 67.6 & 60.2 & 70.8 & \textbf{75.2} \\
        $5000\times$ & 3.5\% & 62.6 & 52.4 & 67.8 & \textbf{70.6} \\
        $8000\times$ & 2.1\% & 58.4 & 50.2 & 62.2 & \textbf{65.2} \\
        \bottomrule
    \end{tabular*}
    \endgroup
    \caption{Qwen3-VL-32B accuracy (\%) on LongViMQA of a keyframe-only memory, which answers each question from the matched keyframe of the queried frame, compared with our three variants (Table~\ref{tab:component-ablation}). KF ratio is the fraction of frames stored as keyframes, set by the similarity threshold to reach each MemComp.}
    \label{tab:kf-only}
\end{halfcol}
\end{table}

\section{Additional Results}
\label{app:extra}

\textbf{Component gains hold across benchmarks and VLMs.}
Table~\ref{tab:component-ablation} extends the analysis of Sections~\mainref{sec:decoder_improve}, \mainref{sec:ref_improve}, and \mainref{sec:rsa_improve} to all three benchmarks and both VQA models.
LongViM achieves the best or tied-best accuracy among the three variants in 45 of the 46 compressed settings.
Historical references contribute the largest gain: averaged over targets of $1000\times$ and above, RS-F + Tok. + Dec. improves on Tok. + Dec. by 11.7 and 13.0 points on LongViMQA (Qwen3-VL-32B and Gemini~3.1~Pro), 7.8 and 11.6 points on HD-EPIC, and 2.9 and 3.1 points on EgoSchema.
RS-A adds a further 2.5 and 1.5, 3.9 and 5.8, and 1.3 and 1.8 points, respectively, with the largest single gain on HD-EPIC at $3000\times$ with Gemini~3.1~Pro (\textbf{+10.4 points}).

\begin{table}[!htbp]
\centering
\sbox{\pairTmp}{\begingroup
    \fontsize{6.5}{7.5}\selectfont
    \setlength{\tabcolsep}{1.5pt}
    \begin{tabular}{@{}l r ccc ccc @{}}
        \toprule
        & & \multicolumn{3}{c}{Qwen3-VL-32B} & \multicolumn{3}{c}{Gemini~3.1~Pro} \\
        \cmidrule(lr){3-5}\cmidrule(l){6-8}
        Benchmark & MemComp & \shortstack{Tok. +\\Dec.} & \shortstack{RS-F +\\Tok. + Dec.} & LongViM & \shortstack{Tok. +\\Dec.} & \shortstack{RS-F +\\Tok. + Dec.} & LongViM \\
        \midrule
        \multirow{9}{*}{LongViMQA} & $1\times$ & 82.8 & 82.8 & 82.8 & 84.0 & 84.0 & 84.0 \\
         & $200\times$ & 79.2 & 81.6 & \textbf{82.6} & 81.6 & 82.8 & \textbf{83.6} \\
         & $300\times$ & 79.2 & 80.2 & \textbf{81.8} & 81.6 & 82.6 & \textbf{83.2} \\
         & $500\times$ & 77.2 & 80.6 & \textbf{81.2} & 80.0 & 81.8 & \textbf{82.8} \\
         & $1000\times$ & 74.0 & 80.4 & \textbf{81.2} & 74.4 & 79.4 & \textbf{80.4} \\
         & $2000\times$ & 64.8 & 78.8 & \textbf{80.2} & 65.6 & 77.2 & \textbf{79.0} \\
         & $3000\times$ & 60.2 & 70.8 & \textbf{75.2} & 56.2 & 75.0 & \textbf{76.4} \\
         & $5000\times$ & 52.4 & 67.8 & \textbf{70.6} & 56.2 & 69.8 & \textbf{72.0} \\
         & $8000\times$ & 50.2 & 62.2 & \textbf{65.2} & 49.0 & 64.8 & \textbf{66.0} \\
        \midrule
        \multirow{8}{*}{EgoSchema} & $1\times$ & 77.6 & 77.6 & 77.6 & 74.8 & 74.8 & 74.8 \\
         & $200\times$ & 76.0 & 77.2 & \textbf{77.4} & 70.8 & 71.2 & \textbf{71.4} \\
         & $300\times$ & 76.6 & \textbf{78.4} & \textbf{78.4} & \textbf{70.2} & 69.2 & \textbf{70.2} \\
         & $500\times$ & 75.2 & 75.8 & \textbf{76.8} & 68.0 & 68.6 & \textbf{70.4} \\
         & $1000\times$ & 75.8 & 76.4 & \textbf{77.6} & 67.8 & 69.6 & \textbf{70.2} \\
         & $2000\times$ & 75.4 & 75.6 & \textbf{76.4} & 63.6 & 68.6 & \textbf{69.8} \\
         & $3000\times$ & 70.4 & 75.6 & \textbf{77.4} & 64.8 & 66.4 & \textbf{69.8} \\
         & $5000\times$ & 67.0 & 72.8 & \textbf{74.0} & 61.6 & 65.4 & \textbf{67.2} \\
        \midrule
        \multirow{9}{*}{HD-EPIC} & $1\times$ & 52.0 & 52.0 & 52.0 & 67.6 & 67.6 & 67.6 \\
         & $200\times$ & 50.6 & \textbf{53.2} & \textbf{53.2} & 67.8 & \textbf{68.2} & \textbf{68.2} \\
         & $300\times$ & 50.4 & \textbf{53.2} & \textbf{53.2} & \textbf{68.4} & 67.4 & 68.2 \\
         & $500\times$ & 50.4 & 52.0 & \textbf{53.4} & 63.8 & 65.6 & \textbf{68.2} \\
         & $1000\times$ & 48.0 & 50.8 & \textbf{53.8} & 59.6 & 65.2 & \textbf{68.2} \\
         & $2000\times$ & 43.8 & 51.2 & \textbf{53.4} & 43.8 & 60.2 & \textbf{65.6} \\
         & $3000\times$ & 42.4 & 49.0 & \textbf{52.0} & 41.4 & 55.0 & \textbf{65.4} \\
         & $5000\times$ & 33.4 & 44.4 & \textbf{51.6} & 40.2 & 51.0 & \textbf{58.2} \\
         & $8000\times$ & 30.6 & 41.6 & \textbf{45.8} & 37.0 & 48.6 & \textbf{51.4} \\
        \bottomrule
    \end{tabular}
    \endgroup}%
\begin{minipage}{\wd\pairTmp}
\centering\usebox{\pairTmp}
    \caption{Impact of components on VQA accuracy (\%) at target MemComp
        levels. Tok. + Dec. reconstructs each frame without keyframe
        references. RS-F + Tok. + Dec. adds matched keyframe references
        with fixed-rate storage. LongViM further adds adaptive rate
        selection with RS-A. The $1\times$ rows give original-frame
        accuracy; the best accuracy among the three variants is in bold.}
    \label{tab:component-ablation}
\end{minipage}
\end{table}

\textbf{LongViM's gains are stable.}
Table~\mainref{tab:main-results} reports the accuracy; Table~\ref{tab:main-results-ci} adds the 95\% Wilson confidence interval~\citep{wilson1927probable} for each method. The Wilson interval bounds each accuracy given the number of questions answered correctly out of the total; non-overlapping intervals indicate that a gap between two methods is unlikely to be due to the finite question set.
At targets of $1000\times$ and above, LongViM's confidence interval lies entirely above that of the strongest baseline in 20 of 28 settings.

\providecommand{\cistat}[3]{\begin{tabular}[t]{@{}c@{}}#1\if\relax\detokenize{#2}\relax\else{\fontsize{4.2}{4.6}\selectfont$\pm$#2}\fi\\[-1.5pt]{\fontsize{3.9}{4.3}\selectfont\if\relax\detokenize{#3}\relax\phantom{[0]}\else#3\fi}\end{tabular}}
\begin{table*}[!htbp]
    \centering
    \begingroup
    \fontsize{5.6}{6.4}\selectfont
    \setlength{\tabcolsep}{0.3pt}
    \newcommand{\mainmethod}[1]{{\fontsize{5}{5.6}\selectfont #1}}
    \begin{adjustbox}{max width=\linewidth}\begin{tabular}{@{}l r ccccccc ccccccc @{}}
        \toprule
        & & \multicolumn{7}{c}{Qwen3-VL-32B} & \multicolumn{7}{c}{Gemini~3.1~Pro} \\
        \cmidrule(lr){3-9}\cmidrule(l){10-16}
        Bench. & \mainmethod{MemComp} & \mainmethod{\shortstack{H.265\\(I)}} & \mainmethod{\shortstack{H.265\\(V)}} & \mainmethod{\shortstack{DCVC-UF\\(I)}} & \mainmethod{\shortstack{DCVC-UF\\(V)}} & \mainmethod{\shortstack{Stable\\Codec}} & \mainmethod{\shortstack{Dr\\Video}} & \mainmethod{LongViM} & \mainmethod{\shortstack{H.265\\(I)}} & \mainmethod{\shortstack{H.265\\(V)}} & \mainmethod{\shortstack{DCVC-UF\\(I)}} & \mainmethod{\shortstack{DCVC-UF\\(V)}} & \mainmethod{\shortstack{Stable\\Codec}} & \mainmethod{\shortstack{Dr\\Video}} & \mainmethod{LongViM} \\
        \midrule
        \multirow{18}{*}{\rotatebox{90}{LongViMQA}} & $1\times$ & \cistat{82.8}{}{[79.2, 85.9]} & \cistat{82.8}{}{[79.2, 85.9]} & \cistat{82.8}{}{[79.2, 85.9]} & \cistat{82.8}{}{[79.2, 85.9]} & \cistat{82.8}{}{[79.2, 85.9]} & \cistat{82.8}{}{[79.2, 85.9]} & \cistat{82.8}{}{[79.2, 85.9]} & \cistat{84.0}{}{[80.5, 87.0]} & \cistat{84.0}{}{[80.5, 87.0]} & \cistat{84.0}{}{[80.5, 87.0]} & \cistat{84.0}{}{[80.5, 87.0]} & \cistat{84.0}{}{[80.5, 87.0]} & \cistat{84.0}{}{[80.5, 87.0]} & \cistat{84.0}{}{[80.5, 87.0]} \\
         & $200\times$ & \cistat{72.2}{}{[68.1, 75.9]} & \cistat{75.0}{}{[71.0, 78.6]} & \cistat{75.6}{}{[71.6, 79.2]} & - & - & \cistat{53.4}{}{[49.0, 57.7]} & \cistat{82.6}{}{[79.0, 85.7]} & \cistat{74.2}{}{[70.2, 77.8]} & \cistat{82.0}{}{[78.4, 85.1]} & \cistat{77.8}{}{[74.0, 81.2]} & - & - & \cistat{54.6}{}{[50.2, 58.9]} & \cistat{83.6}{}{[80.1, 86.6]} \\
         & $300\times$ & \cistat{68.8}{}{[64.6, 72.7]} & \cistat{71.8}{}{[67.7, 75.6]} & \cistat{74.2}{}{[70.2, 77.8]} & \cistat{70.4}{}{[66.3, 74.2]} & - & \cistat{53.2}{}{[48.8, 57.5]} & \cistat{81.8}{}{[78.2, 84.9]} & \cistat{69.6}{}{[65.4, 73.5]} & \cistat{78.8}{}{[75.0, 82.2]} & \cistat{74.2}{}{[70.2, 77.8]} & \cistat{77.6}{}{[73.7, 81.0]} & - & \cistat{57.2}{}{[52.8, 61.5]} & \cistat{83.2}{}{[79.7, 86.2]} \\
         & $500\times$ & \cistat{58.6}{}{[54.2, 62.8]} & \cistat{66.6}{}{[62.4, 70.6]} & \cistat{63.6}{}{[59.3, 67.7]} & \cistat{68.0}{}{[63.8, 71.9]} & \cistat{69.0}{}{[64.8, 72.9]} & \cistat{54.0}{}{[49.6, 58.3]} & \cistat{81.2}{}{[77.5, 84.4]} & \cistat{57.8}{}{[53.4, 62.1]} & \cistat{70.8}{}{[66.7, 74.6]} & \cistat{70.6}{}{[66.5, 74.4]} & \cistat{71.8}{}{[67.7, 75.6]} & \cistat{69.0}{}{[64.8, 72.9]} & \cistat{56.8}{}{[52.4, 61.1]} & \cistat{82.8}{}{[79.2, 85.9]} \\
         & $1000\times$ & - & \cistat{59.8}{}{[55.4, 64.0]} & \cistat{53.6}{}{[49.2, 57.9]} & \cistat{57.8}{}{[53.4, 62.1]} & \cistat{63.6}{}{[59.3, 67.7]} & \cistat{53.8}{}{[49.4, 58.1]} & \cistat{81.2}{}{[77.5, 84.4]} & - & \cistat{62.8}{}{[58.5, 66.9]} & \cistat{55.8}{}{[51.4, 60.1]} & \cistat{60.6}{}{[56.3, 64.8]} & \cistat{62.2}{}{[57.9, 66.3]} & \cistat{54.4}{}{[50.0, 58.7]} & \cistat{80.4}{}{[76.7, 83.6]} \\
         & $2000\times$ & - & - & - & \cistat{56.2}{}{[51.8, 60.5]} & \cistat{51.8}{}{[47.4, 56.1]} & \cistat{53.6}{}{[49.2, 57.9]} & \cistat{80.2}{}{[76.5, 83.5]} & - & - & - & \cistat{55.2}{}{[50.8, 59.5]} & \cistat{51.8}{}{[47.4, 56.1]} & \cistat{51.8}{}{[47.4, 56.1]} & \cistat{79.0}{}{[75.2, 82.3]} \\
         & $3000\times$ & - & - & - & \cistat{53.2}{}{[48.8, 57.5]} & \cistat{50.2}{}{[45.8, 54.6]} & \cistat{50.6}{}{[46.2, 55.0]} & \cistat{75.2}{}{[71.2, 78.8]} & - & - & - & \cistat{53.2}{}{[48.8, 57.5]} & \cistat{49.4}{}{[45.0, 53.8]} & \cistat{49.4}{}{[45.0, 53.8]} & \cistat{76.4}{}{[72.5, 79.9]} \\
         & $5000\times$ & - & - & - & \cistat{48.6}{}{[44.2, 53.0]} & - & \cistat{52.0}{}{[47.6, 56.3]} & \cistat{70.6}{}{[66.5, 74.4]} & - & - & - & \cistat{48.4}{}{[44.0, 52.8]} & - & \cistat{50.0}{}{[45.6, 54.4]} & \cistat{72.0}{}{[67.9, 75.8]} \\
         & $8000\times$ & - & - & - & \cistat{47.6}{}{[43.3, 52.0]} & - & \cistat{51.8}{}{[47.4, 56.1]} & \cistat{65.2}{}{[60.9, 69.2]} & - & - & - & \cistat{47.2}{}{[42.9, 51.6]} & - & \cistat{52.6}{}{[48.2, 56.9]} & \cistat{66.0}{}{[61.7, 70.0]} \\
        \midrule
        \multirow{16}{*}{\rotatebox{90}{EgoSchema}} & $1\times$ & \cistat{77.6}{}{[73.7, 81.0]} & \cistat{77.6}{}{[73.7, 81.0]} & \cistat{77.6}{}{[73.7, 81.0]} & \cistat{77.6}{}{[73.7, 81.0]} & \cistat{77.6}{}{[73.7, 81.0]} & \cistat{77.6}{}{[73.7, 81.0]} & \cistat{77.6}{}{[73.7, 81.0]} & \cistat{74.8}{}{[70.8, 78.4]} & \cistat{74.8}{}{[70.8, 78.4]} & \cistat{74.8}{}{[70.8, 78.4]} & \cistat{74.8}{}{[70.8, 78.4]} & \cistat{74.8}{}{[70.8, 78.4]} & \cistat{74.8}{}{[70.8, 78.4]} & \cistat{74.8}{}{[70.8, 78.4]} \\
         & $200\times$ & \cistat{76.4}{}{[72.5, 79.9]} & \cistat{76.6}{}{[72.7, 80.1]} & \cistat{77.2}{}{[73.3, 80.7]} & \cistat{78.4}{}{[74.6, 81.8]} & - & - & \cistat{77.4}{}{[73.5, 80.8]} & \cistat{71.0}{}{[66.9, 74.8]} & \cistat{71.4}{}{[67.3, 75.2]} & \cistat{71.4}{}{[67.3, 75.2]} & \cistat{71.4}{}{[67.3, 75.2]} & - & - & \cistat{71.4}{}{[67.3, 75.2]} \\
         & $300\times$ & \cistat{76.6}{}{[72.7, 80.1]} & \cistat{76.4}{}{[72.5, 79.9]} & \cistat{76.6}{}{[72.7, 80.1]} & \cistat{77.4}{}{[73.5, 80.8]} & - & \cistat{59.6}{}{[55.2, 63.8]} & \cistat{78.4}{}{[74.6, 81.8]} & \cistat{71.2}{}{[67.1, 75.0]} & \cistat{66.0}{}{[61.7, 70.0]} & \cistat{72.4}{}{[68.3, 76.1]} & \cistat{71.2}{}{[67.1, 75.0]} & - & \cistat{67.0}{}{[62.8, 71.0]} & \cistat{70.2}{}{[66.0, 74.0]} \\
         & $500\times$ & \cistat{73.0}{}{[68.9, 76.7]} & \cistat{73.4}{}{[69.4, 77.1]} & \cistat{76.0}{}{[72.1, 79.5]} & \cistat{76.2}{}{[72.3, 79.7]} & \cistat{75.6}{}{[71.6, 79.2]} & \cistat{60.2}{}{[55.8, 64.4]} & \cistat{76.8}{}{[72.9, 80.3]} & \cistat{65.0}{}{[60.7, 69.1]} & \cistat{68.0}{}{[63.8, 71.9]} & \cistat{68.6}{}{[64.4, 72.5]} & \cistat{71.6}{}{[67.5, 75.4]} & \cistat{71.4}{}{[67.3, 75.2]} & \cistat{65.2}{}{[60.9, 69.2]} & \cistat{70.4}{}{[66.3, 74.2]} \\
         & $1000\times$ & - & - & \cistat{71.8}{}{[67.7, 75.6]} & \cistat{73.4}{}{[69.4, 77.1]} & \cistat{73.6}{}{[69.6, 77.3]} & \cistat{60.4}{}{[56.0, 64.6]} & \cistat{77.6}{}{[73.7, 81.0]} & - & - & \cistat{67.6}{}{[63.4, 71.6]} & \cistat{66.6}{}{[62.4, 70.6]} & \cistat{69.6}{}{[65.4, 73.5]} & \cistat{65.6}{}{[61.3, 69.6]} & \cistat{70.2}{}{[66.0, 74.0]} \\
         & $2000\times$ & - & - & - & \cistat{70.6}{}{[66.5, 74.4]} & \cistat{71.4}{}{[67.3, 75.2]} & \cistat{61.0}{}{[56.7, 65.2]} & \cistat{76.4}{}{[72.5, 79.9]} & - & - & - & \cistat{65.6}{}{[61.3, 69.6]} & \cistat{63.6}{}{[59.3, 67.7]} & \cistat{65.8}{}{[61.5, 69.8]} & \cistat{69.8}{}{[65.6, 73.7]} \\
         & $3000\times$ & - & - & - & \cistat{67.2}{}{[63.0, 71.2]} & \cistat{68.4}{}{[64.2, 72.3]} & \cistat{62.4}{}{[58.1, 66.5]} & \cistat{77.4}{}{[73.5, 80.8]} & - & - & - & \cistat{62.0}{}{[57.7, 66.1]} & \cistat{59.4}{}{[55.0, 63.6]} & \cistat{65.0}{}{[60.7, 69.1]} & \cistat{69.8}{}{[65.6, 73.7]} \\
         & $5000\times$ & - & - & - & \cistat{66.4}{}{[62.1, 70.4]} & - & \cistat{60.0}{}{[55.6, 64.2]} & \cistat{74.0}{}{[70.0, 77.7]} & - & - & - & \cistat{58.6}{}{[54.2, 62.8]} & - & \cistat{66.8}{}{[62.6, 70.8]} & \cistat{67.2}{}{[63.0, 71.2]} \\
        \midrule
        \multirow{18}{*}{\rotatebox{90}{HD-EPIC}} & $1\times$ & \cistat{52.0}{}{[47.6, 56.3]} & \cistat{52.0}{}{[47.6, 56.3]} & \cistat{52.0}{}{[47.6, 56.3]} & \cistat{52.0}{}{[47.6, 56.3]} & \cistat{52.0}{}{[47.6, 56.3]} & \cistat{52.0}{}{[47.6, 56.3]} & \cistat{52.0}{}{[47.6, 56.3]} & \cistat{67.6}{}{[63.4, 71.6]} & \cistat{67.6}{}{[63.4, 71.6]} & \cistat{67.6}{}{[63.4, 71.6]} & \cistat{67.6}{}{[63.4, 71.6]} & \cistat{67.6}{}{[63.4, 71.6]} & \cistat{67.6}{}{[63.4, 71.6]} & \cistat{67.6}{}{[63.4, 71.6]} \\
         & $200\times$ & \cistat{47.0}{}{[42.7, 51.4]} & \cistat{50.4}{}{[46.0, 54.8]} & \cistat{50.0}{}{[45.6, 54.4]} & - & - & - & \cistat{53.2}{}{[48.8, 57.5]} & \cistat{63.2}{}{[58.9, 67.3]} & \cistat{64.8}{}{[60.5, 68.9]} & \cistat{69.8}{}{[65.6, 73.7]} & - & - & - & \cistat{68.2}{}{[64.0, 72.1]} \\
         & $300\times$ & \cistat{46.4}{}{[42.1, 50.8]} & \cistat{50.0}{}{[45.6, 54.4]} & \cistat{50.0}{}{[45.6, 54.4]} & \cistat{47.6}{}{[43.3, 52.0]} & - & \cistat{37.6}{}{[33.5, 41.9]} & \cistat{53.2}{}{[48.8, 57.5]} & \cistat{62.0}{}{[57.7, 66.1]} & \cistat{63.0}{}{[58.7, 67.1]} & \cistat{63.4}{}{[59.1, 67.5]} & \cistat{63.8}{}{[59.5, 67.9]} & - & \cistat{49.0}{}{[44.6, 53.4]} & \cistat{68.2}{}{[64.0, 72.1]} \\
         & $500\times$ & \cistat{41.0}{}{[36.8, 45.4]} & \cistat{46.6}{}{[42.3, 51.0]} & \cistat{45.4}{}{[41.1, 49.8]} & \cistat{47.2}{}{[42.9, 51.6]} & \cistat{50.2}{}{[45.8, 54.6]} & \cistat{40.2}{}{[36.0, 44.6]} & \cistat{53.4}{}{[49.0, 57.7]} & \cistat{49.4}{}{[45.0, 53.8]} & \cistat{56.8}{}{[52.4, 61.1]} & \cistat{56.6}{}{[52.2, 60.9]} & \cistat{61.4}{}{[57.1, 65.6]} & \cistat{55.4}{}{[51.0, 59.7]} & \cistat{50.2}{}{[45.8, 54.6]} & \cistat{68.2}{}{[64.0, 72.1]} \\
         & $1000\times$ & - & \cistat{41.2}{}{[37.0, 45.6]} & \cistat{38.8}{}{[34.6, 43.1]} & \cistat{45.4}{}{[41.1, 49.8]} & \cistat{47.0}{}{[42.7, 51.4]} & \cistat{39.0}{}{[34.8, 43.3]} & \cistat{53.8}{}{[49.4, 58.1]} & - & \cistat{54.0}{}{[49.6, 58.3]} & \cistat{47.4}{}{[43.1, 51.8]} & \cistat{54.0}{}{[49.6, 58.3]} & \cistat{52.4}{}{[48.0, 56.7]} & \cistat{50.4}{}{[46.0, 54.8]} & \cistat{68.2}{}{[64.0, 72.1]} \\
         & $2000\times$ & - & - & - & \cistat{37.0}{}{[32.9, 41.3]} & \cistat{37.6}{}{[33.5, 41.9]} & \cistat{40.0}{}{[35.8, 44.4]} & \cistat{53.4}{}{[49.0, 57.7]} & - & - & - & \cistat{45.2}{}{[40.9, 49.6]} & \cistat{40.4}{}{[36.2, 44.8]} & \cistat{49.4}{}{[45.0, 53.8]} & \cistat{65.6}{}{[61.3, 69.6]} \\
         & $3000\times$ & - & - & - & \cistat{37.0}{}{[32.9, 41.3]} & \cistat{33.8}{}{[29.8, 38.1]} & \cistat{34.2}{}{[30.2, 38.5]} & \cistat{52.0}{}{[47.6, 56.3]} & - & - & - & \cistat{41.8}{}{[37.6, 46.2]} & \cistat{33.2}{}{[29.2, 37.4]} & \cistat{45.0}{}{[40.7, 49.4]} & \cistat{65.4}{}{[61.1, 69.4]} \\
         & $5000\times$ & - & - & - & \cistat{34.8}{}{[30.8, 39.1]} & - & \cistat{33.8}{}{[29.8, 38.1]} & \cistat{51.6}{}{[47.2, 56.0]} & - & - & - & \cistat{37.2}{}{[33.1, 41.5]} & - & \cistat{38.4}{}{[34.2, 42.7]} & \cistat{58.2}{}{[53.8, 62.4]} \\
         & $8000\times$ & - & - & - & \cistat{30.4}{}{[26.5, 34.6]} & - & \cistat{29.0}{}{[25.2, 33.1]} & \cistat{45.8}{}{[41.5, 50.2]} & - & - & - & \cistat{32.4}{}{[28.4, 36.6]} & - & \cistat{32.6}{}{[28.6, 36.8]} & \cistat{51.4}{}{[47.0, 55.8]} \\
        \bottomrule
    \end{tabular}\end{adjustbox}
    \endgroup
    \caption{Accuracy (\%) of Table~\mainref{tab:main-results} with the 95\% Wilson confidence interval below.}
    \label{tab:main-results-ci}
\end{table*}

\textbf{Details of keyframe and Non-keyframe rates.}
Table~\ref{tab:mr-details} lists the measured memory compression rates and method settings for the operating points in Table~\mainref{tab:main-results}.
The baselines are controlled by discrete QPs, CRFs, or checkpoints.

\begin{table*}[!htbp]
    \centering
    \begingroup
    \scriptsize
    \setlength{\tabcolsep}{0.4pt}
    \newcommand{\mainmethod}[1]{{\fontsize{5.5}{6}\selectfont #1}}
    \begin{adjustbox}{max width=\linewidth}\begin{tabular}{@{}l r ccccccccc ccccccccc @{}}
        \toprule
        & & \multicolumn{9}{c}{Measured MemComp} & \multicolumn{9}{c}{Settings} \\
        \cmidrule(lr){3-11}\cmidrule(l){12-20}
        Benchmark & MemComp & \mainmethod{\shortstack{H.265\\(I)}} & \mainmethod{\shortstack{H.265\\(V)}} & \mainmethod{\shortstack{DCVC-UF\\(I)}} & \mainmethod{\shortstack{DCVC-UF\\(V)}} & \mainmethod{\shortstack{Stable\\Codec}} & \mainmethod{\shortstack{Dr\\Video}} & \mainmethod{\shortstack{Tok. +\\Dec.}} & \mainmethod{\shortstack{RS-F +\\Tok. + Dec.}} & \mainmethod{LongViM} & \mainmethod{\shortstack{H.265\\(I)}} & \mainmethod{\shortstack{H.265\\(V)}} & \mainmethod{\shortstack{DCVC-UF\\(I)}} & \mainmethod{\shortstack{DCVC-UF\\(V)}} & \mainmethod{\shortstack{Stable\\Codec}} & \mainmethod{\shortstack{Dr\\Video}} & \mainmethod{\shortstack{Tok. +\\Dec.}} & \mainmethod{\shortstack{RS-F +\\Tok. + Dec.}} & \mainmethod{LongViM} \\
        \midrule
        \multirow{8}{*}{LongViMQA} 
         & $200\times$ & $200\times$ & $198\times$ & $197\times$ & - & - & $242\times$ & $199\times$ & $199\times$ & $200\times$ & CRF 41 & CRF 38 & QP 39 & - & - & - & $247$ & $247$ & RS-A \\
         & $300\times$ & $300\times$ & $278\times$ & $294\times$ & $290\times$ & - & $273\times$ & $296\times$ & $304\times$ & $304\times$ & CRF 45 & CRF 41 & QP 28 & QP 60 & - & - & $230$ & $229$ & RS-A \\
         & $500\times$ & $519\times$ & $492\times$ & $466\times$ & $484\times$ & $531\times$ & $470\times$ & $503\times$ & $492\times$ & $500\times$ & CRF 50 & CRF 46 & QP 16 & QP 49 & ft2 & - & $215$ & $215$ & RS-A \\
         & $1000\times$ & - & $936\times$ & $884\times$ & $965\times$ & $1008\times$ & $999\times$ & $1009\times$ & $983\times$ & $1002\times$ & - & CRF 51 & QP 0 & QP 37 & ft6 & - & $197$ & $196$ & RS-A \\
         & $2000\times$ & - & - & - & $1951\times$ & $2272\times$ & $1981\times$ & $1989\times$ & $1977\times$ & $2000\times$ & - & - & - & QP 26 & ft24 & - & $76$ & $72$ & RS-A \\
         & $3000\times$ & - & - & - & $2907\times$ & $2858\times$ & $3028\times$ & $2955\times$ & $3000\times$ & $3006\times$ & - & - & - & QP 20 & ft32 & - & $66$ & $64$ & RS-A \\
         & $5000\times$ & - & - & - & $4920\times$ & - & $4980\times$ & $4925\times$ & $5001\times$ & $5018\times$ & - & - & - & QP 12 & - & - & $15$ & $10$ & RS-A \\
         & $8000\times$ & - & - & - & $7859\times$ & - & $7973\times$ & $8162\times$ & $7417\times$ & $8024\times$ & - & - & - & QP 5 & - & - & $8$ & $2$ & RS-A \\
        \midrule
        \multirow{7}{*}{EgoSchema} 
         & $200\times$ & $206\times$ & $211\times$ & $199\times$ & $198\times$ & - & - & $198\times$ & $200\times$ & $200\times$ & CRF 43 & CRF 42 & QP 32 & QP 59 & - & - & $239$ & $239$ & RS-A \\
         & $300\times$ & $298\times$ & $302\times$ & $298\times$ & $294\times$ & - & $295\times$ & $295\times$ & $301\times$ & $301\times$ & CRF 46 & CRF 45 & QP 23 & QP 50 & - & - & $224$ & $222$ & RS-A \\
         & $500\times$ & $500\times$ & $504\times$ & $475\times$ & $506\times$ & $522\times$ & $457\times$ & $496\times$ & $498\times$ & $501\times$ & CRF 50 & CRF 49 & QP 13 & QP 40 & ft2 & - & $209$ & $206$ & RS-A \\
         & $1000\times$ & - & - & $896\times$ & $1011\times$ & $1002\times$ & $996\times$ & $1003\times$ & $965\times$ & $1004\times$ & - & - & QP 0 & QP 29 & ft6 & - & $192$ & $192$ & RS-A \\
         & $2000\times$ & - & - & - & $1944\times$ & $2394\times$ & $1968\times$ & $1958\times$ & $2018\times$ & $2013\times$ & - & - & - & QP 19 & ft24 & - & $73$ & $69$ & RS-A \\
         & $3000\times$ & - & - & - & $3061\times$ & $3089\times$ & $2996\times$ & $2956\times$ & $3009\times$ & $3006\times$ & - & - & - & QP 12 & ft32 & - & $30$ & $24$ & RS-A \\
         & $5000\times$ & - & - & - & $5167\times$ & - & $4991\times$ & $5086\times$ & $4980\times$ & $5001\times$ & - & - & - & QP 4 & - & - & $13$ & $2$ & RS-A \\
        \midrule
        \multirow{8}{*}{HD-EPIC} 
         & $200\times$ & $192\times$ & $194\times$ & $186\times$ & - & - & - & $224\times$ & $224\times$ & $224\times$ & CRF 38 & CRF 34 & QP 48 & - & - & - & $254$ & $254$ & RS-A \\
         & $300\times$ & $290\times$ & $310\times$ & $305\times$ & $352\times$ & - & $280\times$ & $300\times$ & $300\times$ & $300\times$ & CRF 42 & CRF 38 & QP 35 & QP 63 & - & - & $234$ & $234$ & RS-A \\
         & $500\times$ & $492\times$ & $491\times$ & $510\times$ & $508\times$ & $511\times$ & $473\times$ & $501\times$ & $497\times$ & $502\times$ & CRF 47 & CRF 42 & QP 22 & QP 55 & ft2 & - & $219$ & $219$ & RS-A \\
         & $1000\times$ & - & $991\times$ & $1003\times$ & $978\times$ & $1094\times$ & $997\times$ & $1009\times$ & $979\times$ & $1000\times$ & - & CRF 48 & QP 6 & QP 43 & ft6 & - & $202$ & $202$ & RS-A \\
         & $2000\times$ & - & - & - & $2038\times$ & $2444\times$ & $1972\times$ & $2024\times$ & $1967\times$ & $2012\times$ & - & - & - & QP 31 & ft24 & - & $132$ & $131$ & RS-A \\
         & $3000\times$ & - & - & - & $2980\times$ & $3155\times$ & $3006\times$ & $3006\times$ & $3038\times$ & $3003\times$ & - & - & - & QP 25 & ft32 & - & $71$ & $68$ & RS-A \\
         & $5000\times$ & - & - & - & $4957\times$ & - & $4950\times$ & $4965\times$ & $5000\times$ & $5024\times$ & - & - & - & QP 17 & - & - & $20$ & $14$ & RS-A \\
         & $8000\times$ & - & - & - & $7825\times$ & - & $7966\times$ & $8114\times$ & $7973\times$ & $8007\times$ & - & - & - & QP 10 & - & - & $7$ & $3$ & RS-A \\
        \bottomrule
    \end{tabular}\end{adjustbox}
    \endgroup
    \caption{Measured memory compression rates (left) and method settings
        (right). I/V denote image/video mode. 
        For $8000\times$ MemComp in LongViMQA and HD-EPIC, the $R_{\mathrm{KF}}=207$.
        H.265 (I) uses CRF at $512\times512$ with x265 intra; DCVC-UF (I) uses QP at $512\times512$ in intra mode. Video-mode (V) columns list the
        corresponding inter-frame CRF or QP. StableCodec lists the
        checkpoint name and measures storage using actual bitstream bytes.
        Dashes indicate unavailable settings or results; RS-A denotes
        adaptive rate selection.}
    \label{tab:mr-details}
\end{table*}

\textbf{Keyframes take a small fraction of frames.}
Table~\ref{tab:cf-kf-rates} splits the memory compression rate of our three variants into keyframes (KFs) and non-keyframes (NKFs).
Keyframes are only 0.7--1.6\% of frames. 
The remaining non-keyframes are stored far more compactly: at an $8000\times$ target on LongViMQA, LongViM's NKFs reach $10918\times$.

\begin{table*}[!htbp]
    \centering
    \begingroup
    \scriptsize
    \setlength{\tabcolsep}{3pt}
    \begin{tabular*}{\textwidth}{@{\extracolsep{\fill}} l r rrr rrr rrr @{}}
        \toprule
        & & \multicolumn{3}{c}{Tok. + Dec.} & \multicolumn{3}{c}{RS-F + Tok. + Dec.} & \multicolumn{3}{c}{LongViM} \\
        \cmidrule(lr){3-5}\cmidrule(lr){6-8}\cmidrule(l){9-11}
        Benchmark & MemComp & NKF & KF & Avg. & NKF & KF & Avg. & NKF & KF & Avg. \\
        \midrule
        \multirow{9}{*}{LongViMQA} & $200\times$ & $199\times$ & - & $199\times$ & $200\times$ & $227\times$ & $199\times$ & $201\times$ & $227\times$ & $200\times$ \\
         & $300\times$ & $296\times$ & - & $296\times$ & $307\times$ & $227\times$ & $304\times$ & $307\times$ & $227\times$ & $304\times$ \\
         & $500\times$ & $503\times$ & - & $503\times$ & $501\times$ & $227\times$ & $492\times$ & $510\times$ & $227\times$ & $500\times$ \\
         & $1000\times$ & $1009\times$ & - & $1009\times$ & $1029\times$ & $227\times$ & $983\times$ & $1050\times$ & $227\times$ & $1002\times$ \\
         & $2000\times$ & $1989\times$ & - & $1989\times$ & $2192\times$ & $227\times$ & $1977\times$ & $2220\times$ & $227\times$ & $2000\times$ \\
         & $3000\times$ & $2955\times$ & - & $2955\times$ & $3542\times$ & $227\times$ & $3000\times$ & $3550\times$ & $227\times$ & $3006\times$ \\
         & $5000\times$ & $4925\times$ & - & $4925\times$ & $6761\times$ & $227\times$ & $5001\times$ & $6792\times$ & $227\times$ & $5018\times$ \\
         & $8000\times$ & $8162\times$ & - & $8162\times$ & $9816\times$ & $507\times$ & $7417\times$ & $10918\times$ & $507\times$ & $8024\times$ \\
         & KF share & & 0\% & & & 0.8\% & & & 0.8\% & \\
        \midrule
        \multirow{8}{*}{EgoSchema} & $200\times$ & $198\times$ & - & $198\times$ & $199\times$ & $527\times$ & $200\times$ & $199\times$ & $527\times$ & $200\times$ \\
         & $300\times$ & $295\times$ & - & $295\times$ & $302\times$ & $527\times$ & $301\times$ & $302\times$ & $527\times$ & $301\times$ \\
         & $500\times$ & $496\times$ & - & $496\times$ & $505\times$ & $527\times$ & $498\times$ & $508\times$ & $527\times$ & $501\times$ \\
         & $1000\times$ & $1003\times$ & - & $1003\times$ & $1007\times$ & $527\times$ & $965\times$ & $1050\times$ & $527\times$ & $1004\times$ \\
         & $2000\times$ & $1958\times$ & - & $1958\times$ & $2253\times$ & $527\times$ & $2018\times$ & $2246\times$ & $527\times$ & $2013\times$ \\
         & $3000\times$ & $2956\times$ & - & $2956\times$ & $3596\times$ & $527\times$ & $3009\times$ & $3592\times$ & $527\times$ & $3006\times$ \\
         & $5000\times$ & $5086\times$ & - & $5086\times$ & $6925\times$ & $527\times$ & $4980\times$ & $6966\times$ & $527\times$ & $5001\times$ \\
         & KF share & & 0\% & & & 1.6\% & & & 1.6\% & \\
        \midrule
        \multirow{9}{*}{HD-EPIC} & $200\times$ & $224\times$ & - & $224\times$ & $225\times$ & $264\times$ & $224\times$ & $225\times$ & $264\times$ & $224\times$ \\
         & $300\times$ & $300\times$ & - & $300\times$ & $302\times$ & $264\times$ & $300\times$ & $302\times$ & $264\times$ & $300\times$ \\
         & $500\times$ & $501\times$ & - & $501\times$ & $504\times$ & $264\times$ & $497\times$ & $510\times$ & $264\times$ & $502\times$ \\
         & $1000\times$ & $1009\times$ & - & $1009\times$ & $1015\times$ & $264\times$ & $979\times$ & $1038\times$ & $264\times$ & $1000\times$ \\
         & $2000\times$ & $2024\times$ & - & $2024\times$ & $2135\times$ & $264\times$ & $1967\times$ & $2188\times$ & $264\times$ & $2012\times$ \\
         & $3000\times$ & $3006\times$ & - & $3006\times$ & $3473\times$ & $264\times$ & $3038\times$ & $3427\times$ & $264\times$ & $3003\times$ \\
         & $5000\times$ & $4965\times$ & - & $4965\times$ & $6333\times$ & $264\times$ & $5000\times$ & $6372\times$ & $264\times$ & $5024\times$ \\
         & $8000\times$ & $8114\times$ & - & $8114\times$ & $10527\times$ & $486\times$ & $7973\times$ & $10587\times$ & $486\times$ & $8007\times$ \\
         & KF share & & 0\% & & & 0.7\% & & & 0.7\% & \\
        \bottomrule
    \end{tabular*}
    \endgroup
    \caption{Memory compression rates of non-keyframes (NKF), keyframes (KF), and all frames (Avg.) for our three variants; Avg. is the measured MemComp in Table~\ref{tab:mr-details}, and KF share is the fraction of frames stored as keyframes.
        Tok. + Dec. stores no keyframes, so all its frames are NKFs. For RS-F + Tok. + Dec. and LongViM, each keyframe also stores a 512-dimensional fp16 embedding and each NKF stores three int16 keyframe indices; NKF is the rate that, with these and the keyframes, gives the measured average.}
    \label{tab:cf-kf-rates}
\end{table*}

\begin{figure*}[!htbp]
    \centering
    \includegraphics[width=\linewidth]{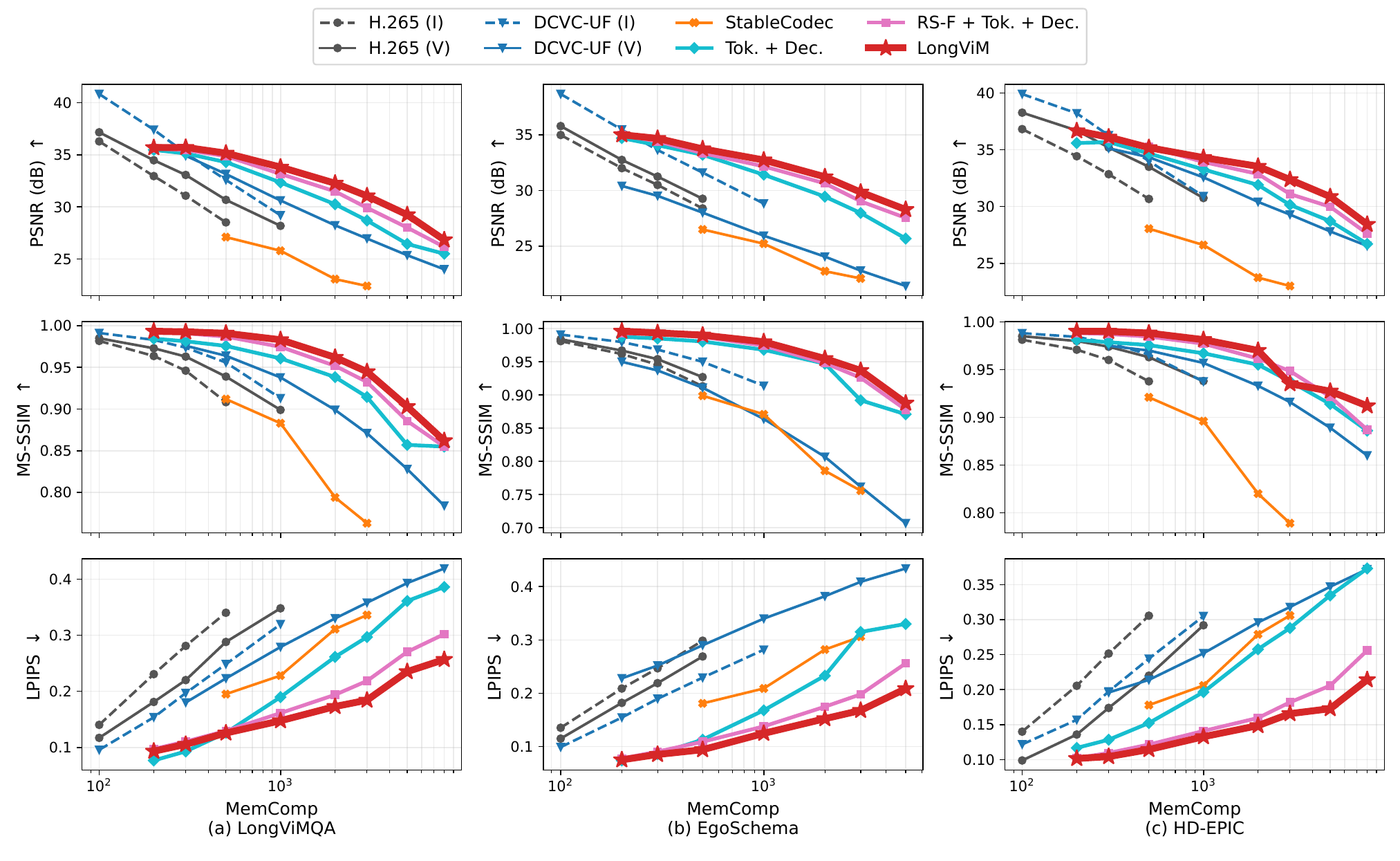}
    \caption{
        PSNR, MS-SSIM (higher is better), and LPIPS (lower is better)
        versus memory compression rate on (a) LongViMQA, (b) EgoSchema, and
        (c) HD-EPIC. I/V denote image/video mode; unavailable
        measurements are omitted.
    }
    \label{fig:main-rd-metric}
\end{figure*}

\textbf{LongViM improves visual fidelity.}
Figure~\ref{fig:main-rd-metric} reports measured reconstruction quality
for H.265 and DCVC-UF in image and video modes, StableCodec, Tok. + Dec.,
RS-F + Tok. + Dec., and LongViM.
For RS-F + Tok. + Dec. and LongViM, the memory compression rate counts both keyframes and non-keyframes;
Tok. + Dec. stores no keyframes, so all its frames are non-keyframes.
DrVideo stores no pixels.
At both $1000\times$ and $5000\times$ on all three benchmarks, LongViM achieves the best PSNR, MS-SSIM, and LPIPS of all methods, and each component improves metrics (Tok. + Dec. $<$ RS-F + Tok. + Dec. $<$ LongViM).
On LongViMQA at $5000\times$, LongViM reaches 29.3\,dB PSNR and 0.235 LPIPS, compared with 28.0\,dB and 0.270 for RS-F + Tok. + Dec., 26.5\,dB and 0.361 for Tok. + Dec., and 25.4\,dB and 0.393 for DCVC-UF (V).

\section{LongViMQA Examples}
\label{app:example}

\newcommand{\appok}{\,\textcolor{green!50!black}{\ding{51}}}
\newcommand{\appno}{\,\textcolor{red!80!black}{\ding{55}}}
\newcommand{\appimg}[3]{%
    \begin{minipage}[t]{#1}\centering
        \includegraphics[width=\linewidth]{figures/appendix/#2.jpg}\\[-1pt]
        {\scriptsize #3}
    \end{minipage}}
\newcommand{\appna}[2]{%
    \begin{minipage}[t]{#1}\centering
        {\setlength{\fboxsep}{0pt}\fcolorbox{black!40}{black!6}{\parbox[b][\dimexpr\linewidth-0.8pt\relax][c]{\dimexpr\linewidth-0.8pt\relax}{\centering\scriptsize not reachable}}}\\[-1pt]
        {\scriptsize #2}
    \end{minipage}}

\begin{figure*}[!htbp]
    \centering
    \begin{minipage}[t]{0.49\textwidth}
        \begin{minipage}[t]{0.38\linewidth}\vspace{0pt}
            \includegraphics[width=\linewidth]{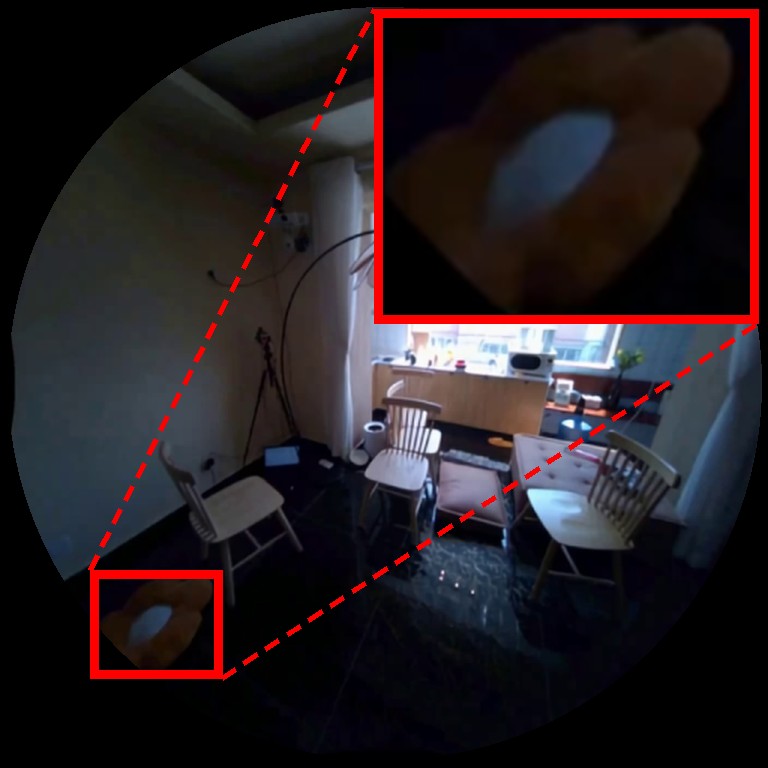}
        \end{minipage}\hfill
        \begin{minipage}[t]{0.58\linewidth}\vspace{0pt}\footnotesize
            \textbf{Q:} What color was the plush toy lying on the dark floor next to the leftmost white chair?
            \begin{itemize}[leftmargin=0pt,itemsep=0pt,topsep=2pt]
        \item[] A. pink
        \item[] B. blue
        \item[] C. brown
        \item[] D. yellow
        \item[] \textcolor{green!50!black}{\textbf{E. orange}\,\ding{51}}
            \end{itemize}
        \end{minipage}
    \end{minipage}\hfill
    \begin{minipage}[t]{0.49\textwidth}
        \begin{minipage}[t]{0.38\linewidth}\vspace{0pt}
            \includegraphics[width=\linewidth]{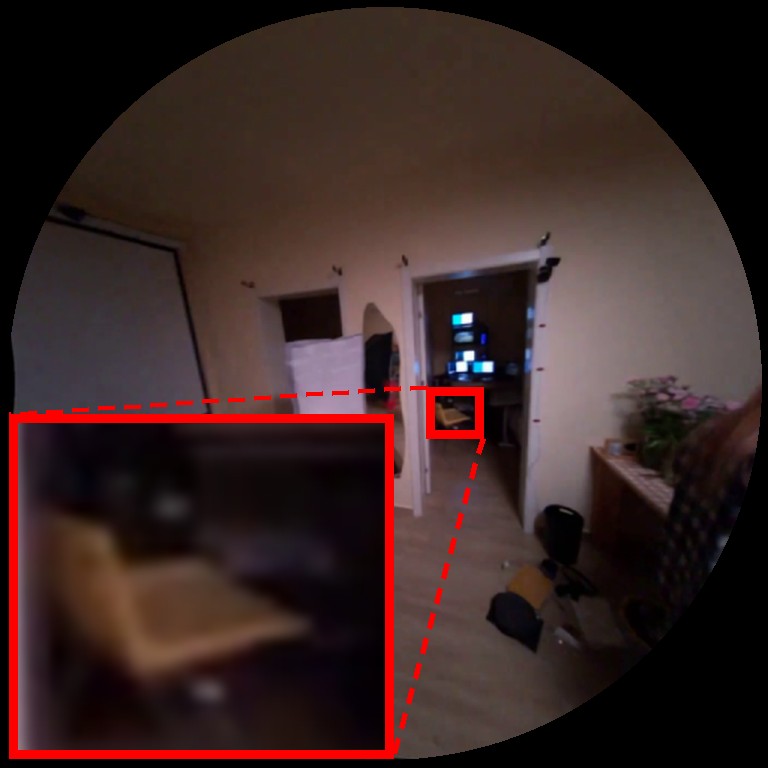}
        \end{minipage}\hfill
        \begin{minipage}[t]{0.58\linewidth}\vspace{0pt}\footnotesize
            \textbf{Q:} What was the color of the chair visible through the doorway, placed in front of the desk with multiple illuminated monitors?
            \begin{itemize}[leftmargin=0pt,itemsep=0pt,topsep=2pt]
        \item[] A. black
        \item[] \textcolor{green!50!black}{\textbf{B. yellow}\,\ding{51}}
        \item[] C. blue
        \item[] D. green
        \item[] E. red
            \end{itemize}
        \end{minipage}
    \end{minipage}\\[8pt]
    \begin{minipage}[t]{0.49\textwidth}
        \begin{minipage}[t]{0.38\linewidth}\vspace{0pt}
            \includegraphics[width=\linewidth]{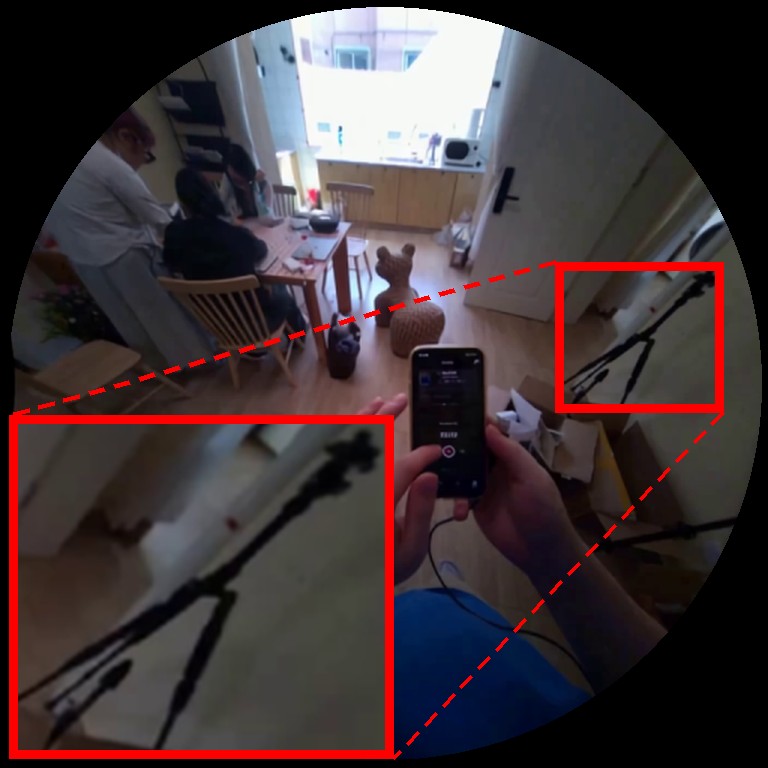}
        \end{minipage}\hfill
        \begin{minipage}[t]{0.58\linewidth}\vspace{0pt}\footnotesize
            \textbf{Q:} What was the black tripod standing near the cardboard boxes by the open white door on the right being used for?
            \begin{itemize}[leftmargin=0pt,itemsep=0pt,topsep=2pt]
        \item[] A. Displaying a screen
        \item[] B. Holding a plant
        \item[] \textcolor{green!50!black}{\textbf{C. Supporting a camera}\,\ding{51}}
        \item[] D. Storing tools
        \item[] E. Holding a lamp
            \end{itemize}
        \end{minipage}
    \end{minipage}\hfill
    \begin{minipage}[t]{0.49\textwidth}
        \begin{minipage}[t]{0.38\linewidth}\vspace{0pt}
            \includegraphics[width=\linewidth]{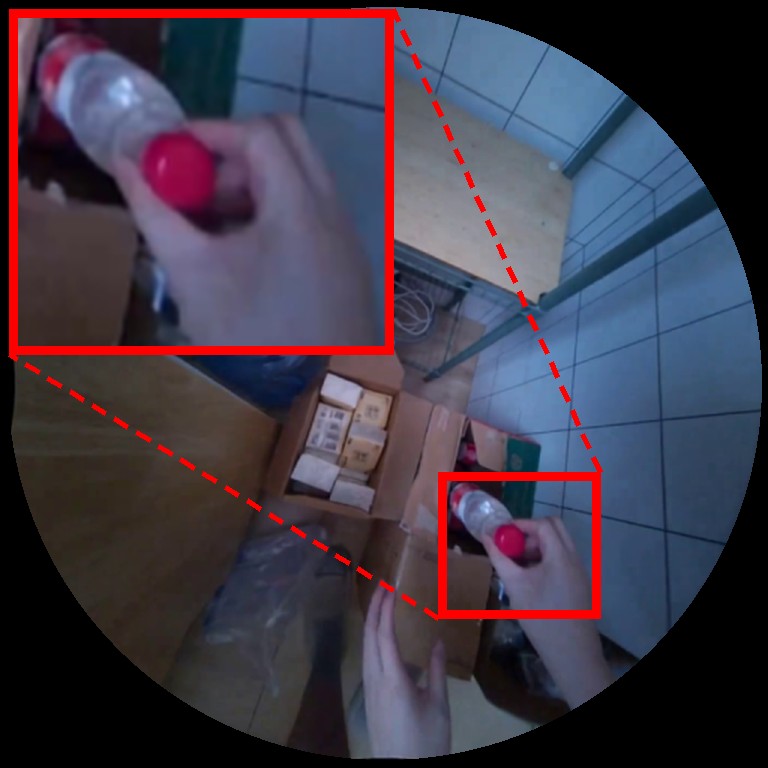}
        \end{minipage}\hfill
        \begin{minipage}[t]{0.58\linewidth}\vspace{0pt}\footnotesize
            \textbf{Q:} What object was being held by the person's right hand reaching into the cardboard box on the floor?
            \begin{itemize}[leftmargin=0pt,itemsep=0pt,topsep=2pt]
        \item[] A. a brown cardboard box
        \item[] B. a green glass bottle
        \item[] \textcolor{green!50!black}{\textbf{C. a red-capped plastic bottle}\,\ding{51}}
        \item[] D. a blue water jug
        \item[] E. a white paper cup
            \end{itemize}
        \end{minipage}
    \end{minipage}
    \caption{LongViMQA examples. Each question targets a small object in the frame; the correct option is shown in green.}
    \label{fig:qa-examples}
\end{figure*}

LongViMQA asks about a single object in a frame recorded earlier in the week.
Figure~\ref{fig:qa-examples} shows four questions with their frames; each has five options, and the correct one is marked.

\section{Visual Comparison with Codecs}
\label{app:codec-vis}

\begin{figure*}[!htbp]
    \centering
    \appimg{0.23\textwidth}{kf-0052_orig}{Original, $1\times$}\hfill
    \appimg{0.23\textwidth}{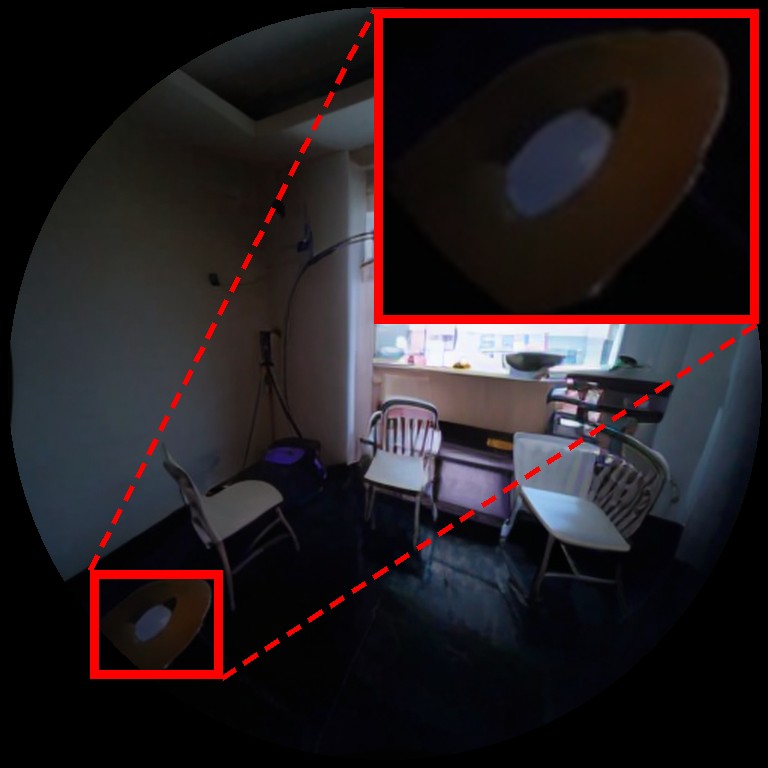}{StableCodec, $1000\times$\appno}\hfill
    \appimg{0.23\textwidth}{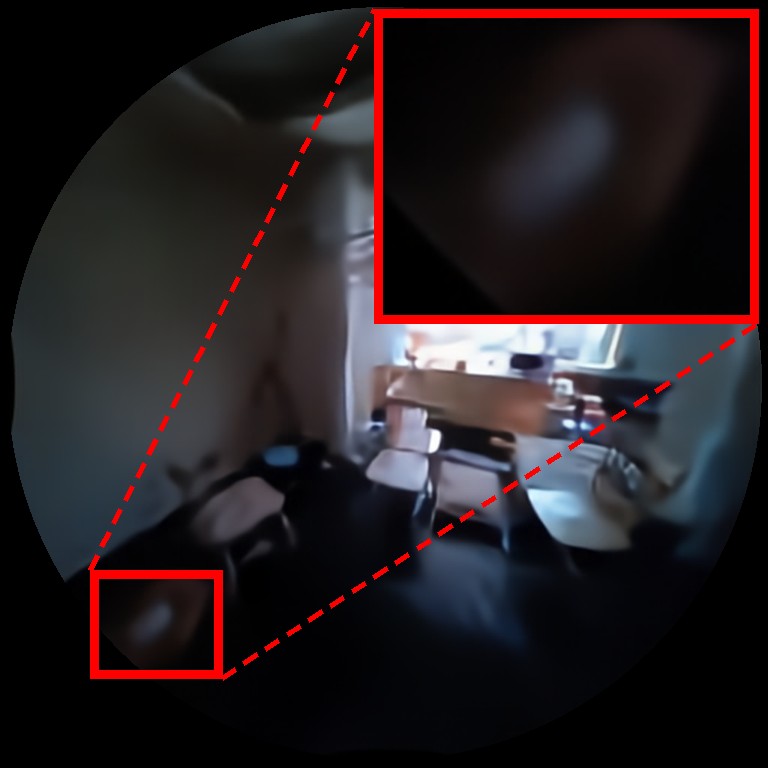}{DCVC-UF (V), $1000\times$\appno}\hfill
    \appimg{0.23\textwidth}{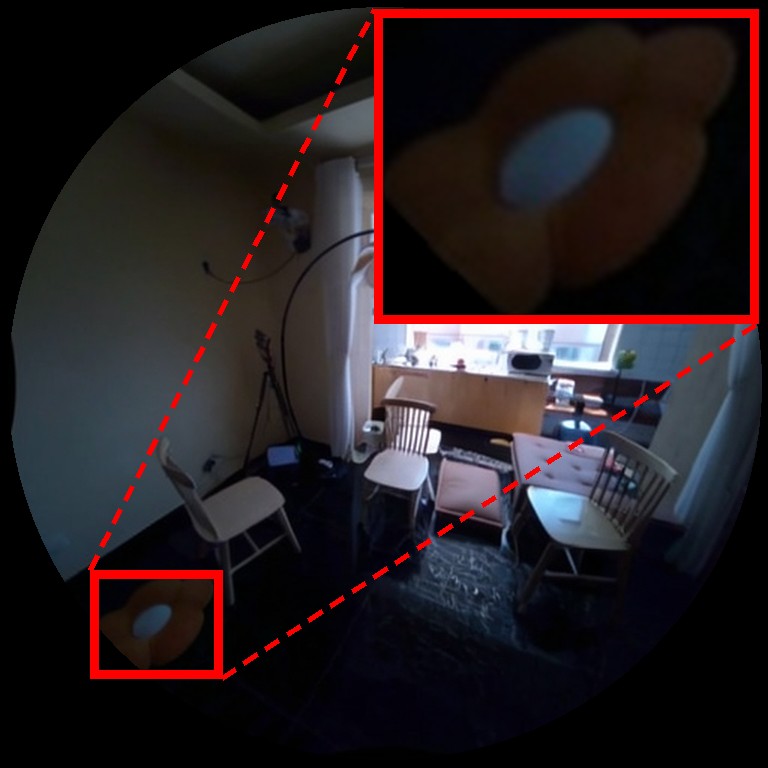}{LongViM, $1000\times$\appok}\\[4pt]
    \appimg{0.23\textwidth}{kf-0052_orig}{Original, $1\times$}\hfill
    \appimg{0.23\textwidth}{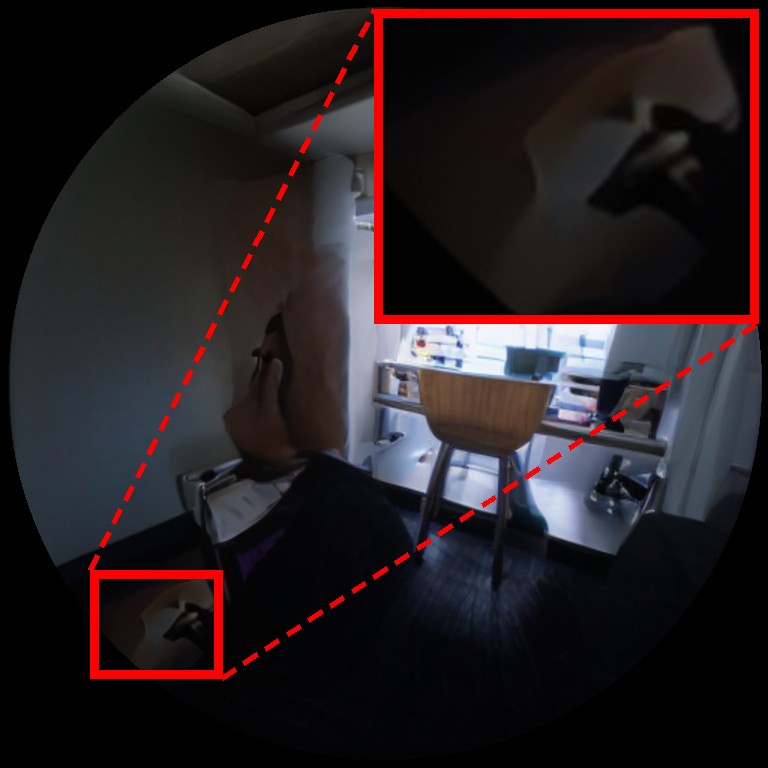}{StableCodec, $3000\times$\appno}\hfill
    \appimg{0.23\textwidth}{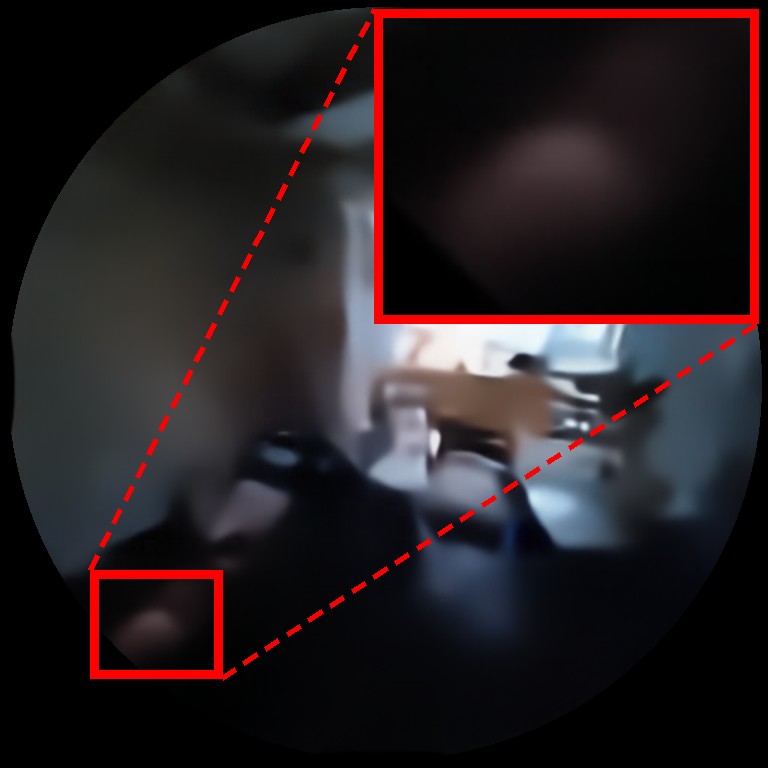}{DCVC-UF (V), $3000\times$\appno}\hfill
    \appimg{0.23\textwidth}{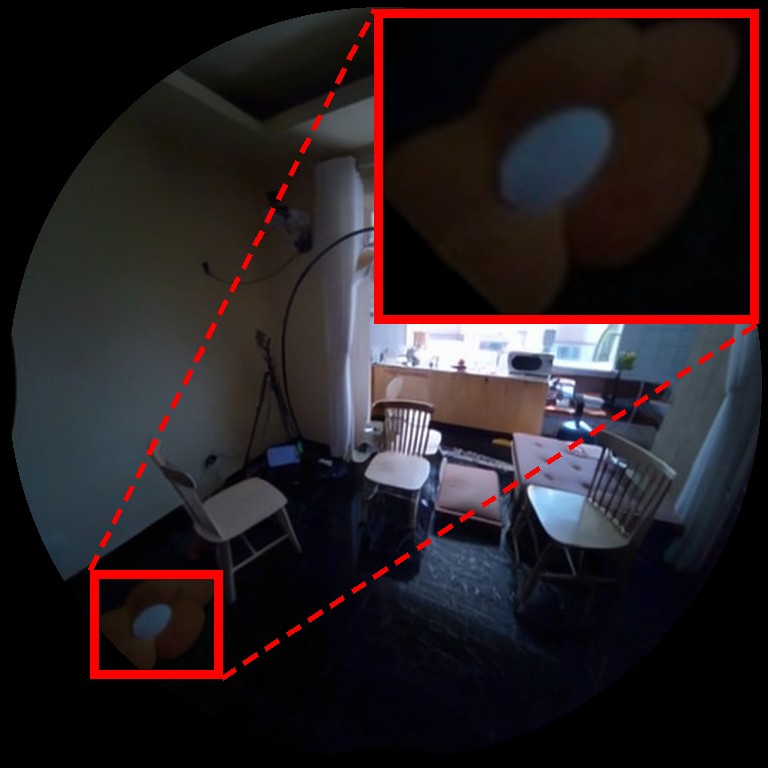}{LongViM, $3000\times$\appok}\\[4pt]
    \appimg{0.23\textwidth}{kf-0052_orig}{Original, $1\times$}\hfill
    \appna{0.23\textwidth}{StableCodec, $5000\times$}\hfill
    \appimg{0.23\textwidth}{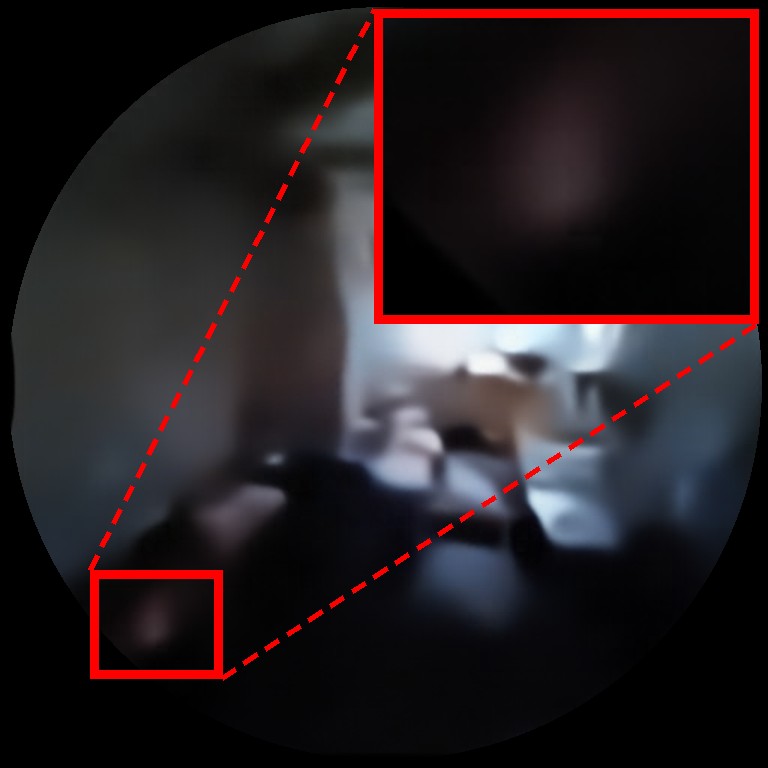}{DCVC-UF (V), $5000\times$\appno}\hfill
    \appimg{0.23\textwidth}{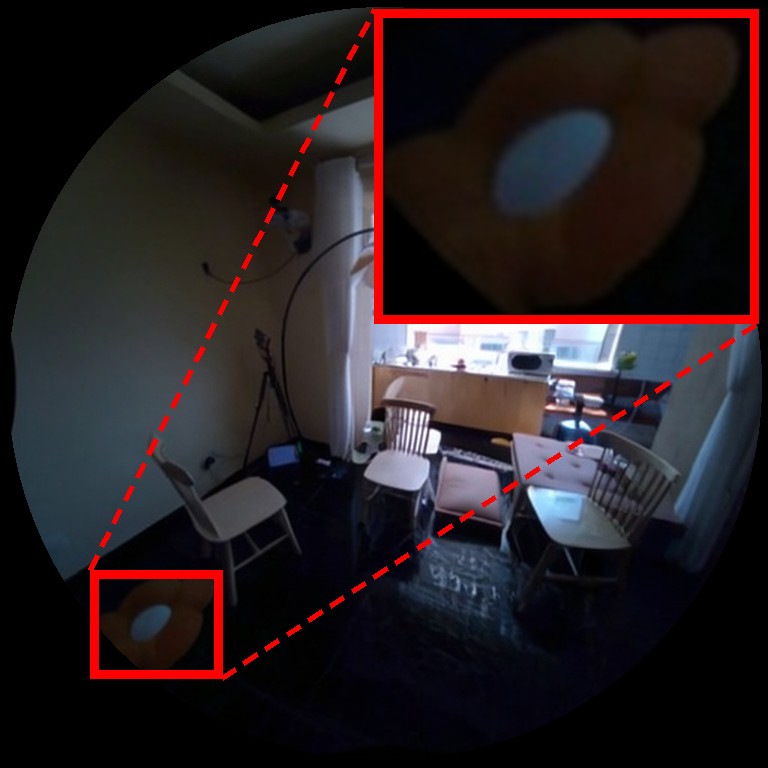}{LongViM, $5000\times$\appok}\\[4pt]
    \appimg{0.23\textwidth}{kf-0052_orig}{Original, $1\times$}\hfill
    \appna{0.23\textwidth}{StableCodec, $8000\times$}\hfill
    \appimg{0.23\textwidth}{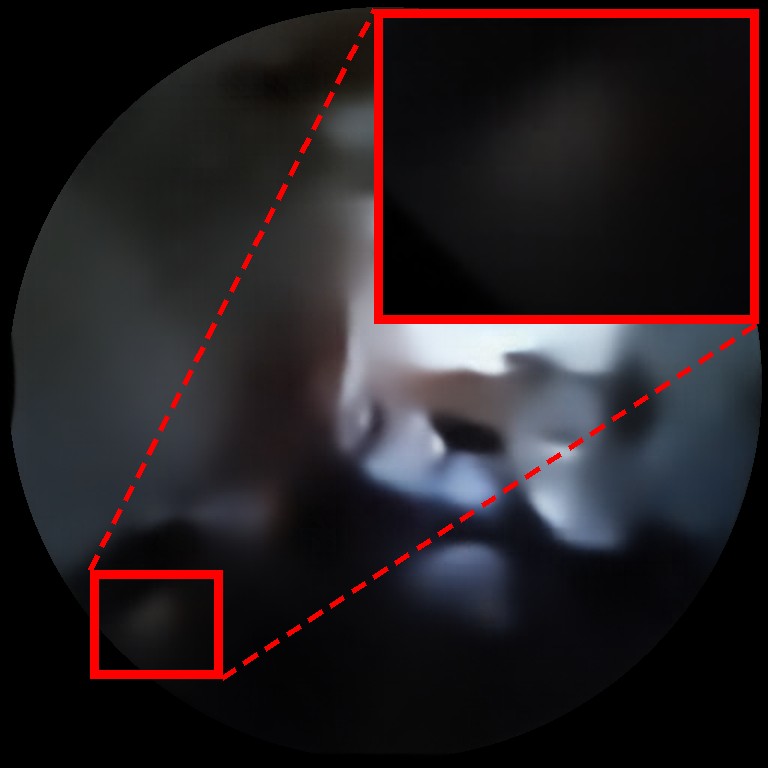}{DCVC-UF (V), $8000\times$\appno}\hfill
    \appimg{0.23\textwidth}{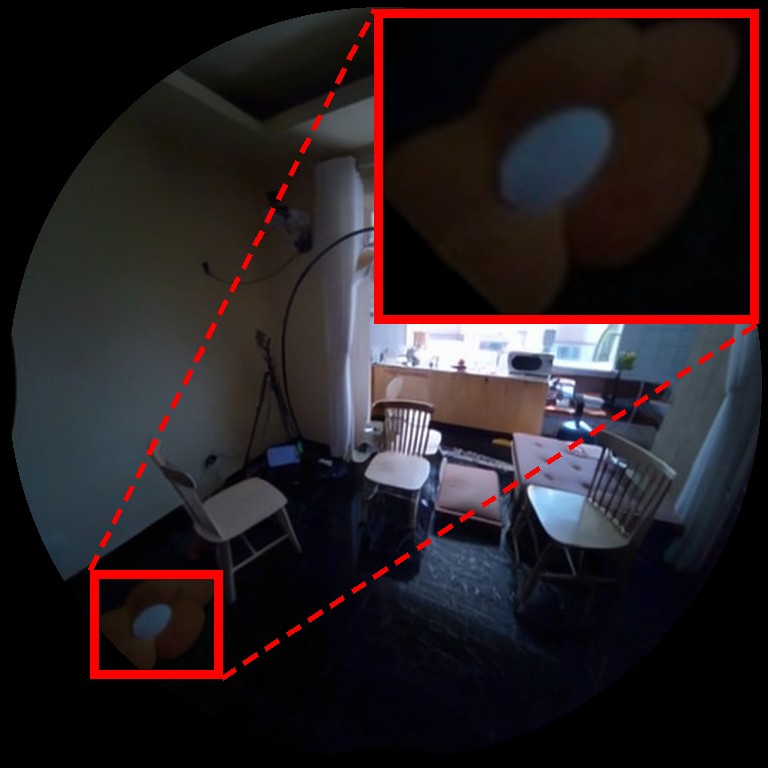}{LongViM, $8000\times$\appok}
    \caption{Reconstructions at four target MemComp levels (rows). Q: What color was the plush toy lying on the dark floor next to the leftmost white chair? Correct answer: E. orange.}
    \label{fig:codec-kf-0052}
\end{figure*}

\begin{figure*}[!htbp]
    \centering
    \appimg{0.23\textwidth}{r2-0061_orig}{Original, $1\times$}\hfill
    \appimg{0.23\textwidth}{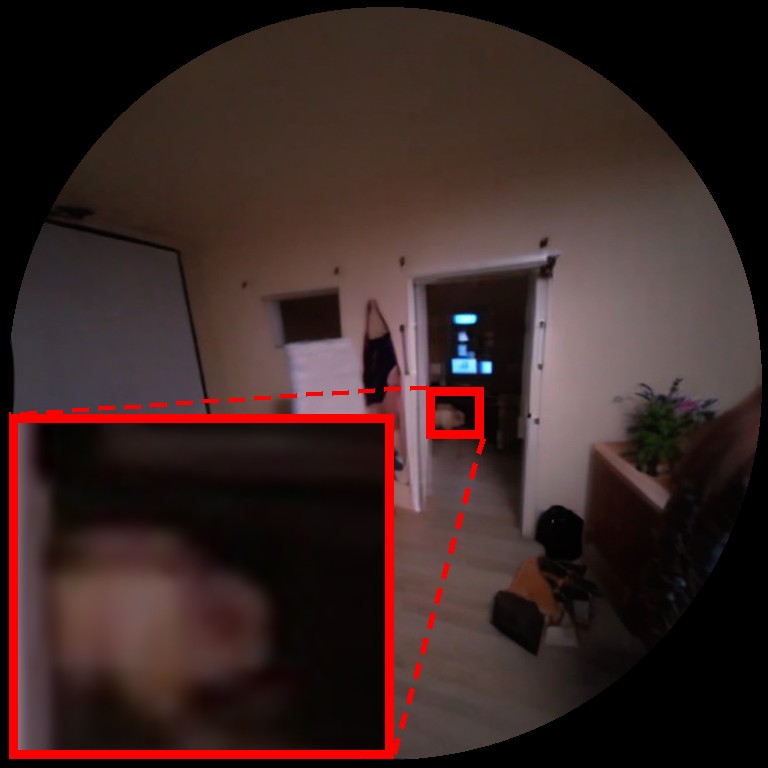}{StableCodec, $1000\times$\appno}\hfill
    \appimg{0.23\textwidth}{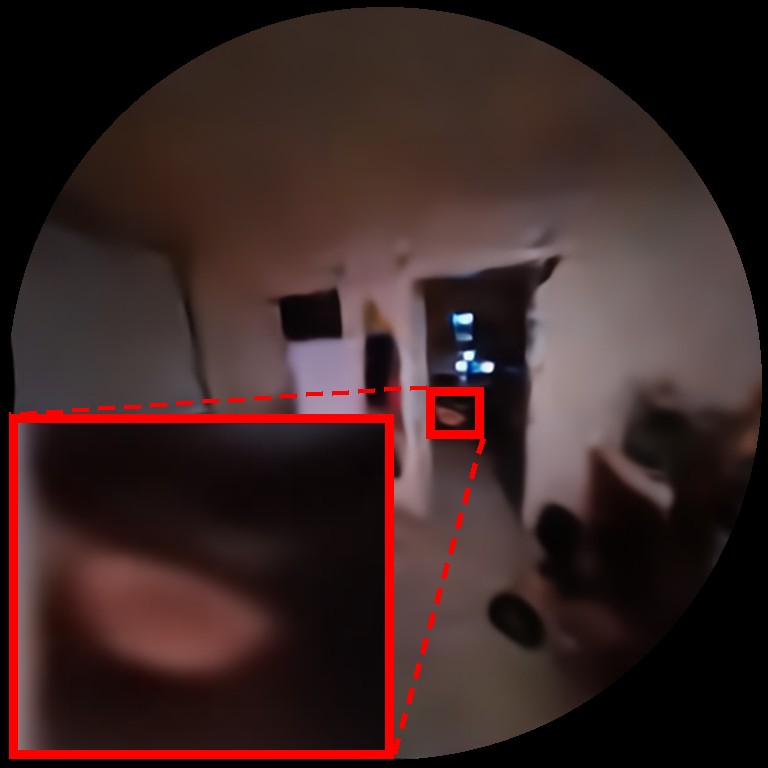}{DCVC-UF (V), $1000\times$\appno}\hfill
    \appimg{0.23\textwidth}{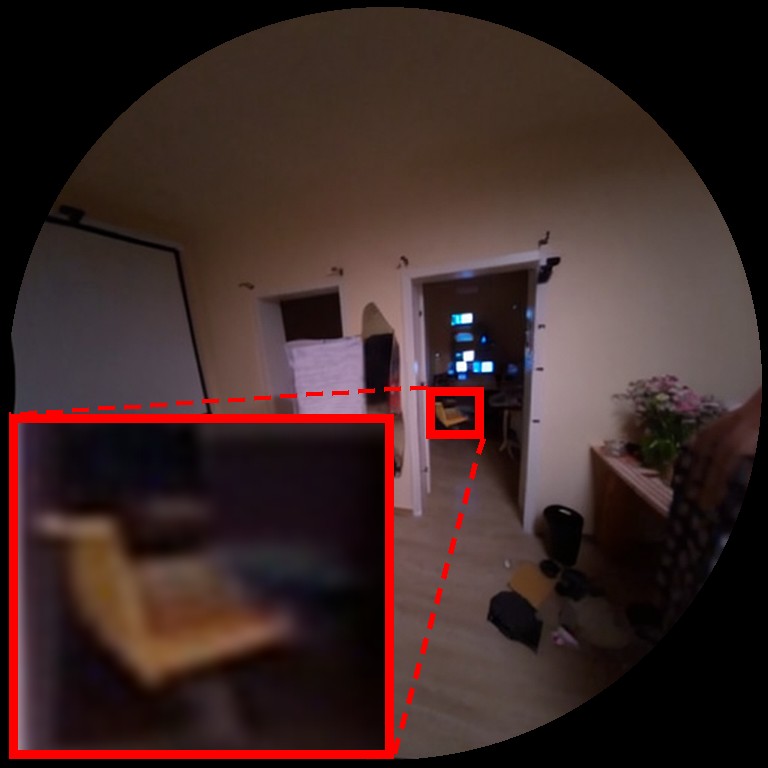}{LongViM, $1000\times$\appok}\\[4pt]
    \appimg{0.23\textwidth}{r2-0061_orig}{Original, $1\times$}\hfill
    \appimg{0.23\textwidth}{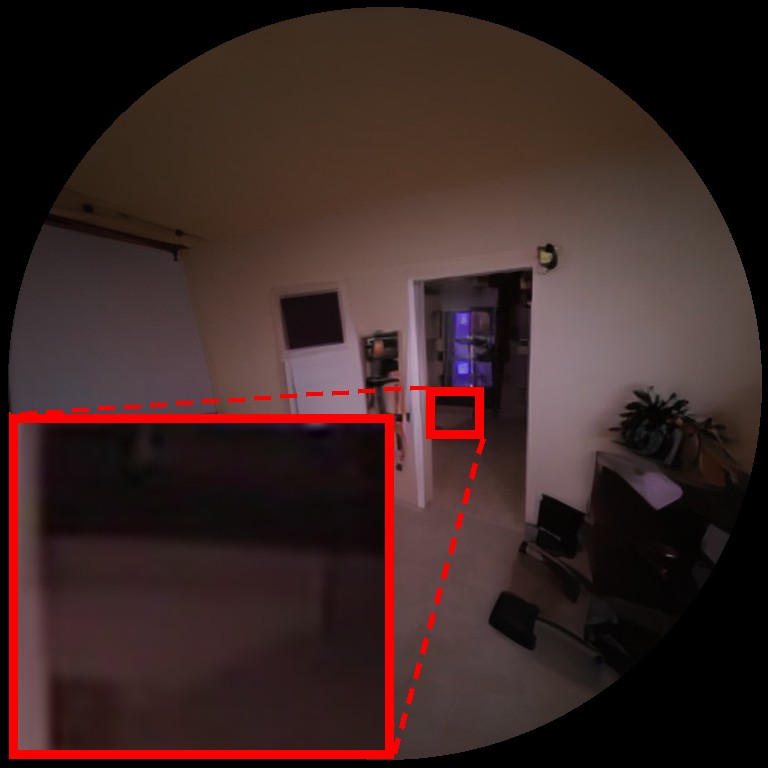}{StableCodec, $3000\times$\appno}\hfill
    \appimg{0.23\textwidth}{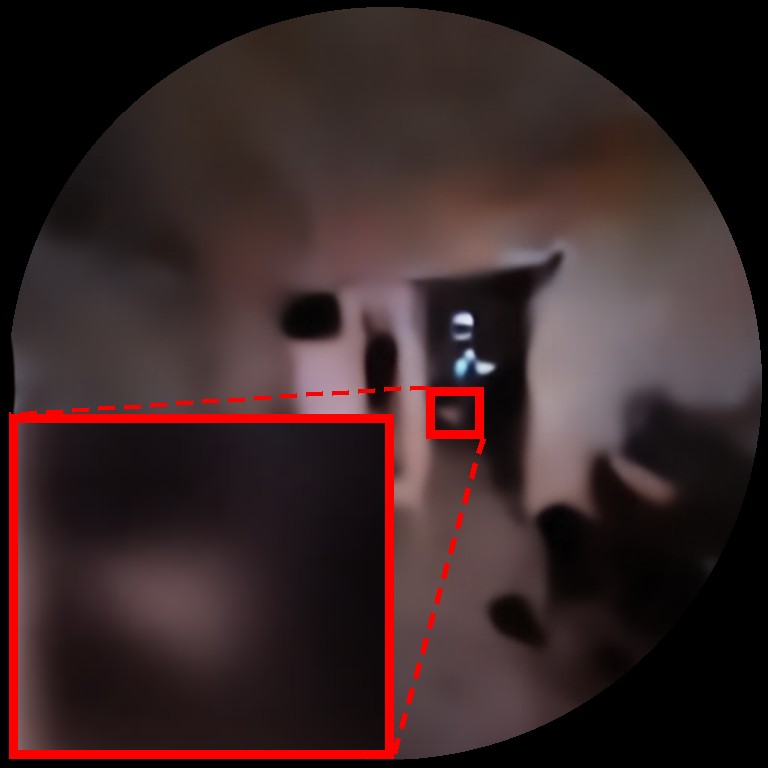}{DCVC-UF (V), $3000\times$\appno}\hfill
    \appimg{0.23\textwidth}{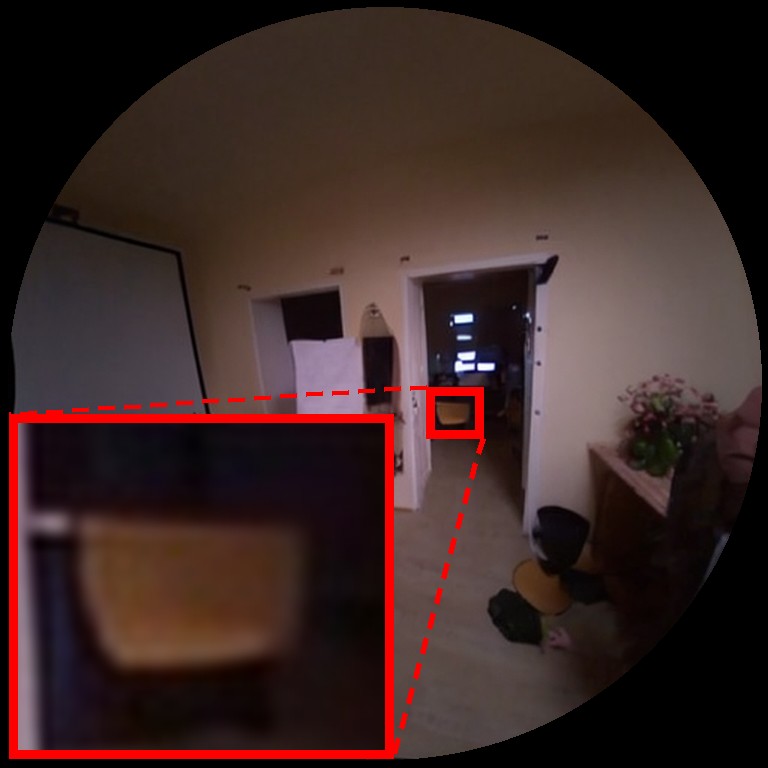}{LongViM, $3000\times$\appok}\\[4pt]
    \appimg{0.23\textwidth}{r2-0061_orig}{Original, $1\times$}\hfill
    \appna{0.23\textwidth}{StableCodec, $5000\times$}\hfill
    \appimg{0.23\textwidth}{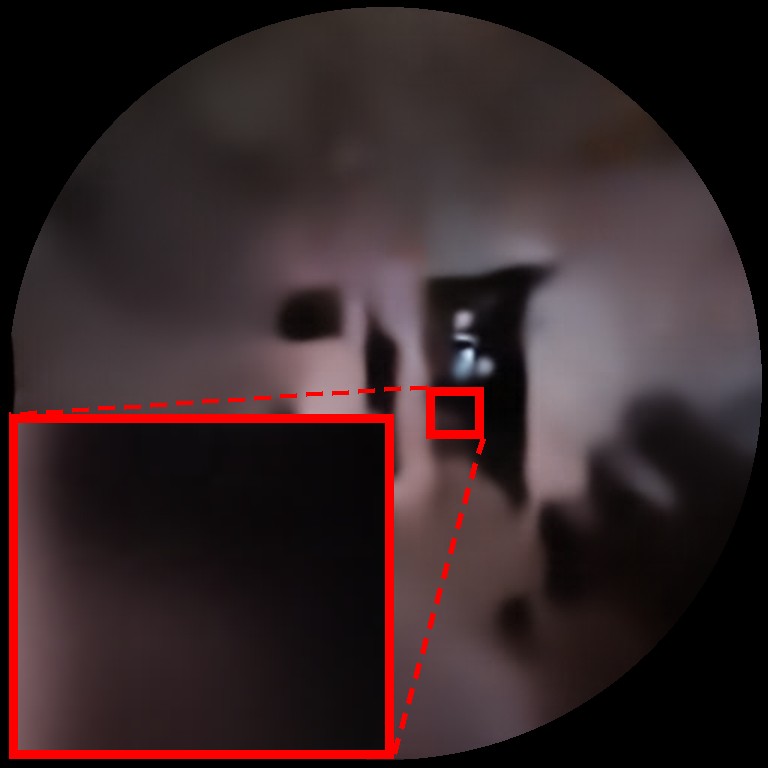}{DCVC-UF (V), $5000\times$\appno}\hfill
    \appimg{0.23\textwidth}{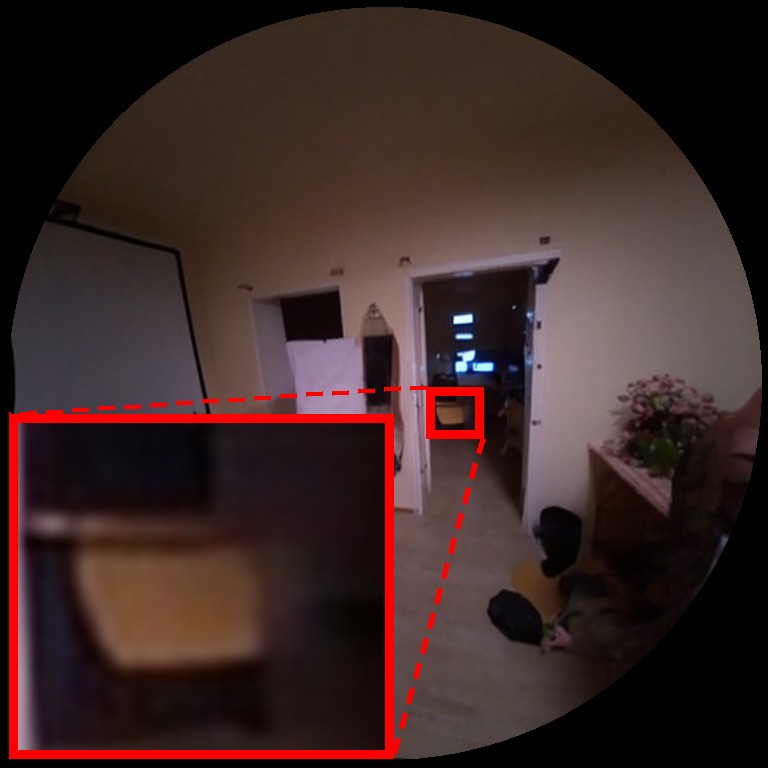}{LongViM, $5000\times$\appok}\\[4pt]
    \appimg{0.23\textwidth}{r2-0061_orig}{Original, $1\times$}\hfill
    \appna{0.23\textwidth}{StableCodec, $8000\times$}\hfill
    \appimg{0.23\textwidth}{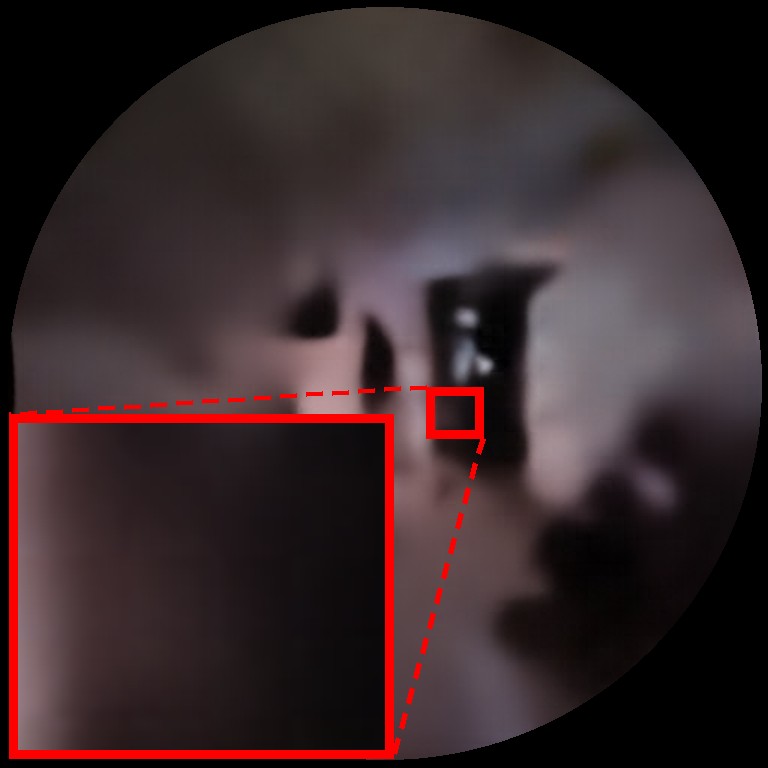}{DCVC-UF (V), $8000\times$\appno}\hfill
    \appimg{0.23\textwidth}{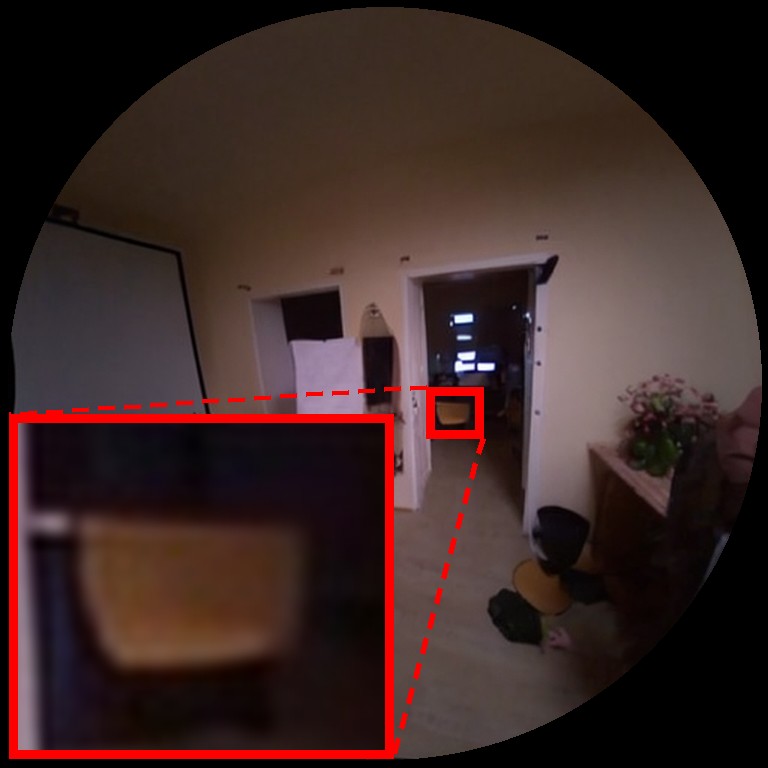}{LongViM, $8000\times$\appok}
    \caption{Reconstructions at four target MemComp levels (rows). Q: What was the color of the chair visible through the doorway, placed in front of the desk with multiple illuminated monitors? Correct answer: B. yellow.
        LongViM's MemComp is the target over the whole memory; RS-A sets each frame's own rate.}
    \label{fig:codec-r2-0061}
\end{figure*}

\begin{figure*}[!htbp]
    \centering
    \appimg{0.23\textwidth}{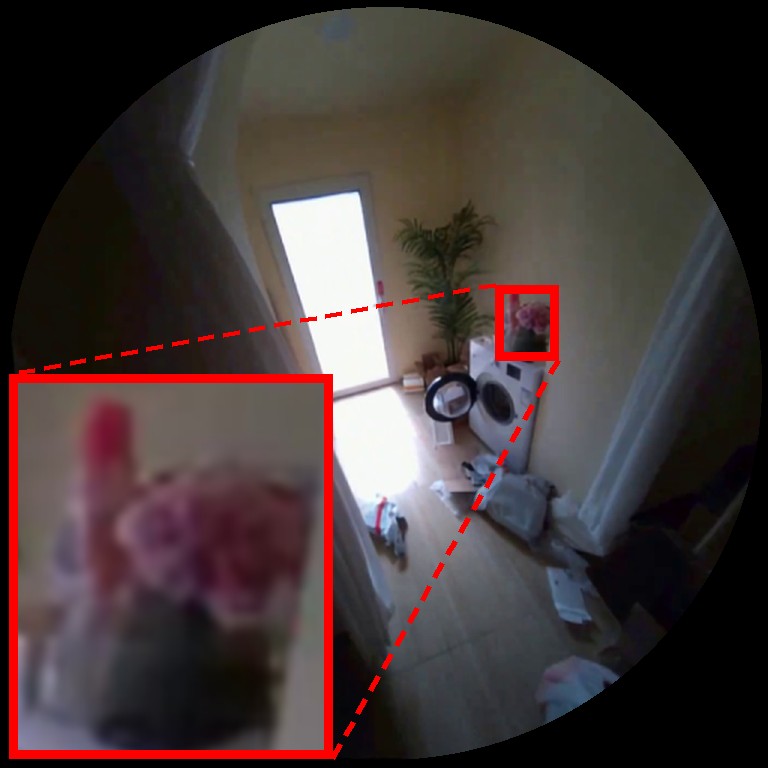}{Original, $1\times$}\hfill
    \appimg{0.23\textwidth}{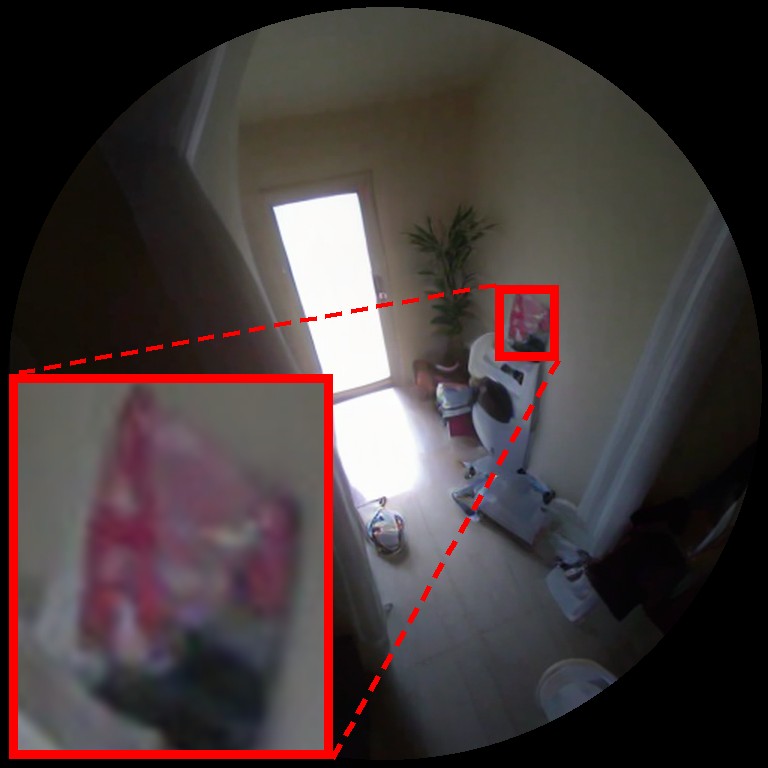}{StableCodec, $1000\times$\appno}\hfill
    \appimg{0.23\textwidth}{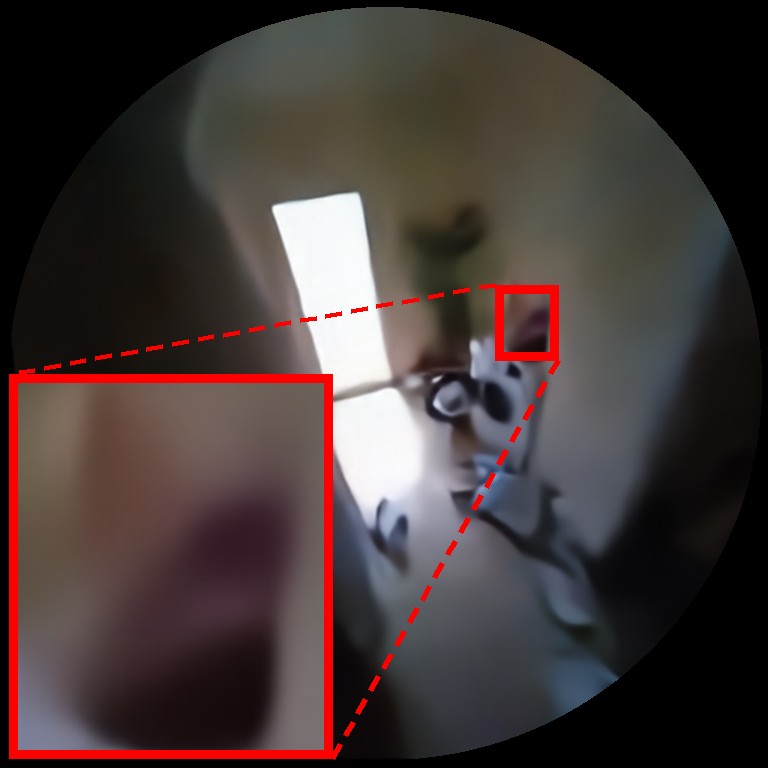}{DCVC-UF (V), $1000\times$\appno}\hfill
    \appimg{0.23\textwidth}{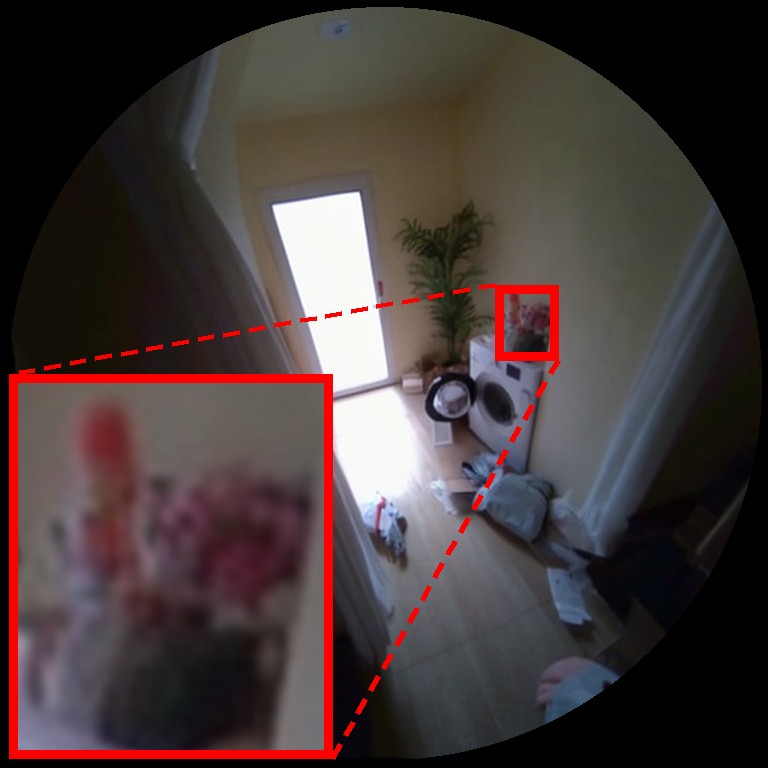}{LongViM, $1000\times$\appok}\\[4pt]
    \appimg{0.23\textwidth}{kf-0049_orig}{Original, $1\times$}\hfill
    \appimg{0.23\textwidth}{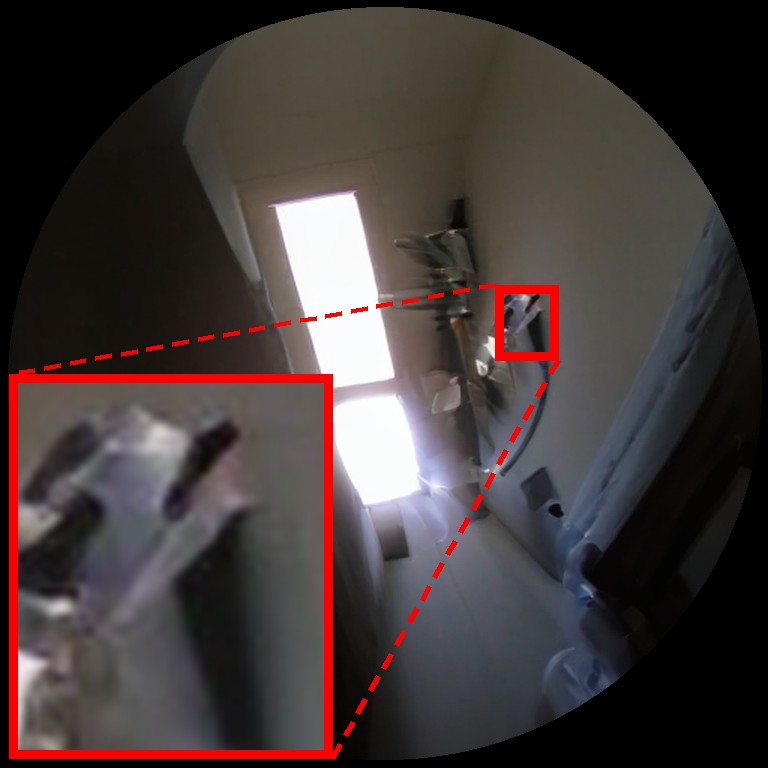}{StableCodec, $3000\times$\appno}\hfill
    \appimg{0.23\textwidth}{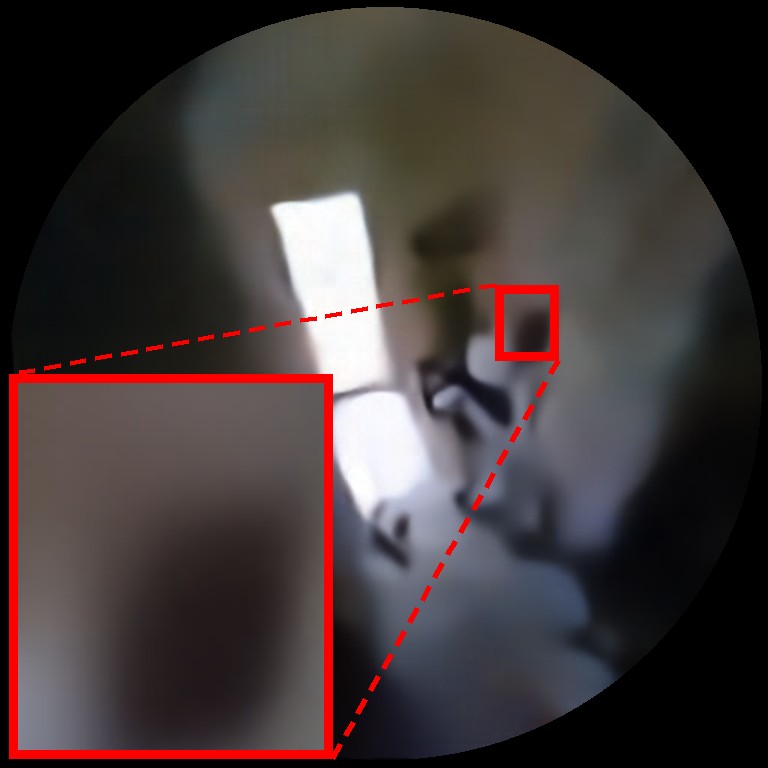}{DCVC-UF (V), $3000\times$\appno}\hfill
    \appimg{0.23\textwidth}{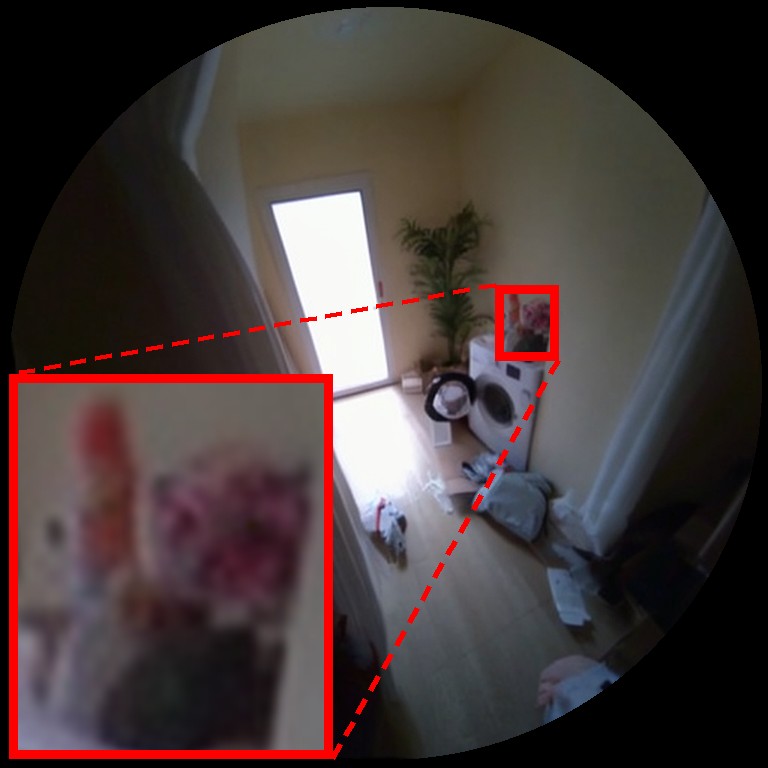}{LongViM, $3000\times$\appok}\\[4pt]
    \appimg{0.23\textwidth}{kf-0049_orig}{Original, $1\times$}\hfill
    \appna{0.23\textwidth}{StableCodec, $5000\times$}\hfill
    \appimg{0.23\textwidth}{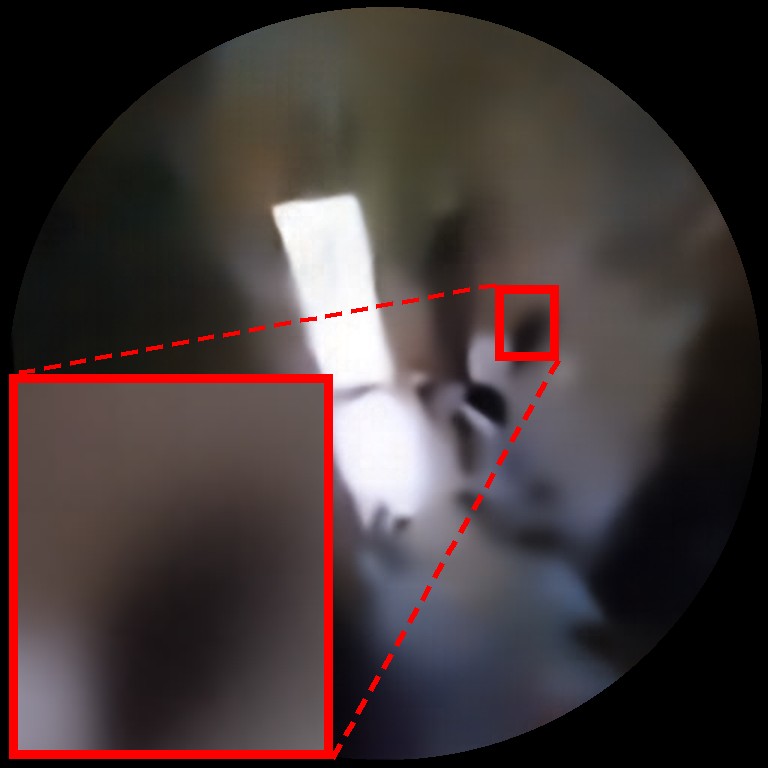}{DCVC-UF (V), $5000\times$\appno}\hfill
    \appimg{0.23\textwidth}{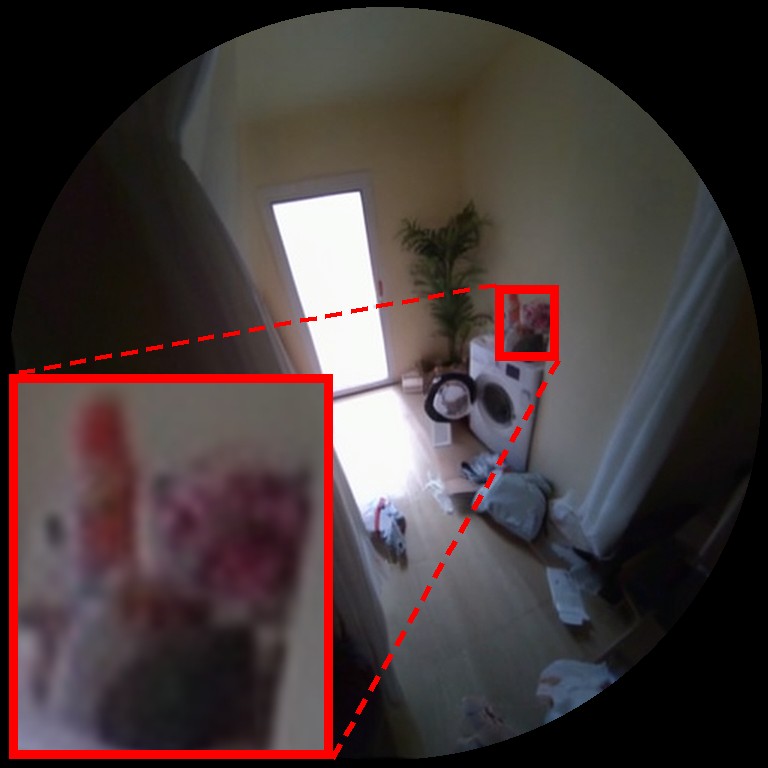}{LongViM, $5000\times$\appok}\\[4pt]
    \appimg{0.23\textwidth}{kf-0049_orig}{Original, $1\times$}\hfill
    \appna{0.23\textwidth}{StableCodec, $8000\times$}\hfill
    \appimg{0.23\textwidth}{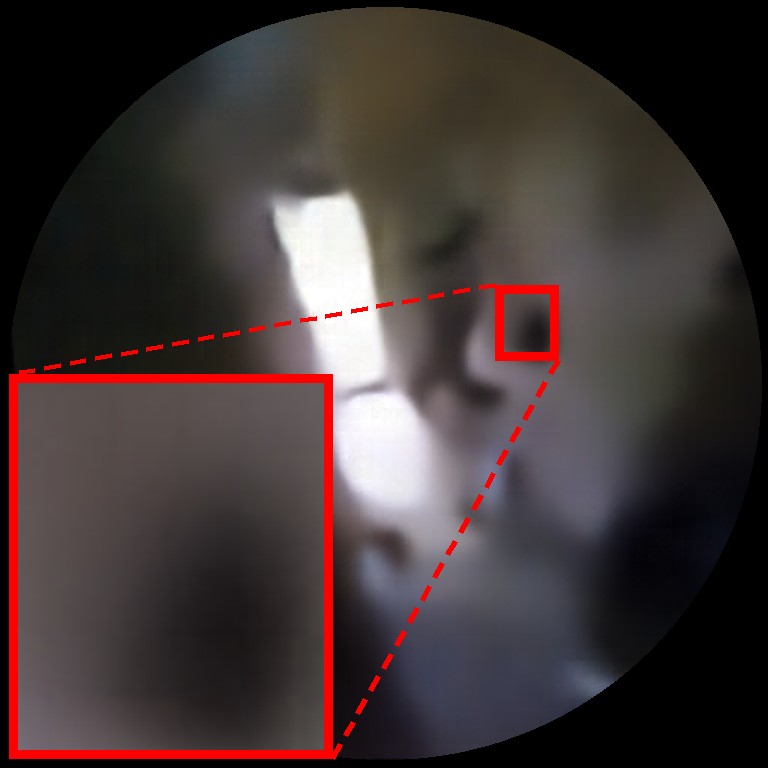}{DCVC-UF (V), $8000\times$\appno}\hfill
    \appimg{0.23\textwidth}{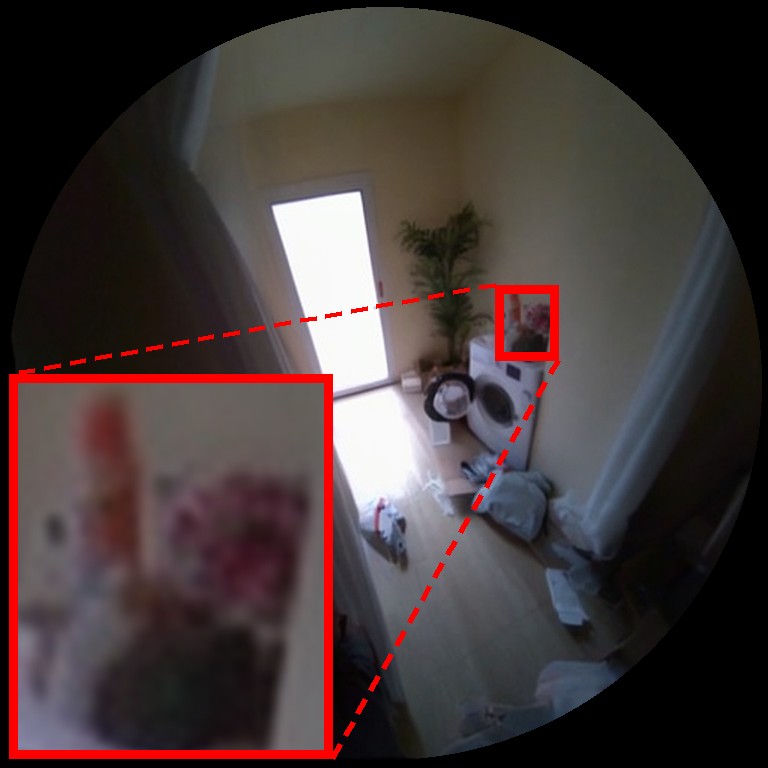}{LongViM, $8000\times$\appok}
    \caption{Reconstructions at four target MemComp levels (rows). Q: What was inside the vase sitting on top of the white washing machine? Correct answer: C. a bouquet of pink flowers.}
    \label{fig:codec-kf-0049}
\end{figure*}

Figures~\ref{fig:codec-kf-0052}--\ref{fig:codec-kf-0049} compare reconstructions of the same frame by StableCodec, DCVC-UF in video mode, and LongViM at target MemComp levels of $1000\times$, $3000\times$, $5000\times$, and $8000\times$.
Each panel is marked \ding{51} or \ding{55} according to whether Qwen3-VL-32B answers the question correctly from that reconstruction.
StableCodec cannot reach $5000\times$ or $8000\times$.

\section{Visualization of Long-Horizon Reference Impact}
\label{app:kf1-vis}

\begin{figure*}[!htbp]
    \centering
    \begin{minipage}[t]{0.485\textwidth}
        \centering
        \appimg{0.32\textwidth}{kf-0052_orig}{Original}\hfill
        \appimg{0.32\textwidth}{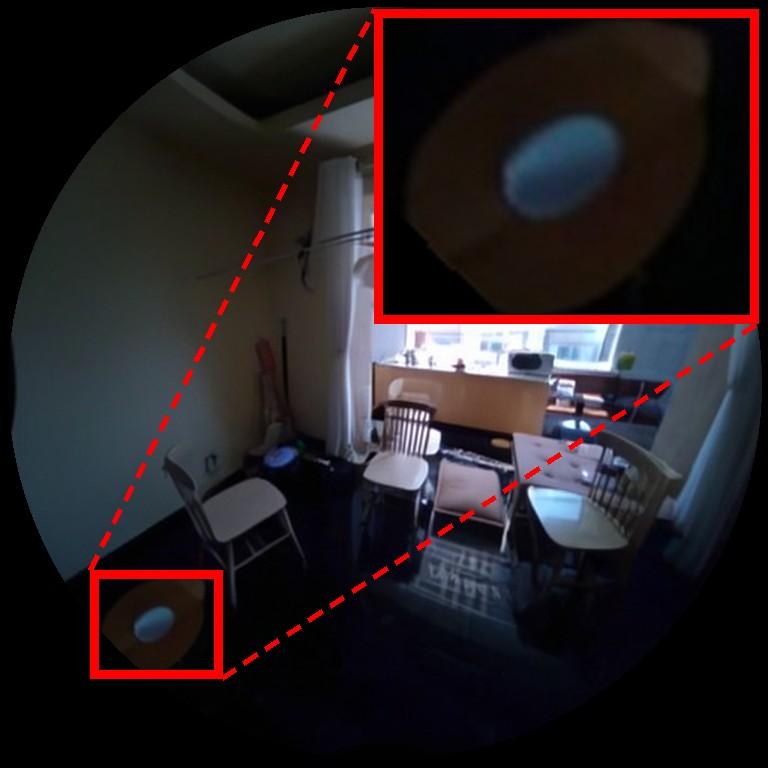}{Tok. + Dec., $3000\times$}\hfill
        \appimg{0.32\textwidth}{kf-0052_rsa_3000}{\tiny RS-F + Tok. + Dec., $3000\times$}\\[3pt]
        \appimg{0.32\textwidth}{kf-0052_orig}{Original}\hfill
        \appimg{0.32\textwidth}{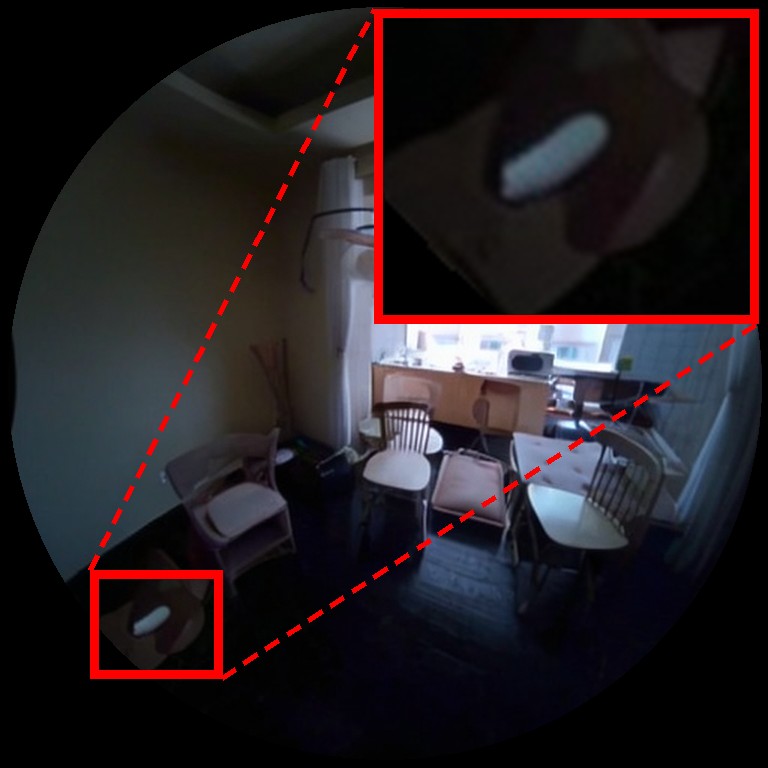}{Tok. + Dec., $5000\times$}\hfill
        \appimg{0.32\textwidth}{kf-0052_rsa_5000}{\tiny RS-F + Tok. + Dec., $5000\times$}\\[3pt]
        \appimg{0.32\textwidth}{kf-0052_orig}{Original}\hfill
        \appimg{0.32\textwidth}{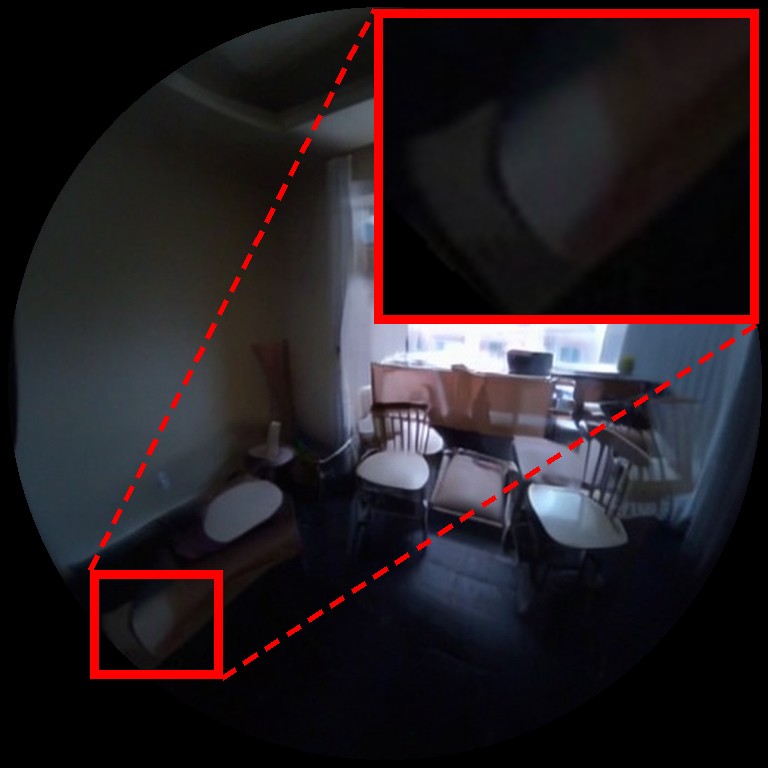}{Tok. + Dec., $8000\times$}\hfill
        \appimg{0.32\textwidth}{kf-0052_rsa_8000}{\tiny RS-F + Tok. + Dec., $8000\times$}
        \caption{Tok. + Dec. versus RS-F + Tok. + Dec. at three target MemComp levels. Q: What color was the plush toy lying on the dark floor next to the leftmost white chair? Correct answer: E. orange.}
        \label{fig:kf1-kf-0052}
    \end{minipage}\hfill
    \begin{minipage}[t]{0.485\textwidth}
        \centering
        \appimg{0.32\textwidth}{r2-0061_orig}{Original}\hfill
        \appimg{0.32\textwidth}{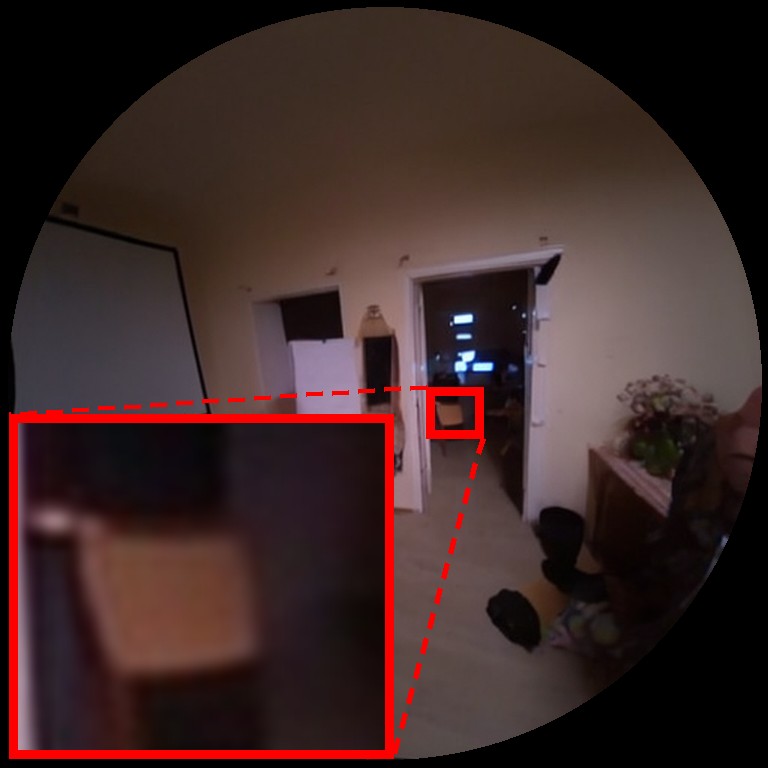}{Tok. + Dec., $3000\times$}\hfill
        \appimg{0.32\textwidth}{r2-0061_rsa_3000}{\tiny RS-F + Tok. + Dec., $3000\times$}\\[3pt]
        \appimg{0.32\textwidth}{r2-0061_orig}{Original}\hfill
        \appimg{0.32\textwidth}{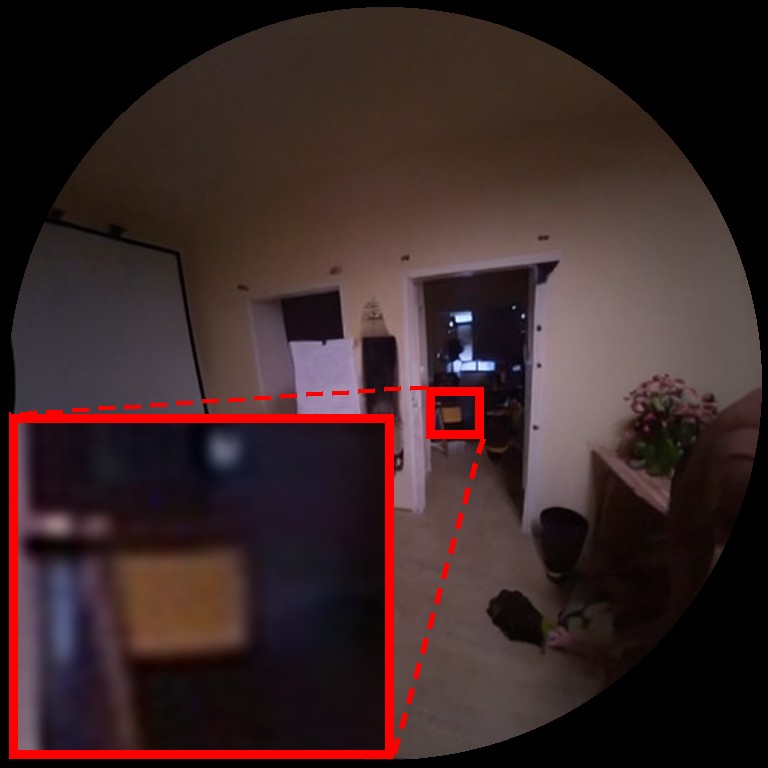}{Tok. + Dec., $5000\times$}\hfill
        \appimg{0.32\textwidth}{r2-0061_rsa_5000}{\tiny RS-F + Tok. + Dec., $5000\times$}\\[3pt]
        \appimg{0.32\textwidth}{r2-0061_orig}{Original}\hfill
        \appimg{0.32\textwidth}{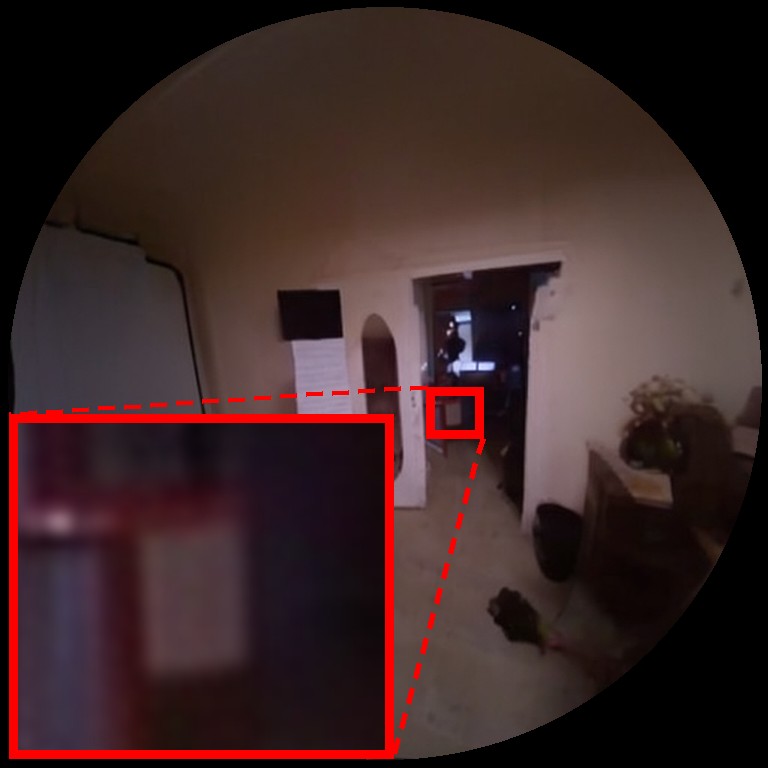}{Tok. + Dec., $8000\times$}\hfill
        \appimg{0.32\textwidth}{r2-0061_rsa_8000}{\tiny RS-F + Tok. + Dec., $8000\times$}
        \caption{Tok. + Dec. versus RS-F + Tok. + Dec. at three target MemComp levels. Q: What was the color of the chair visible through the doorway, placed in front of the desk with multiple illuminated monitors? Correct answer: B. yellow.}
        \label{fig:kf1-r2-0061}
    \end{minipage}
\end{figure*}

Figures~\ref{fig:kf1-kf-0052} and~\ref{fig:kf1-r2-0061} compare Tok. + Dec. and RS-F + Tok. + Dec., at target MemComp levels of $3000\times$, $5000\times$, and $8000\times$.

Without keyframe references, the Decoder cannot restore fine details correctly. With matched keyframes as references, these details are recovered much more faithfully, showing the value of long-horizon historical references.

\section{Visualization of RS-A Impact}
\label{app:rs-vis}

\begin{figure*}[!htbp]
    \centering
    \appimg{0.155\textwidth}{random-0190_orig}{Input}\hfill
    \appimg{0.155\textwidth}{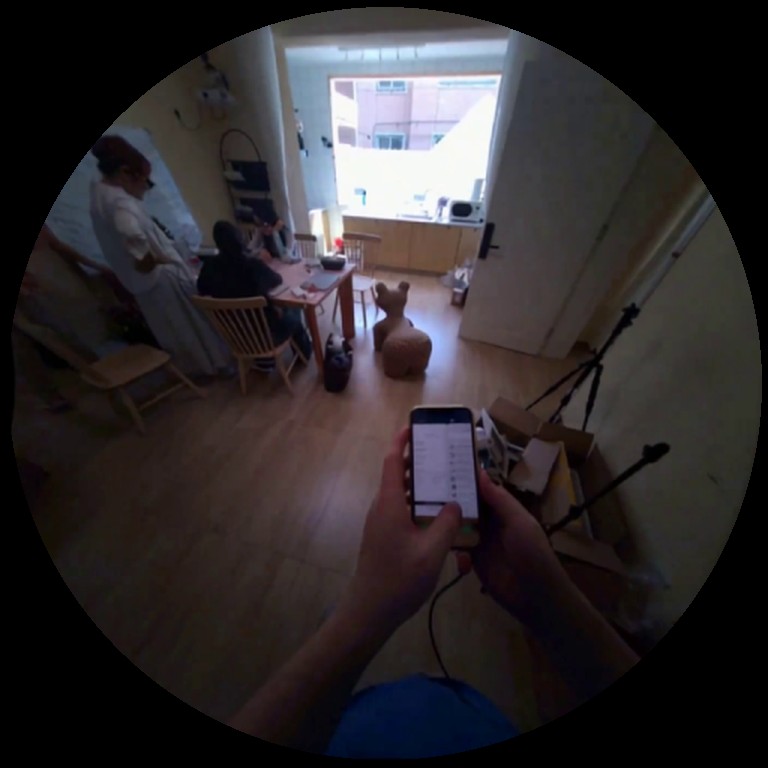}{KF1}\hfill
    \appimg{0.155\textwidth}{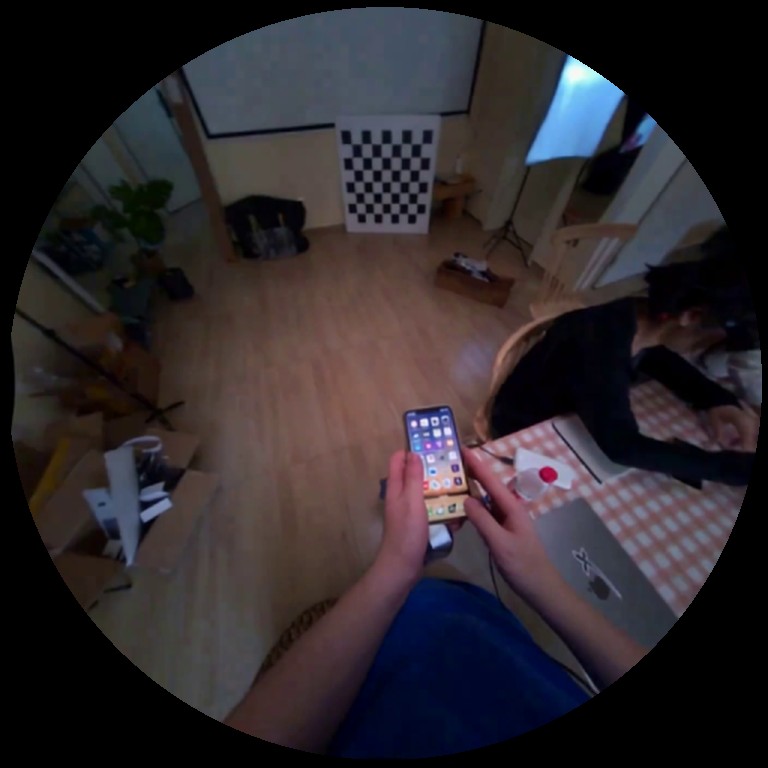}{KF2}\hfill
    \appimg{0.155\textwidth}{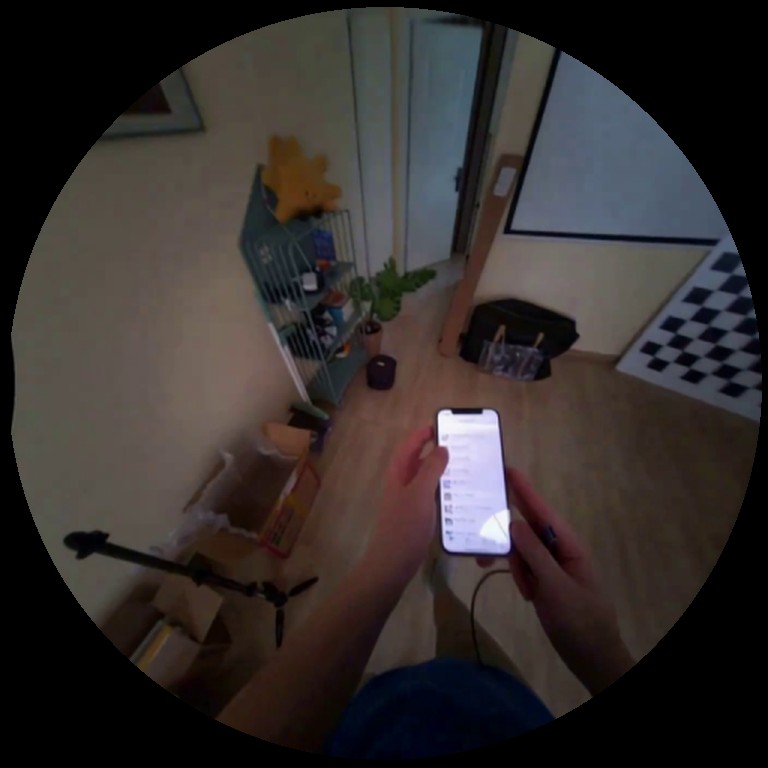}{KF3}\hfill
    \appimg{0.155\textwidth}{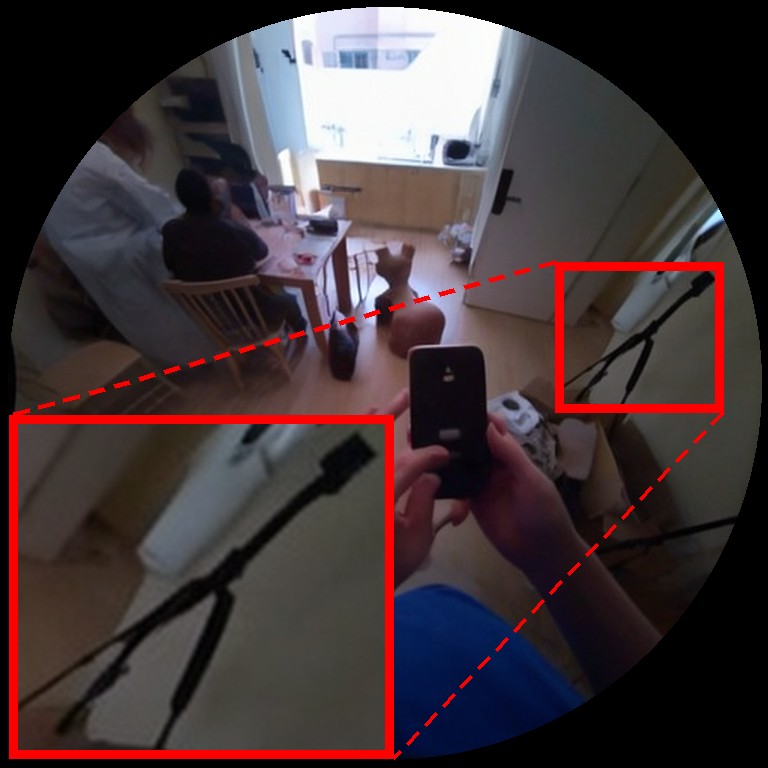}{RS-F, frame $3067\times$\appok}\hfill
    \appimg{0.155\textwidth}{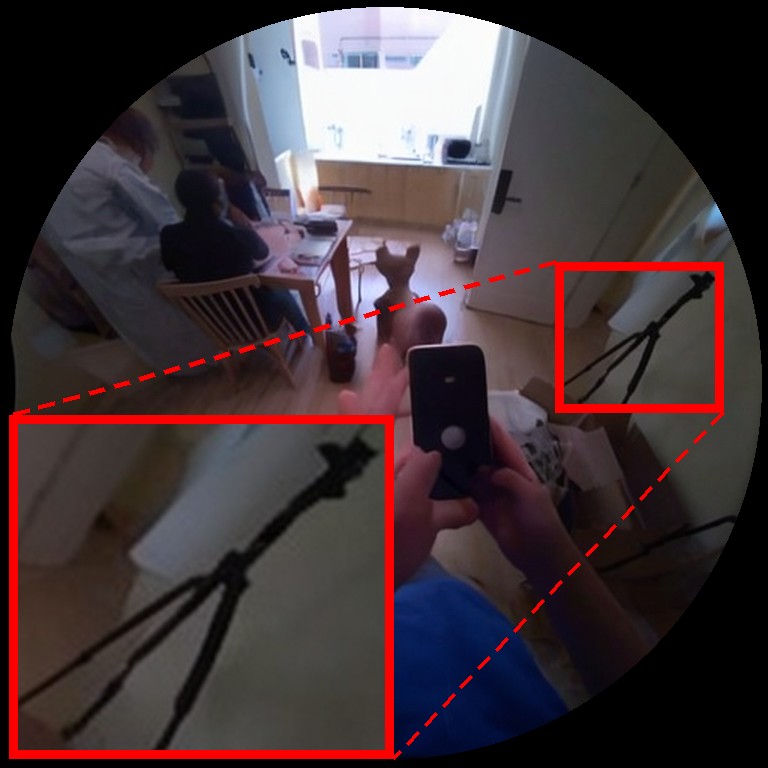}{RS-A, frame $5186\times$\appok}\\[2pt]
    {\footnotesize Target $3000\times$. RS-F stores the frame at $3067\times$; RS-A finds it well covered by its keyframes and stores it at $5186\times$. Both answer correctly.\par}
    \caption{RS-F versus RS-A with the same three matched keyframes (KF1--KF3). Q: What was the black tripod standing near the cardboard boxes by the open white door on the right being used for? Correct answer: C. Supporting a camera.}
    \label{fig:rs-random-0190}
\end{figure*}

\begin{figure*}[!htbp]
    \centering
    \appimg{0.155\textwidth}{random-0071_orig}{Input}\hfill
    \appimg{0.155\textwidth}{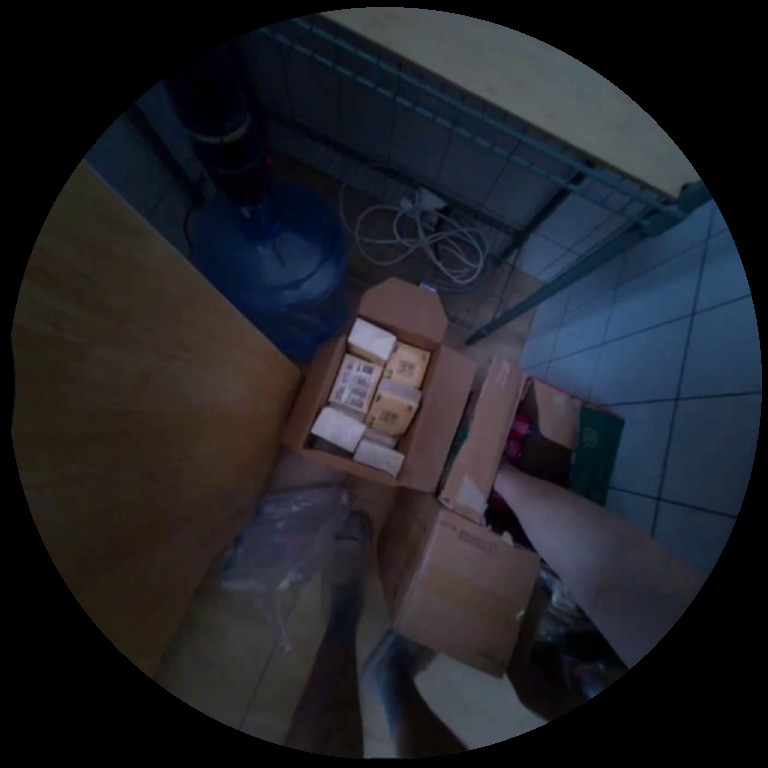}{KF1}\hfill
    \appimg{0.155\textwidth}{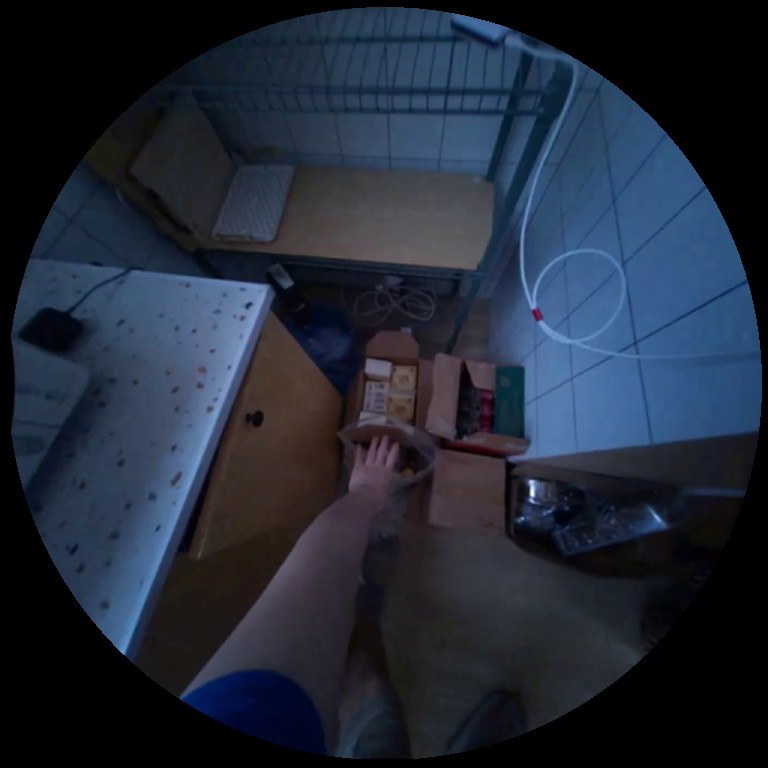}{KF2}\hfill
    \appimg{0.155\textwidth}{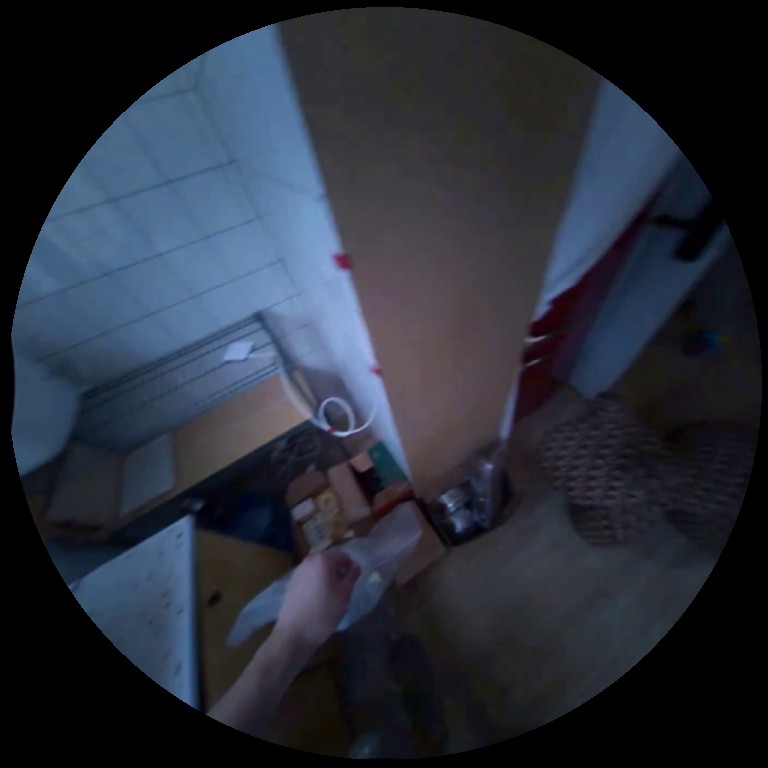}{KF3}\hfill
    \appimg{0.155\textwidth}{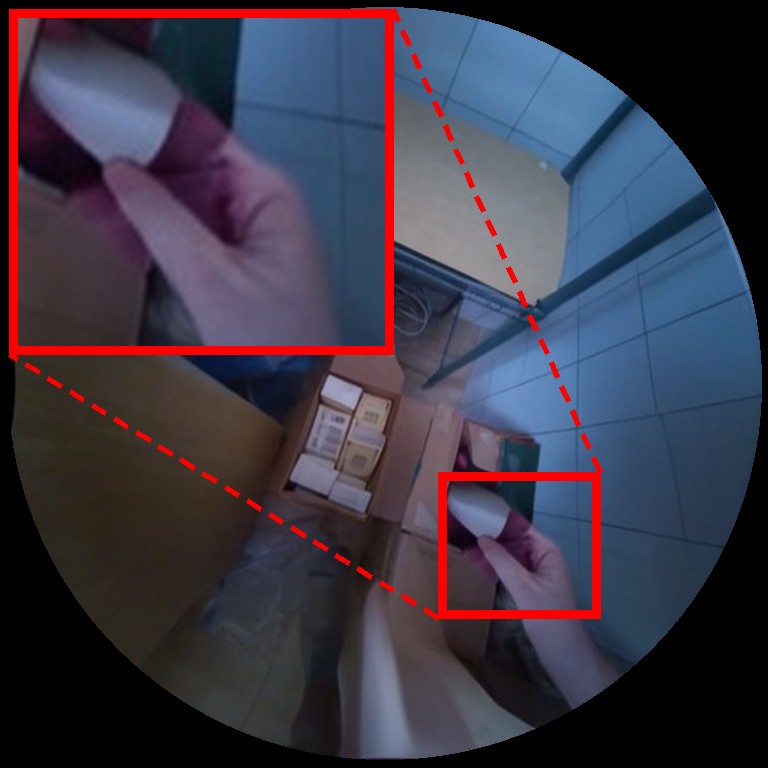}{RS-F, frame $5048\times$\appno}\hfill
    \appimg{0.155\textwidth}{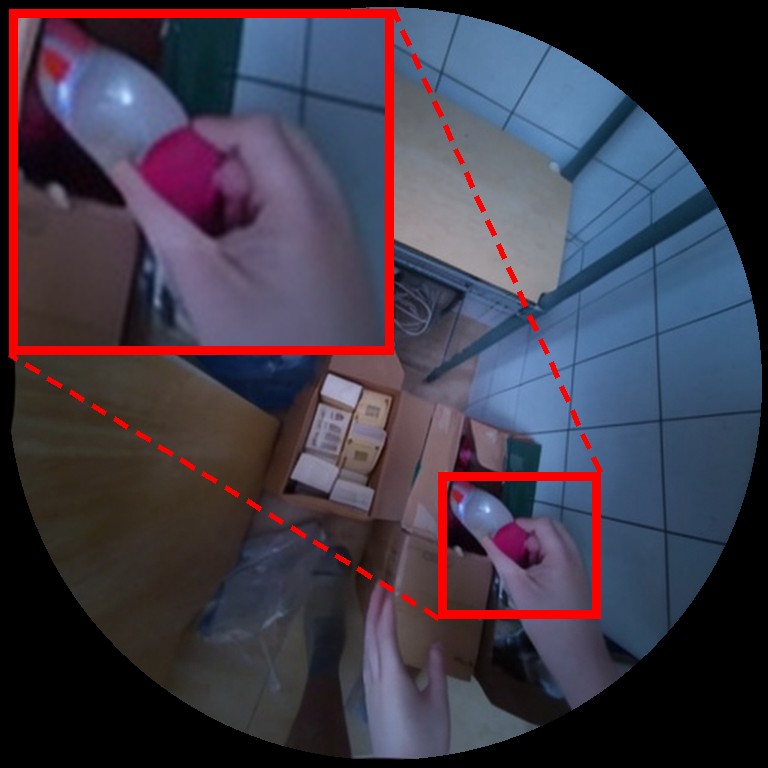}{RS-A, frame $3028\times$\appok}\\[2pt]
    {\footnotesize Target $5000\times$. RS-F stores the frame at $5048\times$ and loses the bottle; RS-A spends more memory on this frame ($3028\times$), since the hand and bottle are not in the keyframes, and answers correctly.\par}
    \caption{RS-F versus RS-A with the same three matched keyframes (KF1--KF3). Q: What object was being held by the person's right hand reaching into the cardboard box on the floor? Correct answer: C. a red-capped plastic bottle.}
    \label{fig:rs-random-0071}
\end{figure*}

Figures~\ref{fig:rs-random-0190} and~\ref{fig:rs-random-0071} compare RS-F and RS-A on two frames, at target MemComp levels of $3000\times$ and $5000\times$, respectively.
Both use the same Tokenizer, Decoder, and matched keyframes; RS-F stores every recurring frame at the same rate, while RS-A sets each frame's rate, so the frame's own MemComp can be above or below the target. The visualization shows the effectiveness of RS-A.

\end{document}